\documentclass[10pt,twocolumn,letterpaper]{article}

\usepackage[pagenumbers]{cvpr}  %

\usepackage[T1]{fontenc}
\usepackage{xspace}\usepackage{booktabs}\usepackage{multirow}\usepackage{amsmath}\usepackage{graphicx}\usepackage{xcolor}
\newcommand{\ours}{ThinkTime-Bench\xspace}

\usepackage{longtable}

\definecolor{cvprblue}{rgb}{0.21,0.49,0.74}
\usepackage[pagebackref,breaklinks,colorlinks,allcolors=cvprblue]{hyperref}

\title{ThinkTime-Bench: How Fast Must a Robot Think?}

\author{%
{\normalsize Junheng Liang$^{1}$\quad Yuhang Yao$^{2}$\quad Tianyu Shi$^{3}$\quad Noah Feng$^{4}$\quad Pengbin Feng$^{5}$\quad Anna Min$^{6}$\quad Yuxuan Li$^{7}$}\\
{\normalsize Xian Wang$^{8}$\quad Yuyi Zhi$^{8}$\quad Yujia Zhang$^{9}$\quad Zeyu Wang$^{10}$\quad Dangen She$^{11}$\quad Junfan Zhu$^{7}$\quad Xiaotong Zhang$^{1}$}\\[0.4em]
{\small $^{1}$University of Science and Technology Beijing\quad $^{2}$Carnegie Mellon University\quad $^{3}$McGill University\quad $^{4}$Inovance}\\
{\small $^{5}$Amazon\quad $^{6}$Massachusetts Institute of Technology\quad $^{7}$Georgia Institute of Technology\quad $^{8}$Zhejiang University}\\
{\small $^{9}$University of Alberta\quad $^{10}$University of California, Los Angeles\quad $^{11}$Li Auto Inc.}\\[0.4em]
{\small\urlstyle{same} Project page: \url{https://vincent-leon.github.io/ThinkTime-Bench/}\quad Code: \url{https://github.com/Vincent-Leon/ThinkTime-Bench}}%
}

\begin{document}
\twocolumn[{%
\renewcommand\twocolumn[1][]{#1}%
\maketitle
\vspace{-1.2em}
\begin{center}
  \includegraphics[width=\linewidth]{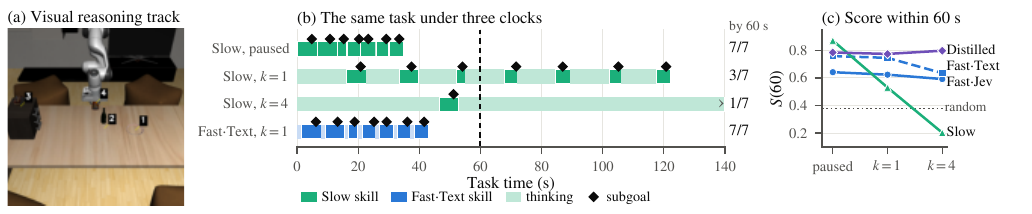}
  \captionof{figure}{Charging thinking time reorders fast and slow reasoning. (a) On our visual reasoning track, objects carry random tags and instructions name them only by position. (b) One task with Qwen3.8 under three clocks: \emph{paused}, where thinking is free; $k=1$, where it is charged at our GPU's speed; and $k=4$, on compute four times slower. Slow, thinking at every step, completes all 7 subgoals in 34\,s when paused but only 3 and 1 within 60\,s under the other two; an agent that does not think completes all 7 in 42\,s. (c) Over the track, thinking leads at 60\,s only when time is free, while 8B deciders distilled from it hold their score under time (means over the two models; dotted: random agent).}
  \label{fig:teaser}
\end{center}
\vspace{0.6em}
}]
\begin{abstract}
A robot driven by a language model can decide at once, reason before it acts, or do both in parallel, but benchmarks for embodied planning cannot compare these strategies fairly, because they stop the world while the model thinks.
We present \ours, a simulated benchmark for long-horizon manipulation in which the clock keeps running: each model call is charged the time it would take on a given GPU, and scaling that time emulates other hardware.
We show that a real-time score factors into \emph{decision quality}, measured with thinking free, and \emph{decision efficiency}, the share of that score kept once thinking is charged, and that efficiency is predictable: for an agent that waits while it thinks, charging time delays its steps but barely changes them, so replaying one paused run predicts timed scores with a mean absolute error of 0.005--0.031.
The benchmark then tells when each strategy pays.
Within a minute on our reference GPU, deciding at once wins: reasoning before every action decides slightly better where objects must be found in the image, but keeps only 39--64\% of its score and trails by 0.18--0.34 for three open models, as it does for most closed models at API speed.
Reasoning catches up only with compute 1.8--8 times faster, when a thought takes about as long as the action it selects, or with a budget of several minutes.
Doing both helps only where the fast decider makes errors that a slow reasoner can fix within seconds: even a perfect, instant one adds little to a strong fast decider.
Fast deciders trained offline on the slow agent's decisions keep nine-tenths of its quality at full efficiency.
\end{abstract}
    
\section{Introduction}
\label{sec:intro}

A perception model that falls behind is judged on a world that has already moved: streaming perception~\cite{li2020streaming} showed that offline accuracy can rank detectors differently once latency counts.
Robots driven by language models face the same problem.
In a recent preview of frontier models driving a real arm, the top model took 30 minutes on tasks a person finishes in 20\,s, and the arm was moving for only 6--23\% of each attempt~\cite{aa2026robotics}.

There are three ways to handle this.
A robot can decide at once, like a fast System~1~\cite{kahneman2011thinking}; it can reason before every action, like a slow System~2; or it can do both, with a slow reasoner running in the background while a fast decider acts~\cite{shi2025hirobot,figure2025helix}.
Which is best depends on how long a thought takes compared with an action, yet no benchmark compares the three fairly.
Embodied planning benchmarks stop the world while the model thinks~\cite{han2025robocerebra,yang2025embodiedbench,zhang2025vlabench}, so slow reasoning costs nothing.
Recent real-time evaluations do charge time, but in text or video games~\cite{wen2025realtime,pan2026worldwontwait,lin2026omnigamearena}, or with results tied to the hardware that produced them~\cite{xu2026rtsafe,zheng2025reflex}.

We introduce \ours, in which the clock keeps running while the model thinks, and use it to compare fast, slow, and combined agents on the same tasks.
Two observations organize the study.
First, a real-time score is the paused score that existing benchmarks report, multiplied by a \emph{decision efficiency}: the share of that score an agent keeps once its thinking time is charged.
Second, efficiency is predictable.
When the robot waits while the model thinks, charging time changes when subgoals are completed but, to first order, not which ones, so a timed episode is a paused one with a stretched clock (Sec.~\ref{sec:model}).
Slow reasoning therefore pays only if it adds more quality than it loses in efficiency, which turns our title into a measurable break-even speed.
We contribute:

\begin{itemize}
  \setlength{\itemsep}{0pt}
  \item \textbf{A real-time benchmark for long-horizon manipulation} (Sec.~\ref{sec:bench}; Fig.~\ref{fig:overview}). Model calls overlap with execution and cost simulated time computed from their token counts, which makes hardware speed a continuous axis $k$. A visual track requires finding objects in the image, and a state track of 60 audited tasks isolates timing.
  \item \textbf{A quality--efficiency view and a time-warp model} (Secs.~\ref{sec:metrics}, \ref{sec:model}, and~\ref{sec:warp}). One paused run predicts the timed scores of agents whose thinking blocks the robot, with a mean absolute error of 0.005--0.031 on predictions fixed before the timed runs, also on two other GPUs.
  \item \textbf{When to decide fast, think slowly, or combine both} (Secs.~\ref{sec:pays}--\ref{sec:cheap}). Within 60\,s on our GPU, deciding at once wins: where objects must be found in the image, thinking at every step decides better than direct answers but keeps only 39--64\% of its score, so it trails them for three open models, as it does for most closed models at API speed (Fig.~\ref{fig:time}). Thinking catches up when a thought takes about as long as the action it selects, with compute 1.8--8 times faster than ours (Fig.~\ref{fig:predict}), or when the budget grows to several minutes. Combining the two helps under narrower conditions: thinking only at uncertain steps recovers part of the loss, and a slow branch beside a fast one helps only where the fast branch makes errors that it can fix within seconds. Distilling the slow agent's decisions into a one-token decider keeps nine-tenths of its quality at full efficiency.
\end{itemize}

\section{Related Work}
\label{sec:related}

\textbf{Fast--slow architectures and reasoning budgets.}
Dual-system designs pair a fast controller with a slow reasoner~\cite{shi2025hirobot,figure2025helix,chen2025fis,zhang2024hirt}, and recent work tolerates or repairs stale slow outputs~\cite{huang2026tic,kim2026agenticcache}.
PACE~\cite{huang2026pace} sets thinking budgets from action durations; other work studies overthinking~\cite{cuadron2025overthinking} and confidence over options~\cite{ren2023knowno}.
Distillation~\cite{hinton2015distilling} moves chain-of-thought ability into smaller models~\cite{ho2023reasoning,hsieh2023distilling} or into answers without intermediate reasoning~\cite{yu2024distilling}, and lighter recipes speed up robot policies that reason before acting~\cite{zawalski2024ecot,chen2025ecotlite}; we measure what paying for reasoning offline buys once time is charged.
How long to deliberate is the classic problem of anytime planning and metareasoning~\cite{dean1988timedependent,russell1991metareasoning,zilberstein1996anytime}; we measure what late plans cost.

\textbf{Embodied planning benchmarks.}
RoboCerebra~\cite{han2025robocerebra}, EmbodiedBench~\cite{yang2025embodiedbench}, VLABench~\cite{zhang2025vlabench}, and the Embodied Agent Interface~\cite{li2024eai} evaluate language-model planners on long-horizon tasks, but none charges thinking time.

\textbf{Real-time evaluation of language agents.}
Real-Time Reasoning Gym~\cite{wen2025realtime} introduced token-based time and the two-thread AgileThinker in three text games, and Win Fast or Lose Slow~\cite{kang2025winfast} adapts model size to latency in trading and Street Fighter; we fix the model, vary compute speed, and find where thinking stops paying.
VideoGameBench~\cite{zhang2025videogamebench} and OmniGameArena~\cite{lin2026omnigamearena} compare paused and timed play, and Gaia2~\cite{froger2026gaia2} evaluates agents in environments that change on their own.
Concurrently, RealtimeBench~\cite{pan2026worldwontwait} shows that a slow model that wins paused text games loses live ones, and System1-Arena~\cite{chen2026system1arena} charges measured latency in games and vehicles, while its arm tasks run paused.
We bring this question to manipulation, where actions take seconds, reasoning overlaps with execution, and time is separated from hardware (table in Sec.~S34).

\textbf{Time in embodied agents.}
Reflex First, Reflect Later~\cite{zheng2025reflex} converts measured inference time into simulation time in HAZARD~\cite{zhou2024hazard} and pairs reflexes with asynchronous reflection; RT-Safe~\cite{xu2026rtsafe}, also concurrent, charges response time in urban navigation, where inference and execution alternate.
RoboDyna~\cite{li2026robodyna} and real-time action chunking~\cite{black2025rtc} target the latency of low-level policies; we target the seconds-scale latency of high-level reasoning.

\textbf{Decision models.}
Jev~\cite{typesafe2026jev} and the decision mode of GPT-6 Luna~\cite{openai2026decisions} return probabilities over given options instead of text, but in closed loops such models still trail planners~\cite{dimensional2026jevnav,chen2026system1arena}.
Our Fast$\cdot$Jev imitates this interface with open models.

\section{\ours}
\label{sec:bench}

\begin{figure*}[t]
  \centering
  \includegraphics[width=0.93\linewidth]{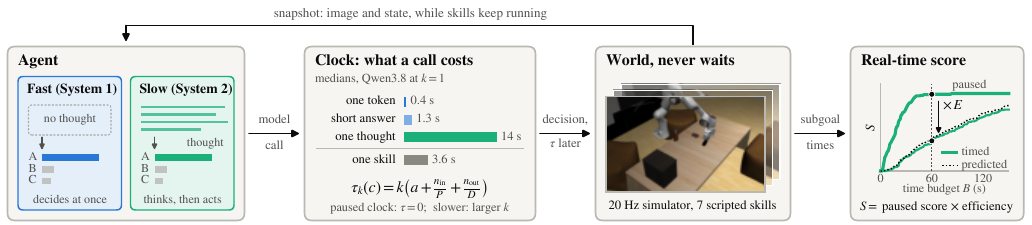}
  \caption{Overview. An agent decides at once (fast), thinks first (slow), or combines both; a clock charges each model call simulated time (Eq.~\ref{eq:token}; bars: Qwen3.8 medians on our GPU); the world keeps running meanwhile; the score within a budget $B$ is the paused score times decision efficiency $E$ (curves: Qwen3.8's Slow agent, 26 tasks).}
  \label{fig:overview}
\end{figure*}

\textbf{Problem.}
A language-model agent controls a simulated robot arm on a long-horizon household task through skill calls, reading time-stamped snapshots while the world keeps moving.
We compare three families of agents: fast ones that decide at once, slow ones that think before they act, and combinations of the two (Sec.~\ref{sec:agents}).
Each model call $c$ costs simulated time $\tau(c)$, set by a clock, and the agent's score $S(B;k)$ is the fraction of subgoals it completes within $B$ seconds when its compute is $k$ times slower than our reference.
How fast a robot must think is then a break-even speed $k^*(B)$: the largest $k$ at which a slow agent still scores at least as well as a fast one ($k^*<1$: compute faster than ours).
We study skill-level decisions, not motor control, on a scripted executor with true poses, assuming compute scales uniformly with $k$; the world changes only through the agent, except for the events of Sec.~\ref{sec:events}.

\subsection{Tasks, executor, and scoring}
\label{sec:tasks}

We build on the 60 task configurations of RoboCerebra~\cite{han2025robocerebra}: multi-step manipulation with a Franka Panda in LIBERO~\cite{liu2023libero} household scenes, simulated in MuJoCo at 20\,Hz.
Tasks fall into six categories of ten: static \emph{Ideal} tasks; two \emph{Memory} categories with objects hidden in closed drawers; \emph{Observation Mismatching}, which starts part-way through the demonstration; \emph{Random Disturbance}, which moves an object after each new step begins; and \emph{Mix}, which combines the last two (Sec.~S34).

Agents act through seven skills (pick, place, pour, open drawer, close drawer, turn on, wait) run by a fixed scripted executor.
Skills take seconds of simulated time, can be cancelled at any control step, and can fail with a short reason such as ``out of reach''.
We fix the executor because our question is the timing of high-level reasoning, and RoboCerebra's fine-tuned visuomotor policy is not publicly released.

\textbf{Scorer audit.}
The released success checks pass the human demonstrations of only 6 of the 30 distinct tasks; our repaired predicates pass 28 (Sec.~S2).

\textbf{Reference plan and execution ceiling.}
As a model-free reference, the demonstration plan run through the executor without retries scores 0.825 and completes 40\% of tasks.
On the 26 confirmatory tasks of Sec.~\ref{sec:tracks}, its skill calls succeed 94\% of the time, but only 38\% on four kinds of objects, such as the bowl and the frying pan (Sec.~S33).
These failures limit every agent, so we take the reference plan's score as our \emph{execution ceiling}.

\subsection{Concurrent interaction loop}
\label{sec:loop}

The simulator advances on a fixed schedule and never waits for the agent (Fig.~\ref{fig:overview}).
An agent reads time-stamped snapshots and submits skill calls whenever it wants, and a model call made while a skill is running does not stop the robot.
Reasoning and execution therefore overlap, unlike protocols that alternate between thinking and acting~\cite{xu2026rtsafe} or model the overlap analytically~\cite{huang2026pace}, and slow results can arrive after the state has changed.

A snapshot contains the held object, the gripper state, the running skill, and a third-person image; objects inside closed drawers are hidden.
An episode ends when all subgoals are complete, when the agent declares the task done and a completion check agrees, after 40 skill calls, or after 300\,s of simulated time.

\subsection{Two tracks}
\label{sec:tracks}

\textbf{Visual reasoning track (main).}
Coordinates are removed, objects are renamed to random numbers drawn next to them in a $512\times512$ image, as in Set-of-Mark prompting~\cite{yang2023som}, and the instruction refers to each object only by where it is at the start, such as leftmost in the image, closest to the robot base, or closest to an object already identified.
Instructions list the steps in order, so the difficulty is grounding objects and tracking progress, not planning (example in Sec.~S1).
Eight static tasks admit such references for every object they manipulate, and the reference plan scores 0.853 on them.
A 59-task extension covers the other categories but must also name objects that no reference singles out; our confirmatory set is its 26 tasks that refer to objects only by position.
We chose this subset after a pilot on the extension missed an archived criterion (Sec.~S29), so we archived our main claims for it as a new hypothesis and tested them with a new seed and a third model: the test shows whether the claims hold across seeds and models, not whether they generalize to new tasks.

\textbf{State track.}
It covers all 60 tasks; snapshots also give object positions and drawer openings, instructions name objects as in RoboCerebra, and images are $256\times256$.
Skills take object names and the executor knows true poses, so this track barely needs vision (removing the image changes Qwen3.8's scores by at most 0.02): it isolates the cost of time from perception and supplies the scale for prediction and diagnosis.

\subsection{Clocks and compute profiles}
\label{sec:clocks}

A model call $c$ has $n_\mathrm{in}$ input tokens, $n_\mathrm{hit}$ of them served from the prefix cache, and $n_\mathrm{out}$ output tokens.
A clock decides how much simulated time $\tau(c)$ the call costs.

\textbf{Wall and paused clocks.}
On the wall clock, $\tau(c)$ is the latency measured on specific hardware at a specific load.
On the paused clock, $\tau(c)=0$ and the world freezes while any call is in flight, as in standard embodied benchmarks: decision quality when thinking is free.

\textbf{Token clock.}
The world freezes during the call, then advances by
\begin{equation}
  \tau_k(c) = k\left(a + \frac{n_\mathrm{in}-n_\mathrm{hit}}{P} + \frac{n_\mathrm{out}}{D}\right)
  \label{eq:token}
\end{equation}
before the result is delivered.
The triple $(a,P,D)$ is a \emph{compute profile}: per-call overhead, prefill rate, and decode rate.
Because simulated time depends only on token counts, results do not depend on the machine that runs them.
With several calls in flight, each branch is charged as if it had its own accelerator (Sec.~S3).
Unlike token-time accounting that counts generated tokens only~\cite{wen2025realtime}, Eq.~\eqref{eq:token} charges overhead and uncached input, which make up over 95\% of the charge of Qwen3.8's one-token decisions.

\emph{Deployment profiles} are fit per model by non-negative least squares on the call logs of wall-clock runs ($R^2$ of 0.95--0.996 for seven models), and a \emph{standard profile} charges every model the same (Sec.~S3).

The scale $k$ puts the clocks on one axis: the paused clock is the limit $k\to0$, the wall clock is $k=1$ on the reference machine, and the token clock reaches any $k$, slower ($k>1$) or faster ($k<1$).

\textbf{Validity.}
An episode counts only if the simulator keeps to its schedule (Sec.~S34); of 54{,}255 episodes, 168 attempts (0.31\%) failed and were re-run, and one is excluded.

\subsection{Metrics}
\label{sec:metrics}

A real-time metric should say how much gets done by a given time and, when that is little, whether the decisions were poor or merely late: the first calls for a score with a time budget, the second for splitting it into quality and efficiency.

The \emph{score} of an episode is the fraction of subgoals completed, excluding subgoals already complete at the start.
The \emph{time-budget score} $S(B)$ counts only subgoals completed within the first $B$ seconds, so $S(300)$ is the full score.
We use $S(60)$ as the headline number.
Long budgets are forgiving: a random agent that picks uniformly among legal skills scores 0.60--0.64 at 300\,s on our task sets but 0.37--0.38 at 60\,s.

\textbf{Quality and efficiency.}
A paused benchmark reports the score an agent reaches when thinking is free, $S_\mathrm{paused}(B)$.
The real-time score is that score times the share of it that survives the clock:
\[
  S(B;k) \;=\; \underbrace{S_\mathrm{paused}(B)}_{\text{paused score}} \,\times\, \underbrace{E_k(B)}_{\text{decision efficiency}} .
\]
\emph{Decision efficiency} $E_k(B)=S(B;k)/S_\mathrm{paused}(B)$ is 1 when thinking costs no time and falls as thinking takes up more of the budget; Sec.~\ref{sec:model} gives it in closed form from one paused run.
Drawn as a rectangle, the paused score is the width, efficiency the height, and the real-time score the area (Fig.~\ref{fig:time}c): Qwen3.8's Slow agent scores 0.706 on the 26 tasks when paused and keeps 39\% of it at reference speed, 0.277.
To compare decisions across executors and task sets, we split the paused score further, $S_\mathrm{paused}=C\,Q$: the execution ceiling $C(B)$ is the reference plan's score on the same tasks, and \emph{decision quality} $Q(B)=S_\mathrm{paused}(B)/C(B)$ is the share of it that the agent's decisions reach.
On one task set $C$ is the same for every agent, so agents differ in $Q$ and $E$; $Q$ can slightly exceed 1, since agents retry failed skills, and $E$ through sampling noise.

Time enters through the \emph{think--act ratio} $\rho$, the seconds an agent's thinking blocks the robot per second of acting.

\subsection{Reference agents}
\label{sec:agents}

All agents share one prompt layout, so the branches of one model reuse the same prefix cache, which halves the uncached input of a fast decision (Sec.~S34).

\textbf{Fast agents} decide without thinking.
Fast$\cdot$Jev lists legal actions as lettered options and reads the distribution over the first token in one forward pass~\cite{yu2026visualjev}, mimicking decision models such as Jev~\cite{typesafe2026jev}.
Fast$\cdot$Text answers with one JSON action and a one- or two-sentence reason; we call these \emph{direct answers}.

\textbf{The slow agent,} Slow, thinks before every action, up to 4{,}096 tokens; a reply cut off at the limit is invalid, and the agent decides again.

\textbf{Combinations.}
Gated agents think only when a rule fires, such as an unsure fast decision (Sec.~S16).
\emph{Think-ahead} starts the next thought when a skill starts and acts at once if its answer still applies, and \emph{plan-first} holds the robot until one thought returns a full plan and replans only after a failure or when the plan runs out.
Two dual agents run a slow branch beside Fast$\cdot$Jev: in Dual$\cdot$Plan it thinks in the background and publishes full plans, a plan that passes a state check runs step by step, and a failed step returns control to the fast branch; in Dual$\cdot$Advice the slow branch (thinking off; on in Sec.~S7) injects one or two sentences of advice.
Finally, \emph{students} are one-token deciders trained offline on another agent's decisions (Sec.~\ref{sec:distill}).

\section{Thinking Time as a Time Warp}
\label{sec:model}

Running every agent at every hardware speed is costly and, for agents that stop the robot while they think, unnecessary: such an agent does the same things in the same order whether or not its thinking is charged, only later (Fig.~\ref{fig:teaser}b).
So we take one run recorded with the clock paused, push each subgoal later by the thinking time that preceded it, and read off the score at any speed; we call this shift a \emph{time warp}.

\textbf{The warp.}
Let a paused run complete its subgoals at times $t_1,\dots,t_n$ and make blocking model calls $c$, during which no skill runs, at times $t_c$ (for dual-branch agents, the fast branch's calls).
Charging each call its cost moves subgoal $i$ to
\begin{equation}
  \tilde t_i(k) = t_i + \sum_{c:\,t_c\le t_i} \tau_k(c),
  \label{eq:warp}
\end{equation}
and the predicted score $\hat S(B;k)$ is the fraction of subgoals with $\tilde t_i(k)\le B$.
Equation~\eqref{eq:warp} is exact, up to sampling noise, if the calls block, the world does not change while the agent thinks, and decisions do not depend on when they are made.
In Fig.~\ref{fig:teaser}b, Slow completes its seven subgoals in 34\,s when paused, with thinking that would cost 117\,s at reference speed; the warp moves them to 21--151\,s and predicts two within 60\,s at $k=1$, against three in the timed run.

\textbf{Efficiency from one paused run.}
If thinking is spread evenly over an episode, the time it is charged is a fixed multiple of the time spent acting, the think--act ratio $\rho$ (Sec.~\ref{sec:metrics}), about 3.5 in the example.
Charges scale with $k$ while token counts, to first order, do not, so $\rho(k)=k\,\rho(1)$ and
\begin{equation}
  S(B;k) \approx S_\mathrm{paused}\!\left(\frac{B}{1+k\,\rho(1)}\right):
  \label{eq:predict}
\end{equation}
thinking shrinks the budget by the factor $1+k\rho(1)$.
Decision efficiency (Sec.~\ref{sec:metrics}) is therefore
\begin{equation}
  E_k(B) \approx \frac{S_\mathrm{paused}\big(B/(1+k\,\rho(1))\big)}{S_\mathrm{paused}(B)} ,
  \label{eq:efficiency}
\end{equation}
which one paused run and a compute profile determine, with timed calls but no timed episodes.
If the paused run completes its subgoals at a steady pace over $T_\mathrm{act}$ seconds of acting, and its calls up to then would be charged $T_\mathrm{think}$ seconds at reference speed, so that $\rho(1)=T_\mathrm{think}/T_\mathrm{act}$, Eq.~\eqref{eq:efficiency} reads
\[
  E_k(B) \approx \min\!\left(1,\; \frac{B}{T_\mathrm{act}+k\,T_\mathrm{think}}\right) \qquad (B\ge T_\mathrm{act}):
\]
the agent needs $T_\mathrm{act}+k\,T_\mathrm{think}$ seconds, and its efficiency is the share of that time the budget covers.
Qwen3.8's Slow agent on the 26 tasks acts for 31\,s per episode and would think for 123\,s, so 60\,s cover about 40\% of the 154\,s it needs.

\textbf{When slow reasoning pays.}
On one executor, a slow agent $s$ beats a fast one $f$ exactly when its relative gain in quality exceeds its relative loss in efficiency:
\begin{equation}
  \frac{Q_s}{Q_f} \;>\; \frac{E_{k,f}}{E_{k,s}} .
  \label{eq:pays}
\end{equation}
With measured efficiencies this is an identity; its use is that Eq.~\eqref{eq:efficiency} predicts both sides from paused runs.
The break-even speed $k^*(B)$ is the largest $k$ at which it holds, and replaying both agents' paused runs at increasing $k$ gives it.
Skills $m$ times slower act like compute $m$ times faster on an $m$ times longer budget (Sec.~S31): how fast a robot must think is relative to how fast it acts.

\textbf{Limits.}
The warp charges lateness only as delay.
Where a late plan no longer fits the state or a late decision is wrong, it over-predicts, and a residual above noise flags a cost of lateness beyond delay (Sec.~\ref{sec:warp}).

\section{Experiments}
\label{sec:results}

We ask which of fast and slow reasoning wins once time is charged (Sec.~\ref{sec:pays}), whether paused runs predict the outcome (Sec.~\ref{sec:warp}), when slow reasoning pays (Sec.~\ref{sec:breakeven}), and when combining the two pays (Sec.~\ref{sec:cheap}).

\textbf{Setup.}
We run eight open models served with vLLM on NVIDIA H20 GPUs, our reference hardware: Qwen3.8 (27B), DeepSeek-V4.1 Flash, Gemma-4 (31B, E4B), and Qwen3-VL (32B, 8B, 4B, 2B).
For the first three, a median thought of 800--1{,}700 tokens costs 7--29\,s on this hardware and a direct answer 0.8--2.6\,s, against 3.7\,s for a median skill (Fig.~\ref{fig:overview}).
Qwen3.8 and V4.1 run the single and dual agents on both tracks, and the other models the agents without thinking on the state track (Sec.~S23).
Through OpenRouter we add five closed models on the eight visual tasks, GPT-6 Luna with its decision mode~\cite{openai2026decisions}, the decision model Jev-1.14~\cite{typesafe2026jev}, and three frontier models, each timed by a profile fit to its API latencies (Table~\ref{tab:api}; Secs.~S20 and~S27).
Visual-track runs use the paused clock and token clocks at $k=1$ and $k=4$ with H20 deployment profiles, with three seeds on the eight tasks and, on the 26 confirmatory tasks, a new seed and Gemma-4 31B as a third model.
State-track runs use three seeds per clock and the standard profile; compute sweeps use deployment profiles at up to four speeds ($k\in\{\frac14,1,4,16\}$), one seed.

\textbf{Statistics.}
Differences are paired by task.
Comparisons whose criteria we archived, with a hash, before running them are confirmatory and marked \emph{archived}; 139 of 198 archived predictions held (Sec.~S32), and all other analyses are exploratory and uncorrected.
The 60 tasks share 28 distinct goals (Sec.~S2), so 95\% bootstrap CIs resample goals; on the 26 tasks we resample their 11 goal clusters, correct across models with Holm's method, and check with exact sign tests over clusters.
On the eight visual tasks we average seeds per task, use exact sign-flip tests, and report how many tasks improve and worsen (\eg, 7/0).

\begin{table*}[t]
  \centering
  \scriptsize
  \setlength{\tabcolsep}{4.2pt}
  \begin{tabular}{@{}lccccccccc@{\hspace{10pt}}cccccc@{}}
    \toprule
    & \multicolumn{9}{c}{26 confirmatory tasks, new seed} & \multicolumn{6}{c}{Eight tasks, three seeds} \\
    \cmidrule(lr){2-10}\cmidrule(l){11-16}
    & \multicolumn{3}{c}{Qwen3.8} & \multicolumn{3}{c}{DeepSeek-V4.1} & \multicolumn{3}{c}{Gemma-4 31B} & \multicolumn{3}{c}{Qwen3.8} & \multicolumn{3}{c}{DeepSeek-V4.1} \\
    \cmidrule(lr){2-4}\cmidrule(lr){5-7}\cmidrule(lr){8-10}\cmidrule(lr){11-13}\cmidrule(l){14-16}
    Agent & P & $k{=}1$ & $k{=}4$ & P & $k{=}1$ & $k{=}4$ & P & $k{=}1$ & $k{=}4$ & P & $k{=}1$ & $k{=}4$ & P & $k{=}1$ & $k{=}4$ \\
    \midrule
    Fast$\cdot$Jev & .450 & .483 & .432 & .467 & .484 & .457 & .656 & .658 & \textbf{.609} & .633 & .611 & .570 & .650 & .636 & .614 \\
    Fast$\cdot$Text & .618 & \textbf{.618} & \textbf{.479} & .685 & \textbf{.636} & \textbf{.507} & .722 & \textbf{.662} & .443 & .736 & .740 & .600 & .781 & .750 & .670 \\
    Slow & .706 & .277 & .049 & .718 & .458 & .209 & \textbf{.801} & .360 & .115 & .864 & .444 & .103 & \textbf{.878} & .617 & .302 \\
    Think-ahead & .717 & .365 & .061 & \textbf{.752} & .578 & .288 & .790 & .421 & .103 & .871 & .525 & .113 & \textbf{.878} & .756 & .352 \\
    Plan-first & \textbf{.766} & .519 & .000 & .742 & .625 & .353 & .727 & .568 & .045 & .864 & .672 & .024 & \textbf{.878} & \textbf{.849} & .595 \\
    Dual$\cdot$Plan & -- & -- & -- & -- & -- & -- & -- & -- & -- & \textbf{.876} & .704 & .578 & .871 & .682 & .602 \\
    Dual$\cdot$Advice & -- & -- & -- & -- & -- & -- & -- & -- & -- & .690 & .625 & .656 & .656 & .547 & .572 \\
    \midrule
    Student: Qwen3-VL-8B & -- & -- & -- & -- & -- & -- & -- & -- & -- & .787 & .773 & \textbf{.781} & .781 & .775 & \textbf{.814} \\
    Student: Qwen3.8 & -- & -- & -- & -- & -- & -- & -- & -- & -- & .783 & \textbf{.808} & .772 & .772 & .769 & .738 \\
    \bottomrule
  \end{tabular}
  \caption{Visual reasoning track: $S(60)$ paused (P) and on token clocks at $k=1$ and 4 (H20 deployment profiles). Left: 26 confirmatory tasks, seed 3; right: eight tasks, seeds 2--4, with students distilled from the column model's Slow agent on other goals. --: not run; bold: column maxima, not significance. Random agent: .372 and .379; $S(300)$: Secs.~S18 and S22.}
  \label{tab:visual}
\end{table*}

\subsection{Fast or slow: time reverses the ranking}
\label{sec:pays}

\begin{figure*}[t]
  \centering
  \centering\includegraphics[width=0.461\linewidth]{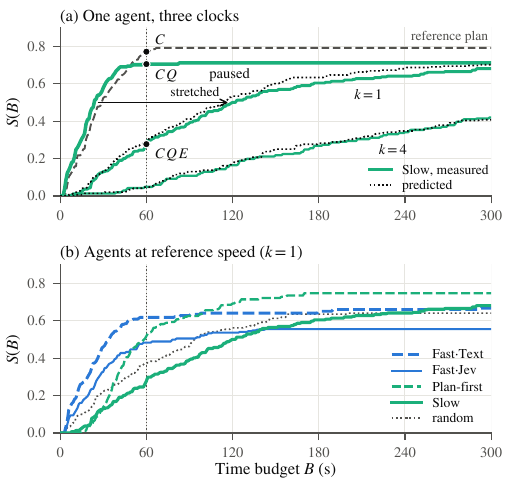}\hspace{0.03\linewidth}\includegraphics[width=0.447\linewidth]{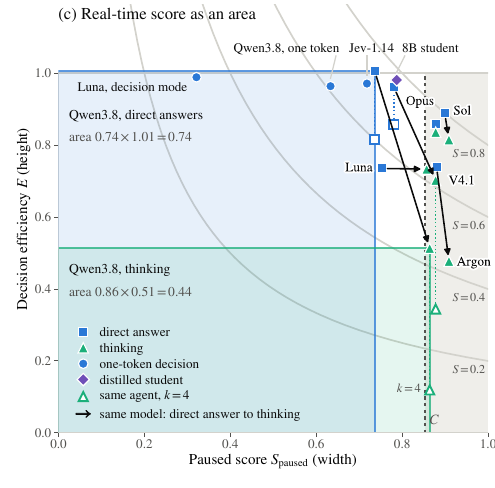}
  \caption{Charging time. (a) One Slow agent under three clocks (Qwen3.8, 26 confirmatory tasks): charging thinking time stretches the paused curve to the right, as replaying the paused run predicts (dotted); the dots at 60\,s mark the reference plan's score $C$, the paused score $C\,Q$, and the timed score $C\,Q\,E$. (b) The same tasks at reference speed. (c) The eight tasks at 60\,s: a marker is the corner of a rectangle whose width is the paused score and whose height is decision efficiency, so its area is the real-time score (drawn for Qwen3.8; gray curves: equal areas). Arrows run from a model's direct answers to its thinking; hollow markers: $k=4$; closed models at API speed.}
  \label{fig:time}
\end{figure*}

\textbf{When time is free, slow reasoning decides better.}
On the visual track Slow beats Fast$\cdot$Jev at 60\,s for every model (Table~\ref{tab:visual}), by 0.15--0.26 on the 26 tasks and by 0.23 on the eight.
The gap on the 26 tasks is archived, significant after Holm correction, and positive in at least 9 of the 11 goal clusters.
Slow decides about as well as the reference plan: its decision quality on the 26 tasks is 0.91--1.04, against 0.80--0.94 for Fast$\cdot$Text and 0.58--0.85 for Fast$\cdot$Jev (Fig.~\ref{fig:time}a).
Most of the gain already comes with a short reason, since Slow leads Fast$\cdot$Text by only 0.03--0.09 on the 26 tasks (CIs include 0) and by 0.10--0.13 on the eight.
The gain depends on inference in the image: without it Slow loses 0.25--0.48 at 300\,s, and on the state track thinking adds 0.002 for Qwen3.8 and 0.052 for V4.1 (Sec.~S21).

\textbf{Under time, fast decisions win.}
\label{sec:flip}
Once its time is charged, Slow keeps only part of its score.
On the 26 tasks its decision efficiency within 60\,s is 0.39--0.64 at reference speed and 0.07--0.29 at $k=4$, while Fast$\cdot$Text keeps 0.92--1.00 and 0.61--0.77 (Fig.~\ref{fig:time}).
Slow therefore trails Fast$\cdot$Text at 60\,s by 0.18--0.34 at reference speed, several times its paused lead, and by 0.30--0.43 at $k=4$; both gaps are archived and significant after Holm correction.
At $k=4$ it scores below the random agent for every model.

\begin{table}[t]
  \centering
  \scriptsize
  \setlength{\tabcolsep}{2.3pt}
  \begin{tabular}{@{}lccccccccc@{}}
    \toprule
    & \multicolumn{3}{c}{Fast$\cdot$Jev} & \multicolumn{3}{c}{Fast$\cdot$Text} & \multicolumn{3}{c}{Slow} \\
    \cmidrule(lr){2-4}\cmidrule(lr){5-7}\cmidrule(l){8-10}
    Model & P & T & s & P & T & s & P & T & s \\
    \midrule
    Jev-1.14 & .718 & .697 & 1.0 & -- & -- & -- & -- & -- & -- \\
    GPT-6 Luna & .321 & .318 & 1.3 & .753 & .554 & 3.3 & .857 & .629 & 6.9 \\
    GPT-6.1 Sol & -- & -- & -- & \textbf{.899} & \textbf{.799} & 5.7 & \textbf{.909} & \textbf{.741} & 7.6 \\
    Claude Opus 5.5 & -- & -- & -- & .878 & .754 & 6.3 & .878 & .734 & 7.6 \\
    Gemini 4 Argon & -- & -- & -- & .880 & .651 & 7.7 & \textbf{.909} & .434 & 13.3 \\
    \midrule
    Qwen3.8 & .633 & .611 & 0.4 & .736 & .740 & 1.3 & .864 & .444 & 14.1 \\
    DeepSeek-V4.1 & .650 & .636 & 0.3 & .781 & .750 & 0.9 & .878 & .617 & 8.2 \\
    8B student & \textbf{.787} & \textbf{.773} & 0.1 & -- & -- & -- & -- & -- & -- \\
    \bottomrule
  \end{tabular}
  \caption{The eight visual tasks (three seeds): $S(60)$ paused (P) and timed (T), and median seconds charged per decision (s). Closed models are timed by profiles fit to their API latencies, open models by H20 profiles at $k=1$; for Jev-1.14 and Luna, Fast$\cdot$Jev is the decision API.}
  \label{tab:api}
\end{table}

\begin{figure*}[t]
  \centering
  \includegraphics[width=\linewidth]{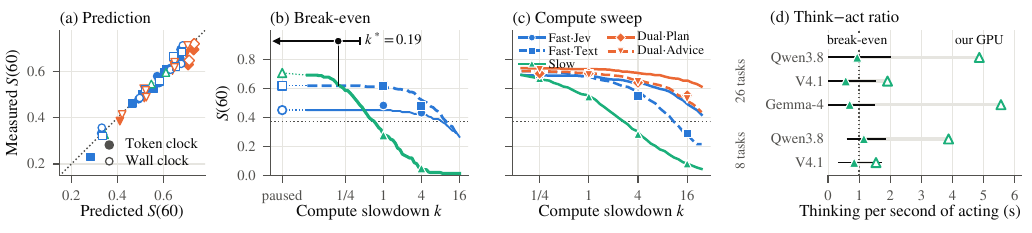}
  \caption{Prediction, break-even, and limits. (a) Predicted and measured 60\,s scores from one paused run for 22 model--agent configurations. (b) Qwen3.8 on the 26 tasks: lines replay paused runs, markers are timed (filled) and paused (hollow) runs; Slow falls below Fast$\cdot$Text at the break-even speed $k^*$ (dot; bar: 95\% CI, open where Slow may never tie). (c) Qwen3.8 on the state track: Dual$\cdot$Plan falls below its prediction as compute slows. (d) Slow's think--act ratio on our GPU (hollow) and at break-even (filled; bars: 95\% CIs).}
  \label{fig:predict}
\end{figure*}

\textbf{Robustness.}
Whole tasks show the same reversal: within 60\,s, Slow completes 38--42\% of the 26 tasks when paused but at most 15\% at $k=1$ and none at $k=4$, against 19--31\% and 4--19\% for Fast$\cdot$Text (Sec.~S12).
So do the eight tasks and all 59 tasks of the extension (archived; Sec.~S29).

\emph{Closed models} show the same trade-off on the eight tasks (Table~\ref{tab:api}; Fig.~\ref{fig:time}c).
Reasoning adds at most 0.03 to three frontier models when paused but lowers their 60\,s scores by 0.02--0.22 at API speed.
GPT-6 Luna gains 0.10 from thinking when paused and still 0.075 at API speed, because its direct answers keep no more of their score than its thoughts (74\% and 73\%; Sec.~S27).
A decision interface is efficient but does not by itself decide well: Jev-1.14 keeps 97\% of its paused score yet trails every model's direct answers when time is free, and Luna's decision mode scores 0.32.

\emph{Executor.}
In an archived control we reran all three models on the 26 tasks with every physically failed skill forced to succeed (Sec.~S33).
The execution ceiling rises from 0.77 to 0.95, while for Slow and Fast$\cdot$Text decision quality changes by at most 0.07 and efficiency at reference speed by at most 0.04 (CIs include 0).
Slow still trails Fast$\cdot$Text, by 0.16--0.41 at reference speed and 0.40--0.60 at $k=4$, against 0.18--0.34 and 0.30--0.43 before, and its break-even speed does not improve ($k^*=0.11$--0.27 against 0.12--0.30; Sec.~\ref{sec:breakeven}); all 15 archived criteria held.

\emph{Instructions.}
Stating only the goal on the eight tasks does not make thinking pay (Sec.~S35): Slow makes no ordering errors, against 54 for Fast$\cdot$Text, yet its paused lead at 60\,s shrinks from 0.10--0.13 to 0.05--0.07 and $k^*$ falls from 0.30--0.55 to 0.21--0.32, against our archived predictions.

\subsection{One paused run predicts timed scores}
\label{sec:warp}

For agents whose calls block, the warp predicts timed scores, and hence decision efficiency, from one paused run (Figs.~\ref{fig:time}a and~\ref{fig:predict}a).
We check this in three steps.
First, the token clock reproduces the wall clock: for Qwen3.8 at the same load, the two differ by 0.000 at 60\,s over 180 paired episodes (CI [$-$0.018, 0.018]).
Second, the prediction is accurate: across 22 model--agent configurations and budgets of 30--300\,s, $\hat S(B)$ from a single paused seed matches the three-seed mean with a mean absolute error (MAE) of 0.013--0.022, against 0.083 at 60\,s for the paused score itself.
Third, it holds for predictions archived before any timed result, also on other hardware: their MAE is 0.016--0.031 on the compute sweeps of four models (Fig.~\ref{fig:predict}c; Sec.~S24), 0.005 on an RTX A6000, and 0.016 on the 59 visual tasks, and errors stay within 0.032 on an RTX PRO 5000, whose profile has another shape (Secs.~S3 and~S29).
The exception is V4.1's plan-first, over-predicted by 0.066 (Sec.~S18).
Efficiency is predicted as well: on the visual track, Eq.~\eqref{eq:efficiency} with one think--act ratio per episode predicts the efficiency of the three single agents with an MAE of 0.035 (Sec.~S33).

\textbf{Where it fails.}
\label{sec:events}
The warp over-predicts where lateness has consequences of its own (Sec.~\ref{sec:model}).
\emph{Late plans.}
Qwen3.8's Slow, whose decisions all block the robot, is predicted within 0.015 at every speed.
Dual$\cdot$Plan is over-predicted more as compute slows, by up to 0.101 and 0.135 at $k=16$ (Fig.~\ref{fig:predict}c), consistent with plans that arrive later and less often: from $k=1$ to 16, the episodes that adopt any plan fall from 52 to 18 of 60 (Sec.~S5).
\emph{Deadlines.}
With rule-generated events that a reactive oracle can solve, the warp over-predicts Slow by 0.14--0.25 on 6 hand-built state-track tasks, against 0.01--0.12 for Fast$\cdot$Jev (Sec.~S8).
A larger archived test on the visual track gives 0.07--0.11 at 300\,s, not significant after correction, so the archived criterion failed (Sec.~S9).

\subsection{When slow reasoning pays}
\label{sec:breakeven}

On the 26 tasks Slow's quality is 5--14\% above Fast$\cdot$Text's, but at reference speed Fast$\cdot$Text is 1.5--2.5 times as efficient, so by Eq.~\eqref{eq:pays} slow reasoning loses, as the criterion predicts from paused runs in all ten cases (Sec.~S33).

\textbf{Faster compute.}
Replaying the paused runs at compute from 16 times faster to 16 times slower than ours (Fig.~\ref{fig:predict}b), Slow ties Fast$\cdot$Text within 60\,s only with compute 1.8--8 times faster ($k^*=0.12$--0.55 over both task sets; Sec.~S14).
These are point estimates: on the eight tasks the 95\% CIs span 2.2--5.7 and 1.1--3.7 times faster for Qwen3.8 and V4.1; on the 26 tasks, where Slow's paused lead over Fast$\cdot$Text is not significant, they have no upper end, as Slow never ties in 14--22\% of resamples.
As think--act ratios the five break-even points fall at 0.6--1.2 (Fig.~\ref{fig:predict}d), a thought about as long as the skill it selects.
On our hardware Slow thinks 1.5--5.6\,s per second of acting, against 3--16 for frontier models driving a real arm~\cite{aa2026robotics}.

\textbf{Longer budgets} absorb more of the stretch.
At reference speed Qwen3.8's Slow stops trailing Fast$\cdot$Jev after 139\,s and Fast$\cdot$Text after 256\,s on the 26 tasks (Fig.~\ref{fig:time}b), and within 300\,s Slow's efficiency is 0.87--0.96 and the two agents differ by at most 0.04 (CIs include 0; Secs.~S13 and~S14).

\subsection{Combining fast and slow reasoning}
\label{sec:cheap}

Between deciding at once and thinking at every step lie four ways to combine the two: think only at some steps, reschedule thinking so that it blocks the robot less, run a slow branch beside a fast one, or train the fast decider on good decisions before deployment.

\textbf{Selective thinking.}
\label{sec:hetero}
On the eight tasks, thinking only when the fast decision is unsure recovers about half of Slow's paused gain and beats Slow within 60\,s by 0.05--0.08 at reference speed, but it still trails Fast$\cdot$Text, as do gates on subgoal starts or failures and token caps in the style of PACE~\cite{huang2026pace} (Secs.~S16, S17, and~S19).
With 300\,s at $k=1$, thinking at subgoal starts is Qwen3.8's best agent (0.829, against 0.800 for Slow and 0.754 for Fast$\cdot$Text): selective thinking pays once the budget absorbs its latency.

\textbf{Rescheduling thought} raises efficiency at $k=1$, from 0.39--0.64 to 0.51--0.77 for think-ahead and 0.68--0.84 for plan-first, yet on the 26 tasks plan-first still trails Fast$\cdot$Text by 0.01--0.10 (archived), and at $k=4$ both trail it by 0.15--0.48; V4.1's plan-first led on the eight tasks but not on the 26 (Sec.~S18).

\textbf{A slow branch beside a fast one} can fix only the decision errors its fast branch makes, and only if it answers within seconds.
On the state track, an oracle slow branch with perfect content and no latency adds 0.197 to an 8B fast branch and 0.088 to V4.1's at 300\,s, but only 0.028 to Qwen3.8's (CI includes 0); across 28 fast--slow pairs the gain falls as the fast branch gets stronger ($r=-0.75$; Sec.~S15).
\label{sec:branches}
The gain also fades with latency: the oracle's 60\,s gain for 8B is 0.192 at 3\,s, 0.107 at 10\,s, and 0.003 at 30\,s.
On the eight tasks Dual$\cdot$Plan raises Fast$\cdot$Jev's 60\,s score by 0.05--0.09 at reference speed and by at most 0.01 at $k=4$, yet does not pass Fast$\cdot$Text, whose short reason costs about a second, and injected advice is unreliable ($-$0.09 to $+$0.09; Table~\ref{tab:visual}).

\textbf{Distillation}
\label{sec:distill}
moves good decisions into a fast decider offline, at the efficiency of a one-token decision.
We trained one-token deciders with LoRA to rank a teacher's chosen option first, on 1{,}614 of its decisions for other goals, and tested them on 22 tasks whose goals were held out, including the eight visual tasks (Sec.~S30).
These students keep nine-tenths of Slow's quality at full efficiency (Fig.~\ref{fig:time}c), so they lose at most 0.10 at any speed we tested, against up to 0.76 for Slow.
With Qwen3.8's Slow as teacher, an 8B student scores 0.773 and 0.781 at 60\,s at $k=1$ and 4, above Fast$\cdot$Text and the decision model Jev-1.14 (0.697 at API speed; Table~\ref{tab:api}); training raised its paused 300\,s score on the eight tasks from 0.452 to 0.808 (archived; 7/0, $p=0.016$).

Students see only the chosen options, never the teacher's reasoning, and good labels do not need long thinking: with one set of states relabeled by six sources (archived; Sec.~S30), oracle labels teach no better than long thinking (0.771 against 0.765 at 300\,s), a teacher that states a short reason comes within 0.044 of it (CI [$-$0.048, 0.142]), and answers without a reason (0.644) or one-token decisions (0.543) teach less.

\section{Conclusion}
\label{sec:discussion}

Charging thinking time turns the choice between fast and slow reasoning into a trade-off that can be measured: a real-time score is a paused score times a decision efficiency, and one paused run predicts the efficiency.
On our tasks deciding at once wins under short budgets, and thinking at every step catches up where decisions need inference and either the budget is several minutes or a thought takes about as long as the action it selects, which needs 1.8--8 times our compute.
A slow branch beside a fast one can fix only the decision errors its fast branch makes, and only within seconds, while distillation moves most of the slow agent's quality into the fast decider offline.
Better gates and faster hardware will move these boundaries, and the benchmark measures where they lie.
Code is available at \url{https://github.com/Vincent-Leon/ThinkTime-Bench} and the leaderboard at \url{https://vincent-leon.github.io/ThinkTime-Bench/}; logs will be released.

\textbf{Limitations.}
We study decision layers that act every 0.2--1\,s on a scripted executor in simulation, not motor control or onboard hardware, and our instructions list the steps, so the visual track tests grounding and progress tracking under time, not planning.
Token clocks scale a compute profile uniformly with $k$, but real accelerators also differ in its shape; the warp still held on two other GPUs (Sec.~\ref{sec:warp}).

\section*{LLM Usage Statement}
We used LLM-based coding and writing assistants: Claude Code (Anthropic) running Claude Opus, and GPT models (OpenAI).
They served mainly to write and debug code (benchmark, agents, analyses), run and monitor experiments, compute the statistics, draw figures, and help with the literature and the text, all under the authors' direction.
The authors designed the study and the benchmark, fixed the archived criteria and the claims before the data existed, checked the reported numbers against the logs, and take full responsibility for the paper.
The language models evaluated in Sec.~\ref{sec:results} are the subject of the study and are listed there.

{
    \small
    \bibliographystyle{ieeenat_fullname}
    \bibliography{main}

\begin{thebibliography}{43}
\providecommand{\natexlab}[1]{#1}
\providecommand{\url}[1]{\texttt{#1}}
\expandafter\ifx\csname urlstyle\endcsname\relax
  \providecommand{\doi}[1]{doi: #1}\else
  \providecommand{\doi}{doi: \begingroup \urlstyle{rm}\Url}\fi

\bibitem[{Artificial Analysis}(2026)]{aa2026robotics}
{Artificial Analysis}.
\newblock Welcome to the era of embodied {AI}: Introducing {AA-Robotics} v0.1.
\newblock \url{https://artificialanalysis.ai/articles/aa-robotics}, 2026.

\bibitem[Black et~al.(2025)Black, Galliker, and Levine]{black2025rtc}
Kevin Black, Manuel~Y. Galliker, and Sergey Levine.
\newblock Real-time execution of action chunking flow policies.
\newblock In \emph{NeurIPS}, 2025.

\bibitem[Chen et~al.(2025{\natexlab{a}})Chen, Liu, Gu, Liu, Zhang, Li, He, Guo,
  Fu, Zhang, and Heng]{chen2025fis}
Hao Chen, Jiaming Liu, Chenyang Gu, Zhuoyang Liu, Renrui Zhang, Xiaoqi Li, Xiao
  He, Yandong Guo, Chi-Wing Fu, Shanghang Zhang, and Pheng-Ann Heng.
\newblock Fast-in-slow: A dual-system foundation model unifying fast
  manipulation within slow reasoning.
\newblock In \emph{NeurIPS}, 2025{\natexlab{a}}.

\bibitem[Chen et~al.(2026)Chen, Liu, An, Wang, and Zhou]{chen2026system1arena}
Tianyu Chen, Xinyang Liu, Ruyi An, Zhendong Wang, and Mingyuan Zhou.
\newblock {System1-Arena}: Which decisions can be left to {System 1}?
\newblock arXiv:2610.21244, 2026.

\bibitem[Chen et~al.(2025{\natexlab{b}})Chen, Belkhale, Mirchandani, Mees,
  Driess, Pertsch, and Levine]{chen2025ecotlite}
William Chen, Suneel Belkhale, Suvir Mirchandani, Oier Mees, Danny Driess, Karl
  Pertsch, and Sergey Levine.
\newblock Training strategies for efficient embodied reasoning.
\newblock arXiv:2505.08243, 2025{\natexlab{b}}.

\bibitem[Cuadron et~al.(2025)Cuadron, Li, Ma, Wang, Wang, Zhuang, Liu,
  Schroeder, Xia, Mao, Thumiger, Desai, Stoica, Klimovic, Neubig, and
  Gonzalez]{cuadron2025overthinking}
Alejandro Cuadron, Dacheng Li, Wenjie Ma, Xingyao Wang, Yichuan Wang, Siyuan
  Zhuang, Shu Liu, Luis~Gaspar Schroeder, Tian Xia, Huanzhi Mao, Nicholas
  Thumiger, Aditya Desai, Ion Stoica, Ana Klimovic, Graham Neubig, and
  Joseph~E. Gonzalez.
\newblock The danger of overthinking: Examining the reasoning-action dilemma in
  agentic tasks.
\newblock arXiv:2502.08235, 2025.

\bibitem[Dean and Boddy(1988)]{dean1988timedependent}
Thomas Dean and Mark Boddy.
\newblock An analysis of time-dependent planning.
\newblock In \emph{Proceedings of the AAAI Conference on Artificial
  Intelligence}, pages 49--54, 1988.

\bibitem[{Dimensional}(2026)]{dimensional2026jevnav}
{Dimensional}.
\newblock Can {Jev} nav? system-one navigation.
\newblock \url{https://research.dimensional.org/system-one-navigation/}, 2026.

\bibitem[{Figure AI}(2025)]{figure2025helix}
{Figure AI}.
\newblock Helix: A vision-language-action model for generalist humanoid
  control.
\newblock \url{https://figure.ai/news/helix}, 2025.

\bibitem[Froger et~al.(2026)Froger, Andrews, Bettini, Budhiraja, Cabral, Do,
  Garreau, Gaya, Lauren{\c{c}}on, Lecanu, Malkan, Mekala, M{\'e}nard,
  {Moreno-Torres Bertran}, Piterbarg, Plekhanov, Rita, Rusakov, Vorotilov,
  Wang, Yu, Benhalloum, Mialon, and Scialom]{froger2026gaia2}
Romain Froger, Pierre Andrews, Matteo Bettini, Amar Budhiraja, Ricardo~Silveira
  Cabral, Virginie Do, Emilien Garreau, Jean-Baptiste Gaya, Hugo
  Lauren{\c{c}}on, Maxime Lecanu, Kunal Malkan, Dheeraj Mekala, Pierre
  M{\'e}nard, Gerard {Moreno-Torres Bertran}, Ulyana Piterbarg, Mikhail
  Plekhanov, Mathieu Rita, Andrey Rusakov, Vladislav Vorotilov, Mengjue Wang,
  Ian Yu, Amine Benhalloum, Gr{\'e}goire Mialon, and Thomas Scialom.
\newblock Gaia2: Benchmarking {LLM} agents on dynamic and asynchronous
  environments.
\newblock In \emph{ICLR}, 2026.

\bibitem[Han et~al.(2025)Han, Qiu, Liao, Huang, Gao, Yan, and
  Liu]{han2025robocerebra}
Songhao Han, Boxiang Qiu, Yue Liao, Siyuan Huang, Chen Gao, Shuicheng Yan, and
  Si Liu.
\newblock {RoboCerebra}: A large-scale benchmark for long-horizon robotic
  manipulation evaluation.
\newblock In \emph{NeurIPS}, 2025.

\bibitem[Hinton et~al.(2015)Hinton, Vinyals, and Dean]{hinton2015distilling}
Geoffrey Hinton, Oriol Vinyals, and Jeff Dean.
\newblock Distilling the knowledge in a neural network.
\newblock In \emph{NIPS Deep Learning and Representation Learning Workshop},
  2015.

\bibitem[Ho et~al.(2023)Ho, Schmid, and Yun]{ho2023reasoning}
Namgyu Ho, Laura Schmid, and Se-Young Yun.
\newblock Large language models are reasoning teachers.
\newblock In \emph{ACL}, 2023.

\bibitem[Hsieh et~al.(2023)Hsieh, Li, Yeh, Nakhost, Fujii, Ratner, Krishna,
  Lee, and Pfister]{hsieh2023distilling}
Cheng-Yu Hsieh, Chun-Liang Li, Chih-Kuan Yeh, Hootan Nakhost, Yasuhisa Fujii,
  Alexander Ratner, Ranjay Krishna, Chen-Yu Lee, and Tomas Pfister.
\newblock Distilling step-by-step! {O}utperforming larger language models with
  less training data and smaller model sizes.
\newblock In \emph{Findings of ACL}, 2023.

\bibitem[Huang et~al.(2026{\natexlab{a}})Huang, Ying, Ma, Yuan, Gao, Huang,
  Mao, Zhang, Ti, Tian, Shi, Zhao, Zhang, Cui, Wang, Liu, and
  Zhang]{huang2026pace}
Yuchen Huang, Xijiang Ying, Zhenhua Ma, Xiaxiang Yuan, Zhijie Gao, Jiayi Huang,
  Ruichi Mao, Jiazheng Zhang, Hongsheng Ti, Maotao Tian, Rong Shi, Lu Zhao,
  Shizhuang Zhang, Zhuo Cui, He Wang, Ling Liu, and Wei Zhang.
\newblock {PACE}: Adaptive budget allocation for time-efficient embodied
  planning.
\newblock arXiv:2608.03034, 2026{\natexlab{a}}.

\bibitem[Huang et~al.(2026{\natexlab{b}})Huang, Zhang, Liu, Song, Tang, and
  Ma]{huang2026tic}
Zhiyu Huang, Yun Zhang, Johnson Liu, Rui Song, Chen Tang, and Jiaqi Ma.
\newblock {TIC-VLA}: A think-in-control vision-language-action model for robot
  navigation in dynamic environments.
\newblock In \emph{ICML}, 2026{\natexlab{b}}.

\bibitem[Kahneman(2011)]{kahneman2011thinking}
Daniel Kahneman.
\newblock \emph{Thinking, Fast and Slow}.
\newblock Farrar, Straus and Giroux, 2011.

\bibitem[Kang et~al.(2025)Kang, Zhang, Cai, Xu, Krishna, Du, and
  Weissman]{kang2025winfast}
Hao Kang, Qingru Zhang, Han Cai, Weiyuan Xu, Tushar Krishna, Yilun Du, and
  Tsachy Weissman.
\newblock Win fast or lose slow: Balancing speed and accuracy in
  latency-sensitive decisions of {LLMs}.
\newblock In \emph{NeurIPS}, 2025.

\bibitem[Kim et~al.(2026)Kim, Wu, and Tambe]{kim2026agenticcache}
Hojoon Kim, Yuheng Wu, and Thierry Tambe.
\newblock {AgenticCache}: Cache-driven asynchronous planning for embodied {AI}
  agents.
\newblock In \emph{MLSys}, 2026.

\bibitem[Li et~al.(2020)Li, Wang, and Ramanan]{li2020streaming}
Mengtian Li, Yu-Xiong Wang, and Deva Ramanan.
\newblock Towards streaming perception.
\newblock In \emph{ECCV}, 2020.

\bibitem[Li et~al.(2024)Li, Zhao, Wang, Wang, Zhou, Srivastava, Gokmen, Lee,
  Li, Zhang, Liu, Liang, Fei-Fei, Mao, and Wu]{li2024eai}
Manling Li, Shiyu Zhao, Qineng Wang, Kangrui Wang, Yu Zhou, Sanjana Srivastava,
  Cem Gokmen, Tony Lee, Li~Erran Li, Ruohan Zhang, Weiyu Liu, Percy Liang, Li
  Fei-Fei, Jiayuan Mao, and Jiajun Wu.
\newblock Embodied agent interface: Benchmarking {LLM}s for embodied decision
  making.
\newblock In \emph{NeurIPS}, 2024.

\bibitem[Li et~al.(2026)Li, Yang, Zhao, and Rasouli]{li2026robodyna}
Zhiyuan Li, Ruiheng Yang, Xuan Zhao, and Amir Rasouli.
\newblock Benchmarking robotic manipulation under physically realistic
  dynamics.
\newblock In \emph{NeurIPS Workshop on Robot Learning with World Models}, 2026.

\bibitem[Lin et~al.(2026)Lin, Qian, Liu, Huang, Wang, Huang, Li, Zhang, Hu,
  Zhu, Wang, and Qi]{lin2026omnigamearena}
Mingxian Lin, Shengju Qian, Yuqi Liu, Yi-Hua Huang, Yiyu Wang, Wei Huang,
  Yitang Li, Fan Zhang, Zeyu Hu, Lingting Zhu, Xin Wang, and Xiaojuan Qi.
\newblock {OmniGameArena}: A unified {UE5} benchmark for {VLM} game agents with
  improvement dynamics.
\newblock arXiv:2606.09826, 2026.

\bibitem[Liu et~al.(2023)Liu, Zhu, Gao, Feng, Liu, Zhu, and
  Stone]{liu2023libero}
Bo Liu, Yifeng Zhu, Chongkai Gao, Yihao Feng, Qiang Liu, Yuke Zhu, and Peter
  Stone.
\newblock {LIBERO}: Benchmarking knowledge transfer for lifelong robot
  learning.
\newblock In \emph{NeurIPS}, 2023.

\bibitem[{OpenAI}(2026)]{openai2026decisions}
{OpenAI}.
\newblock {GPT-6 Luna} decisions.
\newblock Served as \texttt{openai/gpt-6-luna-decisions},
  \url{https://openrouter.ai/openai/gpt-6-luna-decisions}, 2026.

\bibitem[Pan et~al.(2026)Pan, Li, Shen, Ding, Tang, and
  Zhang]{pan2026worldwontwait}
Ningxin Pan, Hanyu Li, Yeqing Shen, Ning Ding, Yehui Tang, and Wentao Zhang.
\newblock The world won't wait: Evaluating and teaching agents under a live
  clock.
\newblock arXiv:2610.20665, 2026.

\bibitem[Ren et~al.(2023)Ren, Dixit, Bodrova, Singh, Tu, Brown, Xu, Takayama,
  Xia, Varley, Xu, Sadigh, Zeng, and Majumdar]{ren2023knowno}
Allen~Z. Ren, Anushri Dixit, Alexandra Bodrova, Sumeet Singh, Stephen Tu, Noah
  Brown, Peng Xu, Leila Takayama, Fei Xia, Jake Varley, Zhenjia Xu, Dorsa
  Sadigh, Andy Zeng, and Anirudha Majumdar.
\newblock Robots that ask for help: Uncertainty alignment for large language
  model planners.
\newblock In \emph{CoRL}, 2023.

\bibitem[Russell and Wefald(1991)]{russell1991metareasoning}
Stuart Russell and Eric Wefald.
\newblock Principles of metareasoning.
\newblock \emph{Artificial Intelligence}, 49\penalty0 (1--3):\penalty0
  361--395, 1991.

\bibitem[Shi et~al.(2025)Shi, Ichter, Equi, Ke, Pertsch, Vuong, Tanner,
  Walling, Wang, Fusai, Li-Bell, Driess, Groom, Levine, and
  Finn]{shi2025hirobot}
Lucy~Xiaoyang Shi, Brian Ichter, Michael Equi, Liyiming Ke, Karl Pertsch, Quan
  Vuong, James Tanner, Anna Walling, Haohuan Wang, Niccolo Fusai, Adrian
  Li-Bell, Danny Driess, Lachy Groom, Sergey Levine, and Chelsea Finn.
\newblock Hi robot: Open-ended instruction following with hierarchical
  vision-language-action models.
\newblock In \emph{ICML}, 2025.

\bibitem[{TypeSafe}(2026)]{typesafe2026jev}
{TypeSafe}.
\newblock Jev-1.14: A system-one decision model.
\newblock Served as \texttt{typesafe/jev-1.14} through the OpenRouter decisions
  API,
  \url{https://openrouter.ai/docs/api/api-reference/alphadecisions/submit-a-decisions-request},
  2026.

\bibitem[Wen et~al.(2026)Wen, Ye, Zhang, Yang, and Zhu]{wen2025realtime}
Yule Wen, Yixin Ye, Yanzhe Zhang, Diyi Yang, and Hao Zhu.
\newblock Real-time reasoning agents in evolving environments.
\newblock In \emph{ICLR}, 2026.

\bibitem[Xu et~al.(2026)Xu, Ren, Yang, Zheng, and Qin]{xu2026rtsafe}
Tianruo~Rose Xu, Jiawei Ren, Yichi Yang, Zhaoxu Zheng, and Lianhui Qin.
\newblock {RT-Safe}: Benchmarking agent safety in real-time embodied
  environment.
\newblock arXiv:2610.09294, 2026.

\bibitem[Yang et~al.(2023)Yang, Zhang, Li, Zou, Li, and Gao]{yang2023som}
Jianwei Yang, Hao Zhang, Feng Li, Xueyan Zou, Chunyuan Li, and Jianfeng Gao.
\newblock Set-of-mark prompting unleashes extraordinary visual grounding in
  {GPT-4V}.
\newblock arXiv:2310.11441, 2023.

\bibitem[Yang et~al.(2025)Yang, Chen, Zhang, Zhao, Qian, Wang, Wang, Koripella,
  Movahedi, Li, Ji, Zhang, and Zhang]{yang2025embodiedbench}
Rui Yang, Hanyang Chen, Junyu Zhang, Mark Zhao, Cheng Qian, Kangrui Wang,
  Qineng Wang, Teja~Venkat Koripella, Marziyeh Movahedi, Manling Li, Heng Ji,
  Huan Zhang, and Tong Zhang.
\newblock {EmbodiedBench}: Comprehensive benchmarking multi-modal large
  language models for vision-driven embodied agents.
\newblock In \emph{ICML}, 2025.

\bibitem[Yu and Yao(2026)]{yu2026visualjev}
Guanxu Yu and Yuhang Yao.
\newblock Visual jev: Accurate and efficient decisions from shared visual
  context.
\newblock arXiv:2609.25845, 2026.

\bibitem[Yu et~al.(2024)Yu, Xu, Weston, and Kulikov]{yu2024distilling}
Ping Yu, Jing Xu, Jason Weston, and Ilia Kulikov.
\newblock Distilling {System 2} into {System 1}.
\newblock arXiv:2407.06023, 2024.

\bibitem[Zawalski et~al.(2024)Zawalski, Chen, Pertsch, Mees, Finn, and
  Levine]{zawalski2024ecot}
Micha{\l} Zawalski, William Chen, Karl Pertsch, Oier Mees, Chelsea Finn, and
  Sergey Levine.
\newblock Robotic control via embodied chain-of-thought reasoning.
\newblock In \emph{CoRL}, 2024.

\bibitem[Zhang et~al.(2025{\natexlab{a}})Zhang, Griffiths, Narasimhan, and
  Press]{zhang2025videogamebench}
Alex~L. Zhang, Thomas~L. Griffiths, Karthik~R. Narasimhan, and Ofir Press.
\newblock {VideoGameBench}: Can vision-language models complete popular video
  games?
\newblock arXiv:2505.18134, 2025{\natexlab{a}}.

\bibitem[Zhang et~al.(2024)Zhang, Guo, Chen, Wang, Hu, Shi, and
  Chen]{zhang2024hirt}
Jianke Zhang, Yanjiang Guo, Xiaoyu Chen, Yen-Jen Wang, Yucheng Hu, Chengming
  Shi, and Jianyu Chen.
\newblock {HiRT}: Enhancing robotic control with hierarchical robot
  transformers.
\newblock In \emph{CoRL}, 2024.

\bibitem[Zhang et~al.(2025{\natexlab{b}})Zhang, Xu, Liu, Yu, Li, Gao, Fei, Yin,
  Wu, Jiang, and Qiu]{zhang2025vlabench}
Shiduo Zhang, Zhe Xu, Peiju Liu, Xiaopeng Yu, Yuan Li, Qinghui Gao, Zhaoye Fei,
  Zhangyue Yin, Zuxuan Wu, Yu-Gang Jiang, and Xipeng Qiu.
\newblock {VLABench}: A large-scale benchmark for language-conditioned robotics
  manipulation with long-horizon reasoning tasks.
\newblock In \emph{ICCV}, 2025{\natexlab{b}}.

\bibitem[Zheng et~al.(2025)Zheng, Mao, Zhang, and Cai]{zheng2025reflex}
Yangqing Zheng, Shunqi Mao, Dingxin Zhang, and Weidong Cai.
\newblock Reflex first, reflect later: Latency-aware embodied {LLM} agents for
  dynamic response.
\newblock In \emph{CVPR Embodied AI Workshop}, 2025.

\bibitem[Zhou et~al.(2024)Zhou, Chen, Wang, Xu, Du, Zhang, Du, Tenenbaum, and
  Gan]{zhou2024hazard}
Qinhong Zhou, Sunli Chen, Yisong Wang, Haozhe Xu, Weihua Du, Hongxin Zhang,
  Yilun Du, Joshua~B. Tenenbaum, and Chuang Gan.
\newblock {HAZARD} challenge: Embodied decision making in dynamically changing
  environments.
\newblock In \emph{ICLR}, 2024.

\bibitem[Zilberstein(1996)]{zilberstein1996anytime}
Shlomo Zilberstein.
\newblock Using anytime algorithms in intelligent systems.
\newblock \emph{AI Magazine}, 17\penalty0 (3):\penalty0 73--83, 1996.

\end{thebibliography}
}

\clearpage
\setcounter{section}{0}\setcounter{figure}{0}\setcounter{table}{0}
\renewcommand{\thesection}{S\arabic{section}}\renewcommand{\thefigure}{S\arabic{figure}}\renewcommand{\thetable}{S\arabic{table}}
\renewcommand{\theHsection}{S\arabic{section}}\renewcommand{\theHfigure}{S\arabic{figure}}\renewcommand{\theHtable}{S\arabic{table}}
\renewcommand{\dbltopfraction}{0.95}\renewcommand{\textfraction}{0.05}\renewcommand{\topfraction}{0.95}
\twocolumn[{%
  \centering\Large\textbf{\thetitle}\\\vspace{0.5em}Supplementary Material\\\vspace{1.0em}
  \normalsize
  \includegraphics[width=\linewidth,height=0.62\textheight,keepaspectratio]{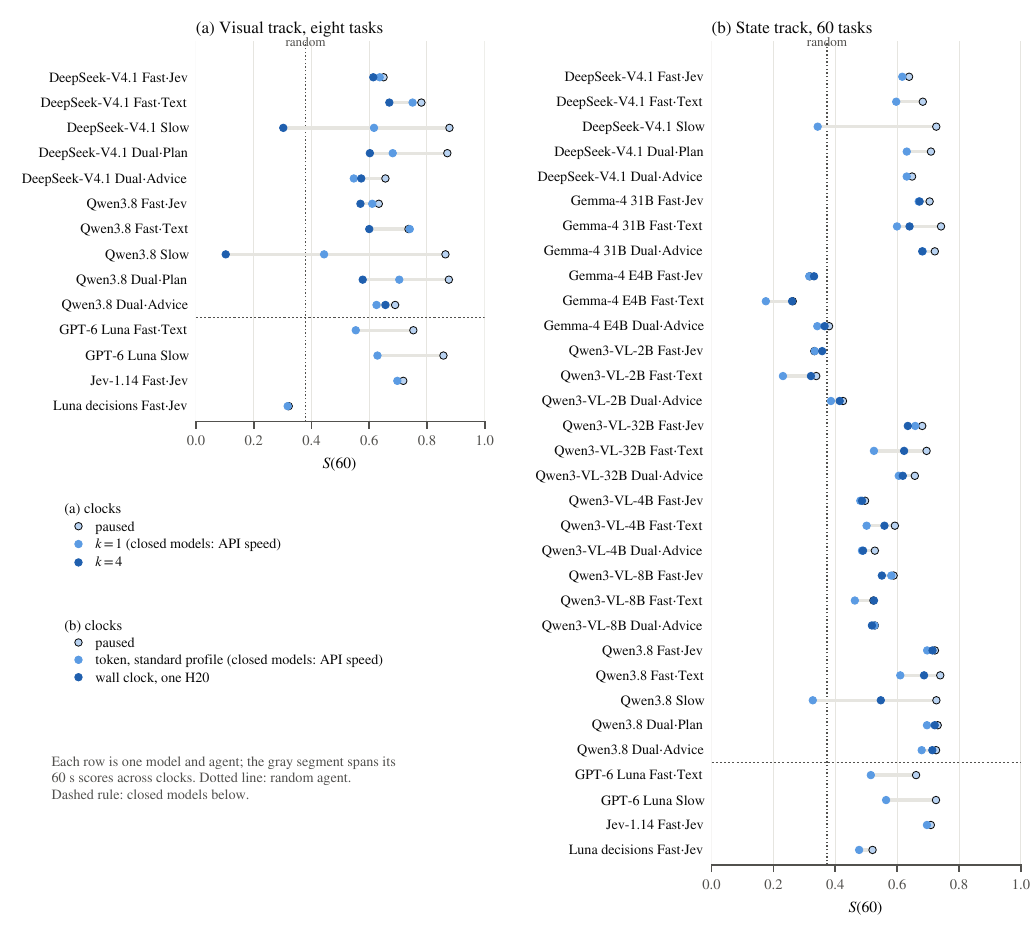}
  \captionof{figure}{The leaderboard at 60\,s. Each row is one model and agent, and its markers are its scores under the clocks of each track, from paused (light) to timed (dark); the gray segment shows how much charging time costs it. On the visual track, Slow is among the best agents when paused and the worst at $k=4$ for both open models; on the state track, where objects are named, its paused lead is small or absent. Values are in Table~\ref{tab:s_lbfull}.}\label{fig:s_leaderboard}
  \vspace{1em}
}]

Section, figure, table, and equation numbers without the prefix S refer to the main paper.

\section*{Reader's guide}

\paragraph{Where to find what.}
The sections below follow the order in which the experiments were run.
Grouped by the questions of the main paper, they are:
\begin{itemize}
  \setlength{\itemsep}{0pt}
  \item \emph{The benchmark} (Sec.~3): an example task (Sec.~\ref{sec:s_visual}), scorer repairs (Sec.~\ref{sec:s_scorer}), compute profiles and other GPUs (Sec.~\ref{sec:s_profiles}), the 59-task extension and the choice of the 26 tasks (Sec.~\ref{sec:s_visual59}), further details (Sec.~\ref{sec:s_details}), implementation details and scope (Sec.~\ref{sec:s_impl}), and the full leaderboard with per-task scores (Sec.~\ref{sec:s_leaderboard}).
  \item \emph{Fast or slow} (Sec.~5.1): results at 60 and 300\,s (Secs.~\ref{sec:s_state300}, \ref{sec:s_visual300}, and~\ref{sec:s_allmodels}), whole-task success (Sec.~\ref{sec:s_success}), closed models (Secs.~\ref{sec:s_frontier} and~\ref{sec:s_closed}), the executor (Sec.~\ref{sec:s_factors}), and goal-only instructions (Sec.~\ref{sec:s_goal}).
  \item \emph{Predicting timed scores} (Sec.~5.2): compute sweeps (Sec.~\ref{sec:s_frontier_vl}), score over time (Sec.~\ref{sec:s_sb}), late plans (Sec.~\ref{sec:s_arrival}), and events (Secs.~\ref{sec:s_deadline}, \ref{sec:s_events}, and~\ref{sec:s_rtgym}).
  \item \emph{When slow reasoning pays} (Sec.~5.3): break-even speeds and their uncertainty (Sec.~\ref{sec:s_breakeven}), per-task budgets (Sec.~\ref{sec:s_budgets}), where the time goes (Sec.~\ref{sec:s_categories}), and a slower robot (Sec.~\ref{sec:s_robot}).
  \item \emph{Combining fast and slow reasoning} (Sec.~5.4): gated thinking (Sec.~\ref{sec:s_gated}), thinking budgets and truncated replies (Secs.~\ref{sec:s_budget} and~\ref{sec:s_trunc}), think-ahead and plan-first (Sec.~\ref{sec:s_schedule}), slow branches (Secs.~\ref{sec:s_cases}, \ref{sec:s_coordinator}, \ref{sec:s_advthink}, and~\ref{sec:s_headroom}), and distillation (Sec.~\ref{sec:s_distill}).
  \item \emph{Archived predictions}: every archived criterion and its outcome (Sec.~\ref{sec:s_archive}) and the pilots we stopped (Sec.~\ref{sec:s_stopped}).
\end{itemize}

\paragraph{Notation.}
$S(B;k)$ is the share of subgoals completed within $B$ seconds when compute is $k$ times slower than our reference (H20 GPUs, $k=1$), and $S_\mathrm{paused}(B)$ is the same score with the clock paused during model calls.
Decision efficiency is $E_k(B)=S(B;k)/S_\mathrm{paused}(B)$, the execution ceiling $C(B)$ is the reference plan's score, and decision quality is $Q(B)=S_\mathrm{paused}(B)/C(B)$.
The break-even speed $k^*(B)$ is the largest $k$ at which a slow agent scores at least as well as a fast one, and the think--act ratio $\rho$ is the time charged to blocking calls per second of acting.
Unless stated otherwise, scores are $S(60)$ and differences are paired by task.

\paragraph{Common questions.}
\begin{itemize}
  \setlength{\itemsep}{0pt}
  \item \emph{How much planning do the tasks require?}
  Instructions list the steps, so the visual track tests grounding objects in the image and tracking progress.
  With only the goal state given, Slow avoids every ordering error, yet its lead shrinks (Sec.~\ref{sec:s_goal}).
  \item \emph{What does the time warp add to the decomposition?}
  The decomposition $S=S_\mathrm{paused}\,E$ is a definition, and Eq.~5 with measured efficiencies is an identity.
  The warp adds a prediction: efficiency \emph{predicted} from paused runs matches timed runs, including predictions archived before any timed result and predictions on two other GPUs (Secs.~\ref{sec:s_profiles}, \ref{sec:s_frontier_vl}, and~\ref{sec:s_visual59}).
  With predicted efficiencies, Eq.~5 gives the measured sign in all ten cases (Sec.~\ref{sec:s_factors}).
  \item \emph{What does a residual mean?}
  A single paused seed predicts the three-seed timed mean with an MAE of 0.013--0.022, including sampling noise.
  Residuals above this level that grow with $k$ appear where the warp's assumptions fail, as with late plans (Sec.~\ref{sec:s_arrival}) and deadlines (Secs.~\ref{sec:s_deadline} and~\ref{sec:s_events}).
  \item \emph{How were the 26 tasks chosen?}
  After a pilot on the 59-task extension missed an archived criterion, we archived the main claims as a new hypothesis and tested them with a new seed and a third model (Sec.~\ref{sec:s_visual59}).
  This tests robustness across seeds and models, not generalization to new tasks; the reversal also holds on all 59 tasks and on the eight tasks.
  \item \emph{How uncertain is the break-even speed?}
  Its 95\% intervals, and the share of resamples in which Slow never ties (14--22\% on the 26 tasks), are in Sec.~\ref{sec:s_breakeven}.
  As a think--act ratio it is 0.6--1.2 for all five model and task-set pairs, a unit that does not depend on our hardware.
  \item \emph{Does the reversal depend on the executor?}
  With every physically failed skill forced to succeed, the execution ceiling rises from 0.77 to 0.95, quality and efficiency barely change, and Slow still trails Fast$\cdot$Text; all 15 archived criteria held (Sec.~\ref{sec:s_factors}).
  \item \emph{Does the world change while the model thinks?}
  Only through the agent's own actions, except under events: deadlines and goal updates (Sec.~\ref{sec:s_deadline}), visible changes and deadlines on the visual track (Sec.~\ref{sec:s_events}), and two games of Real-Time Reasoning Gym (Sec.~\ref{sec:s_rtgym}).
  Random Disturbance tasks move an object when a new step begins, which follows progress, not time (Sec.~\ref{sec:s_details}).
  \item \emph{Why 60\,s?}
  It is close to the reference plan's median completion time, 36.3\,s on the eight tasks and 49.0\,s on the 26 (Sec.~\ref{sec:s_scorer}), and long budgets are forgiving: a random agent scores 0.37--0.38 at 60\,s but 0.60--0.64 at 300\,s.
  Results at 300\,s and at per-task budgets of 1--2 times the reference plan's time are in Secs.~\ref{sec:s_state300}, \ref{sec:s_visual300}, and~\ref{sec:s_budgets}.
  \item \emph{Why can efficiency or quality exceed 1?}
  Paused and timed runs are separate samples, so the efficiency of agents that barely think fluctuates around 1.
  Agents retry failed skills while the reference plan does not, so quality can exceed 1.
  \item \emph{Why charge each branch as if it had its own accelerator?}
  It keeps results independent of how branches are placed on hardware.
  On the three GPUs we tested, sharing one GPU changes 60\,s scores by at most 0.031 (Sec.~\ref{sec:s_profiles}).
  \item \emph{Do the compute profiles hold outside the fitted runs?}
  The token clock at $k=1$ matches the wall clock within 0.000 at 60\,s over 180 paired episodes (CI $\pm$0.018).
  Archived predictions on two other GPUs, one with a profile of another shape, hold within 0.005 and 0.032 (Sec.~\ref{sec:s_profiles}).
  \item \emph{What hardware does $k$ correspond to?}
  $k=1$ is our H20 deployment with vLLM.
  For other devices, the think--act ratio at break-even gives a hardware-independent target (Sec.~\ref{sec:s_breakeven}).
  \item \emph{What do the students learn from?}
  Good decisions.
  Labels from an oracle that knows the reference plan teach as well as Slow's (0.771 against 0.765 at 300\,s), and a teacher that states a short reason comes within 0.044 (CI [$-$0.048, 0.142]).
  Slow is one source of such decisions (Sec.~\ref{sec:s_distill}).
  \item \emph{How does thinking only when needed compare?}
  Gating on low confidence recovers about half of Slow's paused gain and beats Slow within 60\,s, but every gate we tried trails Fast$\cdot$Text within 60\,s; with 300\,s, thinking at subgoal starts is Qwen3.8's best agent (Sec.~\ref{sec:s_gated}).
  \item \emph{How are the closed models timed?}
  Each is timed by a profile fit to its own API latencies, which include network and queueing delays (Secs.~\ref{sec:s_frontier} and~\ref{sec:s_closed}).
  GPT-6 Luna is the one model for which thinking still pays at API speed: its direct answers keep no more of their score under time than its thoughts (74\% against 73\%).
  \item \emph{Which results are confirmatory?}
  Criteria were written and hashed before the runs they test.
  139 of 198 held, and every failure is listed with its value (Sec.~\ref{sec:s_archive}).
\end{itemize}

\section*{Leaderboard at a glance}

Figs.~\ref{fig:s_leaderboard}--\ref{fig:s_rank_state} summarize every open-model configuration we report at 60\,s: the scores of each model and agent under each clock, and the ranked leaderboards of both tracks.
Full values, closed models, and per-task scores are in Sec.~\ref{sec:s_leaderboard}.

\begin{figure*}[!t]
  \centering
  \includegraphics[width=\linewidth,height=0.88\textheight,keepaspectratio]{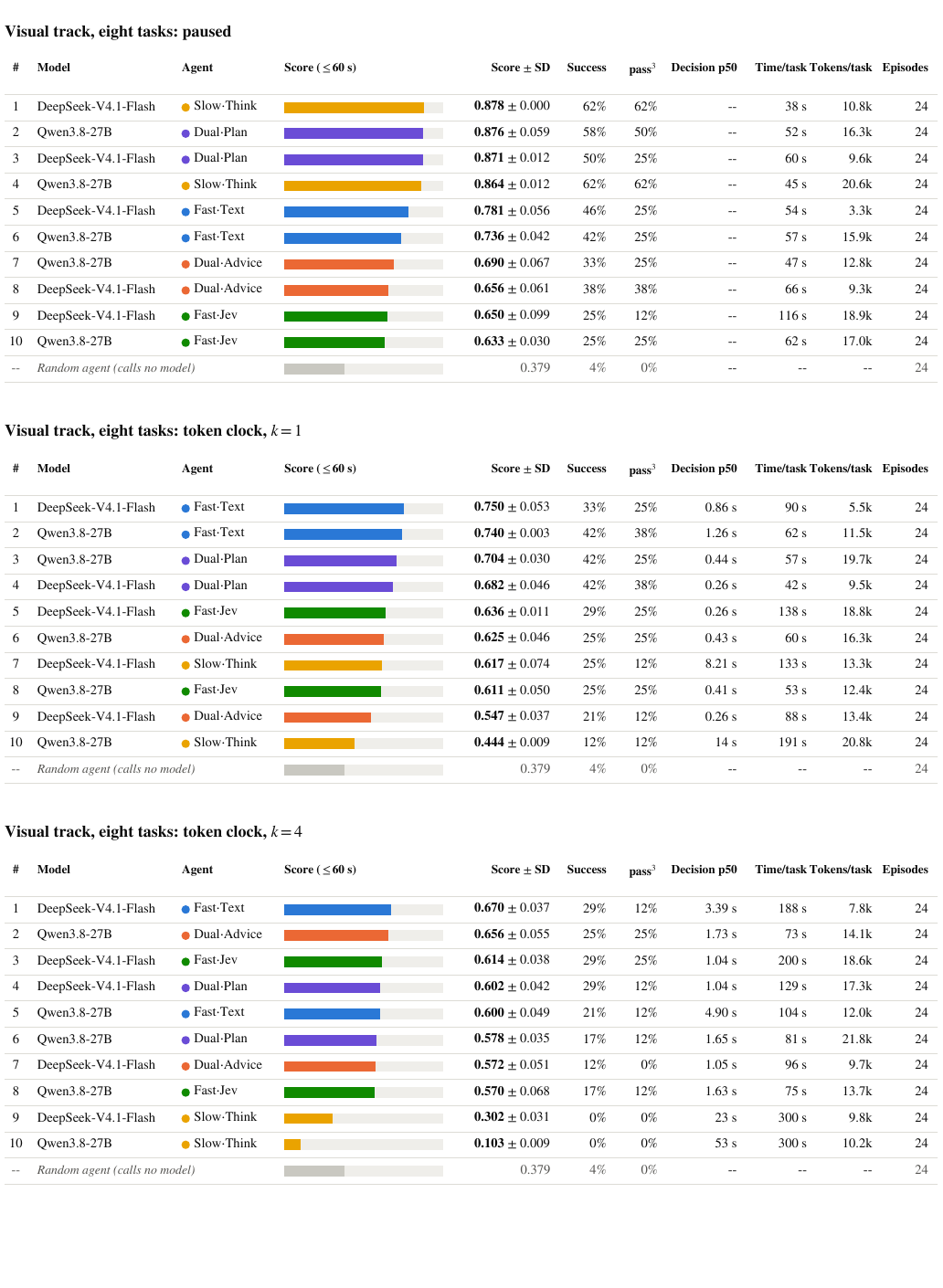}
  \caption{Ranked leaderboard of the visual track (eight tasks, three seeds) under the paused clock and the token clock at $k=1$ and $k=4$, for the open models. Score: $S(60)$ $\pm$ standard deviation across seeds. Success: share of episodes that complete every subgoal within 60\,s. pass$^3$: share of tasks completed within 60\,s in each of the first three seeds. Decision p50: median simulated time charged per fast-branch decision (none when paused). Time/task: median episode length in simulated seconds, at most 300. Tokens/task: median uncached tokens per episode. Closed models are in Table~\ref{tab:s_lbfull}.}
  \label{fig:s_rank_visual}
\end{figure*}

\begin{figure*}[!t]
  \centering
  \includegraphics[width=\linewidth,height=0.88\textheight,keepaspectratio]{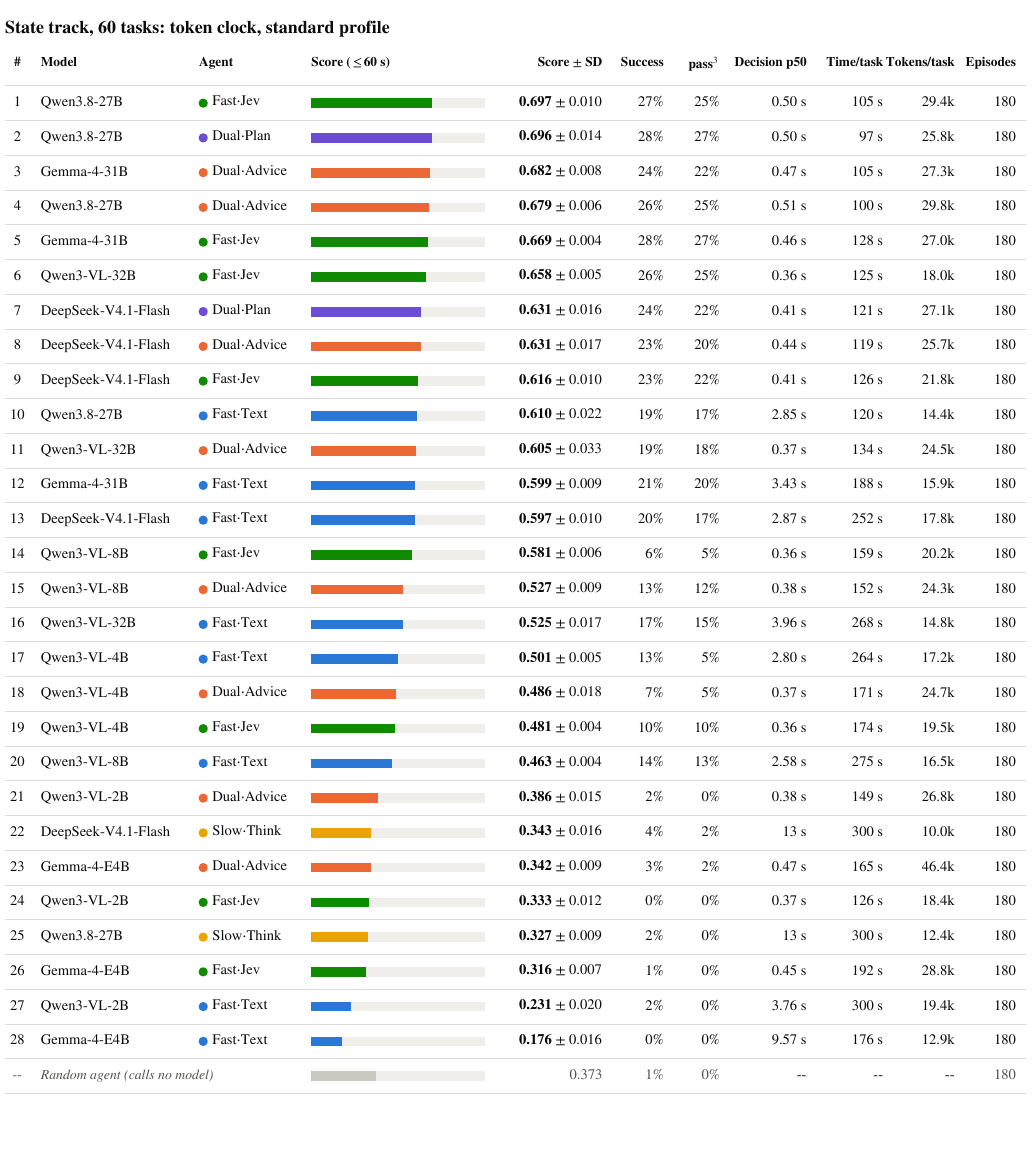}
  \caption{Ranked leaderboard of the state track (60 tasks, three seeds) on the token clock with the standard profile, which charges every model the same, for the open models. Columns as in Fig.~\ref{fig:s_rank_visual}.}
  \label{fig:s_rank_state}
\end{figure*}

\section{An example from the visual reasoning track}
\label{sec:s_visual}

\begin{figure}[t]
  \centering
  \includegraphics[width=\linewidth]{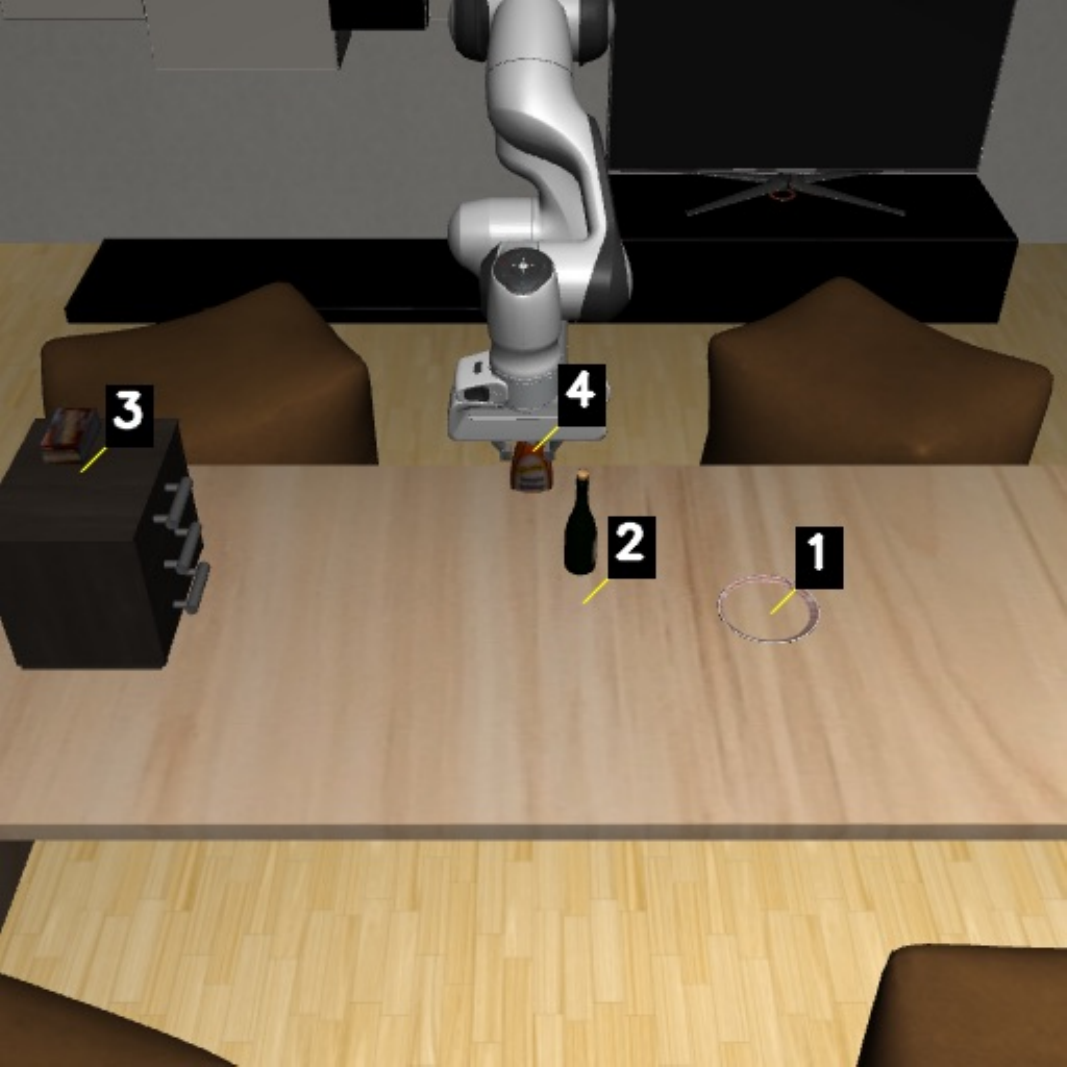}
  \caption{The first frame an agent sees on the visual reasoning track (Memory Execution, case 5; $512\times512$). Tags are random numbers; the agent sees no object names or coordinates. Tags 3, 1, 2, and 4 are the chocolate pudding, the plate, the wine bottle, and the ketchup.}
  \label{fig:s_visual}
\end{figure}

Fig.~\ref{fig:s_visual} shows the first frame of one task; the instruction reads:
\begin{quote}\small
Object references describe the scene at the start of the episode; objects may move later. Steps in order: 1) pour the leftmost tagged object in the camera image into the rightmost tagged object in the camera image. 2) put the leftmost tagged object in the camera image into coffee\_table\_table\_region. 3) pour the tagged object closest to the rightmost tagged object in the camera image into the rightmost tagged object in the camera image. 4) put the tagged object closest to the rightmost tagged object in the camera image into coffee\_table\_table\_region. 5) open wooden\_cabinet\_1\_top\_region.
\end{quote}
The leftmost object is the pudding (3), the rightmost is the plate (1), and the object closest to the plate is the wine bottle (2).

With Qwen3.8 and seed 2, the paused Slow agent completes all 7 subgoals by 33.5\,s.
At $k=1$ the same agent issues the same 7 skills in the same order but completes only 3 subgoals by 60\,s and the last at 120.8\,s; at $k=4$ it completes 3 within 300\,s.
Fast$\cdot$Text at $k=1$ completes all 7 by 41.6\,s.
Fast$\cdot$Jev at $k=1$ takes the wine bottle for the leftmost object, pours it twice, and stops at 4 of 7.
Without the image, the paused Slow agent first waits, then pours the plate into the ketchup, and stops at 2 of 7.
Over seeds 2--4, Qwen3.8 repeats this pattern: Slow completes all 7 subgoals when paused and 3 by 60\,s at $k=1$, Fast$\cdot$Text completes all 7 within 60\,s at $k=1$, Fast$\cdot$Jev stops at 2--4, and Slow without the image at 2--3.
V4.1's Slow agent shows the same timing (all 7 when paused, 3--5 by 60\,s at $k=1$), but its Fast$\cdot$Text completes only 4--5 subgoals on this task.

\section{Scorer repairs}
\label{sec:s_scorer}

Replaying each human demonstration through the released success checks, only 6 of the 30 distinct tasks pass and 195 of 299 subgoals ever fire.
The failures come from region tests that are too thin or too strict and from predicates that do not match what the demonstrations do.
We repaired them with the rules below; the same replay then passes 28 of 30 tasks and 296 of 299 subgoals.
Both scorers advance each object's subgoals in the order of the task's goal file, and progress never decreases.
\begin{itemize}
  \setlength{\itemsep}{0pt}
  \item \emph{Regions.} Thin site regions such as a box's top or side become volume tests inside or on the fixture; for the white storage box, which is open at the front and back, the side regions also require the object below the lid. Table regions accept an object whose center is up to 20\,cm above the table (5\,cm before), out of the hand, and outside other monitored regions; container regions accept up to 12\,cm above the rim. Overlapping drawer regions of one cabinet are assigned by height.
  \item \emph{Pick}: the object is near the gripper and lifted by more than 4\,cm or outside all monitored regions, for at least 10 frames.
  \item \emph{In and on}: the object must be released and stay for 5 frames; \emph{on} also accepts contact with the object not below the target and within the target's horizontal radius plus 3\,cm.
  \item \emph{Open and close}: a joint opened to at least half its range (the release required 87.5\% for drawers and 62\% for the microwave door) and closed to within 1.5\,cm or 0.1\,rad.
  \item \emph{Pour}: either the poured object is held above the target container (within its radius plus 6\,cm) and tilts while there, replacing a 0.3\,m distance rule, or it is placed into the container, which is what the demonstrations do with rigid boxed foods.
  \item \emph{Exploration prefix}: in Memory tasks, the leading opening and closing of drawers, which follows the demonstrator's search order, is scored without order, so an agent that searches in another order is not stuck at the second step.
\end{itemize}
Separately, 10 of the 60 goals refer to scene sites that the region list given to agents omitted; we added them.
The 60 configurations hold 30 distinct tasks, because Observation Mismatching and Random Disturbance reuse the goals of the Ideal tasks and Mix reuses goals of Memory tasks.
Two pairs of Memory Execution tasks also share a goal, which leaves the 28 distinct goal specifications that our bootstrap resamples.
Run through the executor without retries, the reference plan scores 0.825 on the 60 tasks and completes 24 of them (40\%); the other 36 average 0.708.
It completes its subgoals in a median of 36.3\,s on the eight visual tasks (26.2--53.5\,s) and 49.0\,s on the 26 confirmatory tasks (13.4--78.3\,s).

\section{Compute profiles}
\label{sec:s_profiles}

\begin{table}[t]
  \centering
  \footnotesize
  \setlength{\tabcolsep}{3pt}
  \begin{tabular}{@{}lccccr@{}}
    \toprule
    Profile & $a$ (s) & $P$ (tok/s) & $D$ (tok/s) & $R^2$ & Calls \\
    \midrule
    Standard & 0.145 & 2{,}821 & 23.6 & 0.998 & 7{,}242 \\
    Qwen3.8, H20 & 0.056 & 3{,}136 & 75.6 & 0.996 & 21{,}436 \\
    DeepSeek-V4.1, H20 & 0.216 & 14{,}348 & 120.0 & 0.986 & 23{,}723 \\
    Qwen3-VL-32B, H20 & 0.227 & -- & 77.5 & 0.975 & 18{,}264 \\
    Qwen3-VL-8B, H20 & 0.105 & 60{,}324 & 178.1 & 0.951 & 21{,}519 \\
    Qwen3-VL-4B, H20 & 0.085 & 166{,}124 & 270.0 & 0.956 & 22{,}439 \\
    Qwen3-VL-2B, H20 & 0.061 & 70{,}680 & 419.2 & 0.975 & 23{,}063 \\
    Gemma-4 31B, H20 & 0.357 & 11{,}682 & 54.7 & 0.950 & 15{,}672 \\
    Qwen3.8, A6000 & 0.468 & 1{,}938 & 18.6 & 0.810 & 839 \\
    Qwen3.8, RTX PRO 5000 & 0.109 & 6{,}991 & 35.7 & 0.986 & 845 \\
    \bottomrule
  \end{tabular}
  \caption{Compute profiles fit by non-negative least squares on call logs. A dash means the prefill term was fit as zero. Closed models are listed in the text.}
  \label{tab:s_profiles}
\end{table}

Table~\ref{tab:s_profiles} lists the profiles of Eq.~1 in the main paper.
The A6000 runs the same FP8 weights as the reference with 16-bit activations; over three seeds it lowers 60\,s scores most for Fast$\cdot$Text, which writes the longest outputs (0.105), and a single speed factor fit to its calls predicts the three agents without thinking with MAE 0.015 at 60\,s, against 0.005 for its profile.
The A6000 profile was fit on 30 wall-clock episodes of 10 tasks; its lower $R^2$ reflects calls that queue behind each other when two episodes share the slower GPU.
A post-hoc check on wall-clock runs on a second H20 GPU (Qwen3.8, 60 tasks, three agents) predicts both machines from one paused run with MAE 0.015 at 60\,s and 0.017 at 300\,s, using each machine's own profile.

\paragraph{Thinking and dual agents on the A6000.}
We later archived predictions for Slow and Dual$\cdot$Plan on the same 50 held-out tasks and ran them on the A6000 wall clock with three seeds, both branches of Dual$\cdot$Plan calling one A6000 instance.
The A6000 profile predicts Slow within 0.011 at 60\,s and 0.003 at 300\,s, against errors of 0.238 and 0.131 with the reference profile and 0.442 and 0.176 with the paused score; it thus extrapolates from short outputs, on which it was fit, to long thinking.
The warp over-predicts Dual$\cdot$Plan by 0.039--0.088, consistent with plans that arrive late or no longer fit the state (Sec.~\ref{sec:s_arrival}).
Run on the token clock with the A6000 profile, where each branch is charged as if it had its own accelerator, Dual$\cdot$Plan scores 0.031 higher at 60\,s than on the shared GPU (CI [$-$0.001, 0.065]) and 0.040--0.043 higher at 120 and 300\,s, so the token clock slightly favors dual agents when their branches share slower hardware.
All three archived criteria held.

\paragraph{A second GPU of another architecture.}
We repeated the prospective test on a workstation with two RTX PRO 5000 GPUs (Blackwell), running simulation, rendering, and the model on that machine.
Fit on the same 30 episodes, its profile decodes 2.1 times slower than the reference but prefills 2.2 times faster (Table~\ref{tab:s_profiles}), the opposite of the A6000.
Before any formal run we archived predictions for the other 50 tasks and criteria P0, H1a, H1b, H2--H4, and D1 (Table~\ref{tab:s_archive}).
Fast$\cdot$Jev, Slow, and both Dual$\cdot$Plan layouts ran three seeds, Fast$\cdot$Text and Dual$\cdot$Advice one.
At 60\,s the warp predicts Fast$\cdot$Jev, Fast$\cdot$Text, Dual$\cdot$Advice, and Slow within 0.006, 0.025, 0.032, and 0.009 (MAE 0.021 for the three agents without thinking, 0.029 at 300\,s), while a single speed factor fit to the same calls errs by $-$0.027 on Fast$\cdot$Jev and $+$0.053 on Slow: it overstates the slowdown of one-token decisions and understates that of thinking.
With the fast branch on one GPU and the slow branch on the other, the token clock matches the wall clock within 0.002 at 60\,s (CI [$-$0.026, 0.022]).
With both branches on one GPU, Dual$\cdot$Plan loses 0.015 at 60\,s (CI [$-$0.033, 0.003]), half the A6000's 0.031, as one-token decisions are mostly prefill, which this GPU does fast.
All seven archived criteria held.
Rendering ran on the fast branch's GPU in all runs.

\begin{table}[t]
  \centering
  \scriptsize
  \setlength{\tabcolsep}{2.6pt}
  \begin{tabular}{@{}lccccc@{}}
    \toprule
    & & \multicolumn{2}{c}{8 tasks} & \multicolumn{2}{c}{26 tasks} \\
    \cmidrule(lr){3-4}\cmidrule(l){5-6}
    Profile & $(a, P, D)$ & Text & Jev & Text & Jev \\
    \midrule
    H20, $k{=}1$ & (0.06, 3136, 75.6) & $-$.289 & $-$.196 & $-$.329 & $-$.168 \\
    H20, $k{=}4$ & (0.22, 784, 18.9) & $-$.522 & $-$.461 & $-$.473 & $-$.377 \\
    A6000 & (0.47, 1938, 18.6) & $-$.536 & $-$.489 & $-$.484 & $-$.389 \\
    RTX PRO 5000 & (0.11, 6991, 35.7) & $-$.432 & $-$.353 & $-$.451 & $-$.307 \\
    Decode $\times$4 & (0.06, 3136, 18.9) & $-$.554 & $-$.486 & $-$.514 & $-$.403 \\
    Decode $\times$4, prefill $\times$0.5 & (0.06, 6272, 18.9) & $-$.566 & $-$.493 & $-$.521 & $-$.403 \\
    Prefill $\times$4 & (0.06, 784, 75.6) & $-$.316 & $-$.215 & $-$.318 & $-$.148 \\
    Prefill $\times$16 & (0.06, 196, 75.6) & $-$.224 & $-$.092$^\dagger$ & $-$.266 & $-$.039$^\dagger$ \\
    Overhead $\times$4 & (0.22, 3136, 75.6) & $-$.289 & $-$.192 & $-$.322 & $-$.162 \\
    \bottomrule
  \end{tabular}
  \caption{Slow minus Fast$\cdot$Text and minus Fast$\cdot$Jev at 60\,s when Qwen3.8's paused runs are replayed under other compute profiles ($a$ in s, $P$ and $D$ in tokens/s; factors are slowdowns of the H20 profile). $^\dagger$CI includes 0; all other CIs exclude it.}
  \label{tab:s_shapes}
\end{table}

\paragraph{Other profile shapes.}
The scale $k$ slows the H20 profile uniformly, whereas the two GPUs above differ from it in shape.
We therefore replay Qwen3.8's paused runs of the three single-branch agents, whose calls block and which Eq.~2 of the main paper predicts closely, under the measured A6000 and RTX PRO 5000 profiles and under profiles that slow only decoding, only prefill, or only the per-call overhead (Table~\ref{tab:s_shapes}).
Slow trails Fast$\cdot$Text at 60\,s under every profile, by 0.22--0.57 on the eight tasks and by 0.27--0.52 on the 26 tasks of Sec.~\ref{sec:s_visual59}.
The size of the gap follows decoding: slowing decoding fourfold costs Slow as much as slowing everything fourfold, while slowing prefill or overhead fourfold barely changes the gap, because Slow emits 1{,}692 tokens per call on the eight tasks (1{,}962 on the 26), Fast$\cdot$Text 70, and Fast$\cdot$Jev one.
Only a sixteenfold slower prefill, which mostly slows the one-token decisions of Fast$\cdot$Jev, brings it within reach of Slow (differences $-$0.092 and $-$0.039, CIs including 0).

\section{Branch timelines}
\label{sec:s_cases}

\begin{figure*}[t]
  \centering
  \includegraphics[width=0.93\linewidth]{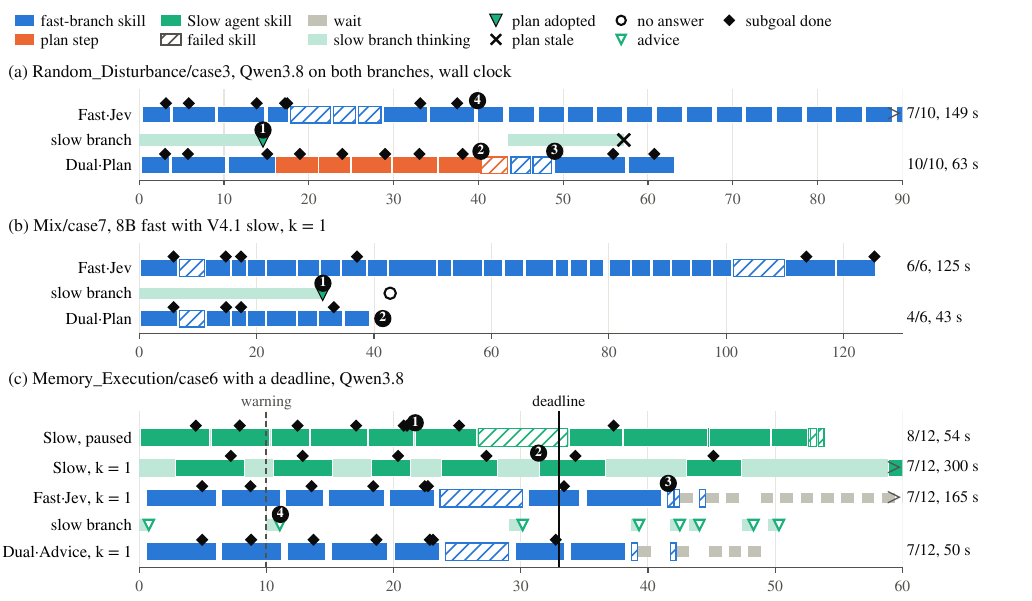}
  \caption{Representative timelines (right: subgoals completed, episode length). (a) A plan takes over at 14.6\,s (1); a failed step voids it (2) and the fast branch finishes (3), while Fast$\cdot$Jev alone repeats one skill from 40\,s (4). (b) A plan wrongly marked nearly complete (1) leaves the fast branch repeating ``done'' (2). (c) Slow heeds a deadline warning when time is free (1) and is late when time is charged (2); Fast$\cdot$Jev ignores it (3); advice arrives after 1.1\,s but says to avoid the drawer (4).}
  \label{fig:s_cases}
\end{figure*}

Fig.~\ref{fig:s_cases} shows representative timelines behind Sec.~5.4.
In (a) the fast branch takes over when a plan step fails and finishes the task, while Fast$\cdot$Jev alone loops; in (b) a stale plan that is wrongly marked nearly complete leads to an early stop, the defect behind most early stops; in (c) thinking heeds a deadline warning only when time is free.
By the first plan's arrival the fast branch has completed 26--49\% of subgoals.
Where a dual agent first departs from Fast$\cdot$Jev in a plan step, the 8B--V4.1 pair gains 0.161 (CI [0.089, 0.239]), mostly by cutting the 98.1\,s that 8B loses after its last subgoal by 45.5\,s.
Advice gets agents out of loops (86\% within two steps, against 36\% without it), and fixes for stale plans change scores by at most 0.011, other coordinator rules by up to 0.05 (Sec.~\ref{sec:s_coordinator}).

\paragraph{What each branch does.}
Placing both branches on one timeline, the fast branch issues 81--93\% of all skills and plans rescue stuck episodes, but only 36\% of the 8B--V4.1 pair's plans are adopted at $k=1$: 38\% no longer fit the state when they arrive and 20\% exhaust the token limit.
Advice seems to target the wrong errors, as two-thirds of it follows a failed skill and most failures are physical; neither waiting for it nor zero latency helps Qwen3.8, while V4.1's slower advice lifts 8B by 0.084 more than 8B's own.

\section{Plan arrival across compute speeds}
\label{sec:s_arrival}

\begin{table}[t]
  \centering
  \scriptsize
  \setlength{\tabcolsep}{2.3pt}
  \begin{tabular}{@{}lcccccccc@{}}
    \toprule
    & \multicolumn{4}{c}{Qwen3.8} & \multicolumn{4}{c}{DeepSeek-V4.1} \\
    \cmidrule(lr){2-5}\cmidrule(l){6-9}
    $k$ & 1/4 & 1 & 4 & 16 & 1/4 & 1 & 4 & 16 \\
    \midrule
    Episodes adopting a plan (of 60) & 59 & 52 & 36 & 18 & 60 & 58 & 47 & 34 \\
    Adopted plans per episode & 2.80 & 1.58 & 0.75 & 0.32 & 4.72 & 2.10 & 1.13 & 0.77 \\
    First adoption, median (s) & 8.2 & 20.3 & 60.2 & 107.5 & 4.4 & 19.7 & 44.1 & 107.2 \\
    Stale, of delivered plans (\%) & 41 & 36 & 37 & 37 & 47 & 47 & 38 & 10 \\
    No answer at token limit (\%) & 28 & 22 & 20 & 16 & 21 & 22 & 19 & 12 \\
    Running at episode end (\%) & 1 & 9 & 16 & 46 & 1 & 4 & 8 & 33 \\
    \bottomrule
  \end{tabular}
  \caption{Planning calls of Dual$\cdot$Plan in the compute sweeps (state track, 60 tasks, seed 1, H20 deployment profiles). Stale: plans that no longer fit the state when they arrive, as a share of plans that were adopted or failed the state check. The last two rows are shares of all planning calls; the median first adoption is over episodes that adopt a plan. Counted after the fact.}
  \label{tab:s_arrival}
\end{table}

The warp over-predicts Dual$\cdot$Plan more as compute slows (Sec.~5.2), and Table~\ref{tab:s_arrival} suggests why.
The share of arriving plans that no longer fit the state does not grow with $k$: it stays at 36--41\% for Qwen3.8 and falls from 47\% to 10\% for V4.1, so staleness does not explain the growing residual.
The residual is consistent instead with lateness: from $k=1$ to 16 the first adopted plan comes later, fewer episodes adopt any plan, and more planning calls are still running when the episode ends.
The numbers of the main paper are Qwen3.8's: episodes that adopt a plan fall from 52 to 18 of 60 and the median first adoption moves from 20.3 to 107.5\,s; for V4.1 they fall from 58 to 34 and move from 19.7 to 107.2\,s.
At $k=16$ the warp over-predicts Dual$\cdot$Plan's 60\,s score by 0.101 for Qwen3.8 (0.653 replayed from a paused seed against 0.552 measured; Fig.~4c of the main paper) and by 0.135 for V4.1 (0.648 archived against 0.513; Fig.~\ref{fig:s_warp}c), and its 300\,s score by 0.024 and 0.049.
Qwen3.8's Dual$\cdot$Plan was not among the archived sweep predictions, so its value is a replay computed afterwards.
The warp replays the paused run, in which every plan arrives at once and helps from the start, while on slower compute that help comes late or not at all; we did not inject plan delays into the replay to test this directly.

\section{Coordinator variants}
\label{sec:s_coordinator}

While a plan is active, the fast branch of Dual$\cdot$Plan sees the plan but not the completion check's reason for rejecting a ``done'' claim.
After a rejection it declares the task done again in 47 of 51 cases at $k=1$ and 17 of 18 at $k=4$ for the 8B--V4.1 pair, against at most 4\% for the same agent without an active plan, for Dual$\cdot$Advice, and for Fast$\cdot$Jev, which all see the reason.
Showing the reason during plans cuts the pair's early stops from 29 to 7 of 180 episodes but does not raise the score ($-$0.011, CI [$-$0.035, 0.013]): the episodes that no longer stop early mostly run to the time limit, and only 3 of the 29 finish.
A loop detector that triggers replanning ($-$0.005, CI [$-$0.029, 0.019]) and retrying a failed plan step once ($-$0.008, CI [$-$0.034, 0.016]) do no better, each over 180 episodes.
We therefore report Dual$\cdot$Plan as run.

\paragraph{Waiting for advice.}
To test whether late advice is the problem, we held Dual$\cdot$Advice's fast branch for up to 3\,s after a failed skill until the advice triggered by that failure arrived (wall clock, 60 tasks $\times$ 3 seeds, 180 pairs per model; 2.3--6.6\,s of waiting per episode).
Across six models the paired change at 300\,s lies between $-$0.017 and $+$0.030, significant only for Qwen3-VL-8B ($+$0.030, CI [0.007, 0.054], $p=0.014$); at 60\,s it lowers Qwen3-VL-32B by 0.028 (CI [$-$0.048, $-$0.008], $p=0.006$) and moves the others by at most 0.010.

\paragraph{Replanning only after the state changes.}
On the paused clock, the original coordinator replans at once from the same frozen snapshot after it discards a plan, and can repeat the same discarded plan dozens of times (40.3 and 86.7 rejections per episode for Qwen3.8 and V4.1 on pilot tasks).
Waiting until the next skill ends or 5\,s pass cuts this to 12.9 and 7.8 and raises plan adoption from 10\% to 31\% and from 7\% to 41\%, while the score changes by $-$0.049 (CI [$-$0.124, 0.015]; 15 tasks) and $-$0.015 (12 tasks), not significantly; paused Dual$\cdot$Plan in the main paper uses this rule.

\section{A thinking advice branch}
\label{sec:s_advthink}
Dual$\cdot$Advice's slow branch runs with thinking off so that its advice arrives within seconds.
We also ran it with thinking on (up to 4{,}096 tokens, as for Slow) on the visual track, seeds 2--4; 0--16\% of its calls reach the limit and give no advice.
Paused, thinking advice gains 0.023 and 0.139 at 300\,s for Qwen3.8 and V4.1 (3/2 and 5/0 tasks; $p=0.69$ and 0.062).
At $k=1$ it gains 0.072 and 0.106 at 60\,s (V4.1: 7/1, $p=0.031$), more than when paused, and at $k=4$ $-$0.056 and $+$0.039.
Within 60\,s at $k=1$ it still trails Fast$\cdot$Text (0.697 and 0.653 against 0.740 and 0.750), and paused it stays below Dual$\cdot$Plan at 300\,s (0.747 and 0.844 against 0.947 and 0.889).
Of four archived criteria only the last held: Qwen3.8's paused gain was below 0.05, the gain at $k=1$ exceeded the paused gain, and V4.1 still gained at $k=4$.

\section{Deadlines and goal updates}
\label{sec:s_deadline}

\begin{table}[t]
  \centering
  \footnotesize
  \setlength{\tabcolsep}{3.6pt}
  \begin{tabular}{@{}lcccccc@{}}
    \toprule
    & \multicolumn{3}{c}{Qwen3.8} & \multicolumn{3}{c}{DeepSeek-V4.1} \\
    \cmidrule(lr){2-4}\cmidrule(l){5-7}
    Agent & Paused & $k=1$ & $k=4$ & Paused & $k=1$ & $k=4$ \\
    \midrule
    Fast$\cdot$Jev & 15/45 & 21/54 & 16/54 & 13/27 & 17/33 & 22/34 \\
    Slow & 17/36 & 6/54 & 0/54 & 15/21 & 14/30 & 6/36 \\
    Dual$\cdot$Advice & -- & 20/54 & 16/54 & -- & 26/34 & 21/34 \\
    \bottomrule
  \end{tabular}
  \caption{Deadlines met on the first deadline set (6 tasks; margins of 3, 10, and 30\,s), over episodes where the required work was not already done when the warning fired. These are raw counts, not net of runs without the event.}
  \label{tab:s_deadline}
\end{table}

Table~\ref{tab:s_deadline} gives raw counts for the first deadline set of Sec.~5.2.
When time is free, Slow meets more deadlines than Fast$\cdot$Jev (47\% against 33\% for Qwen3.8, 71\% against 48\% for V4.1); at $k=1$ it falls to 11\% and 47\%, and at $k=4$ to 0\% and 17\%.
Raw counts overstate responses to the warning.
The reference plan finishes only two of these six tasks, so we archived a second set before running it: seven deadlines with a 10\,s margin on tasks it finishes, at $k=1$ with two seeds; one is no test, since every agent finished the required work before the warning.
There V4.1's Dual$\cdot$Advice meets 11 of 12 deadlines and Fast$\cdot$Jev 8, and Qwen3.8's two agents meet 8 each.
In matched runs with no event, the same episodes finish the required work in time 8 and 6 times for V4.1 and 8 and 8 times for Qwen3.8, because early advice changes the order of work.
The warning itself adds 3 and 2 deadlines for V4.1 and none for Qwen3.8.
This is why the main paper scores the generic deadline set net of runs without the warning.
On that generic set, the warp over-predicts Qwen3.8's Slow agent by 0.099 at 300\,s (8 goals over, 2 under; $p=0.014$), as expected when lateness has consequences.

Goal updates by message cost little.
On 16 tasks at $k=1$ no agent of either model loses more than 0.05 against the same tasks without events, and Fast$\cdot$Jev responds within 2\,s in 59 of 64 episodes, Slow in 9.
On the first 10 tasks at $k=4$, Fast$\cdot$Jev responds in 51 of 58 episodes and Slow in 20 of 53, never within 10\,s.

\paragraph{Replay residuals under deadlines.}
The residuals of the main paper's Sec.~5.2 come from the first deadline set (Table~\ref{tab:s_deadline}): six state-track tasks (Memory Execution cases 4, 5, 6, and 10 and Mix cases 6 and 8), each with deadline margins of 3, 10, and 30\,s.
Both the tasks and the events follow a fixed rule.
The tasks are the seven of 12 pilot tasks whose goals open a drawer, without Memory Exploration case 10, on which the oracle finishes the drawer steps before the warning; a deadline falls at the time a reactive oracle that reads the warning needs, at least 6\,s per required skill, plus the margin, so the oracle can meet every deadline.
Replaying paused runs, the warp over-predicts Slow's 300\,s score by 0.235 and 0.135 at $k=1$ and 4 for Qwen3.8 (seeds 1--3) and by 0.183 and 0.254 for V4.1 (seeds 1--2), against 0.090, 0.118, 0.014, and 0.032 for Fast$\cdot$Jev; seeds are averaged per event and task before tasks are resampled.

\paragraph{Visible changes.}
On 17 goals an object must go elsewhere if a red cube appears, which it does 30\,s in without a message.
Qwen3.8's agents notice it (placements at the new target rise by 0.53--0.66, $p<0.001$), and Fast$\cdot$Jev redirects 78\% of objects, at least as often as Slow (77\%) and Dual$\cdot$Advice (68\%); announcing the cube by message lowers it to 53\% ($p=0.031$).

\section{Events on the visual track}
\label{sec:s_events}

\begin{table}[t]
  \centering
  \scriptsize
  \setlength{\tabcolsep}{1.9pt}
  \begin{tabular}{@{}llcccccc@{}}
    \toprule
    & & \multicolumn{2}{c}{Qwen3.8} & \multicolumn{2}{c}{V4.1} & \multicolumn{2}{c}{V4.1, 2 seeds} \\
    \cmidrule(lr){3-4}\cmidrule(lr){5-6}\cmidrule(l){7-8}
    Event & Agent & $k{=}1$ & $k{=}4$ & $k{=}1$ & $k{=}4$ & $k{=}1$ & $k{=}4$ \\
    \midrule
    Deadline & Slow & +0.114 & +0.108 & +0.087 & +0.070 & +0.181 & +0.102 \\
     & Fast$\cdot$Jev & +0.003 & $-$0.040 & $-$0.017 & $-$0.042 & +0.000 & $-$0.060 \\
     & Fast$\cdot$Text & $-$0.072 & $-$0.019 & +0.070 & +0.044 & $-$0.021 & $-$0.010 \\
     & Dual$\cdot$Advice & +0.155 & +0.175 & $-$0.049 & $-$0.028 & $-$0.048 & $-$0.046 \\
     & Dual$\cdot$Plan & $-$0.022 & $-$0.160 & $-$0.065 & +0.075 & +0.008 & +0.063 \\
     & Plan-first & +0.133 & +0.213 & +0.003 & +0.087 & +0.016 & +0.088 \\
     & D8 student & $-$0.003 & +0.018 & -- & -- & -- & -- \\
    \midrule
    Visible & Slow & +0.011 & $-$0.018 & $-$0.013 & $-$0.009 & $-$0.012 & +0.038 \\
     & Fast$\cdot$Jev & $-$0.014 & $-$0.020 & +0.078 & +0.069 & +0.021 & $-$0.005 \\
     & Fast$\cdot$Text & $-$0.095 & +0.063 & $-$0.043 & +0.055 & $-$0.031 & +0.017 \\
     & Dual$\cdot$Advice & +0.072 & +0.058 & +0.002 & $-$0.104 & $-$0.020 & $-$0.081 \\
     & Dual$\cdot$Plan & $-$0.011 & $-$0.072 & +0.051 & +0.011 & +0.000 & $-$0.006 \\
     & Plan-first & +0.078 & +0.015 & +0.049 & +0.119 & +0.070 & +0.032 \\
     & D8 student & +0.026 & $-$0.002 & -- & -- & -- & -- \\
    \bottomrule
  \end{tabular}
  \caption{Net residuals at 300\,s on the visual track (Visible: visible change): the warp's error on event runs minus its error on matched runs without the event (positive: the event costs more than time accounting predicts). Qwen3.8: seeds 1--2; V4.1: seed 1 (archived) and seeds 1--2 (the second run as a descriptive extension); plan-first: seed 1. 14 deadline and 17 visible-change tasks.}
  \label{tab:s_events}
\end{table}

\begin{table}[t]
  \centering
  \footnotesize
  \setlength{\tabcolsep}{3.4pt}
  \begin{tabular}{@{}lcccccc@{}}
    \toprule
    & \multicolumn{3}{c}{Deadlines met} & \multicolumn{3}{c}{Object in new region} \\
    \cmidrule(lr){2-4}\cmidrule(l){5-7}
    Agent & Paused & $k{=}1$ & $k{=}4$ & Paused & $k{=}1$ & $k{=}4$ \\
    \midrule
    Slow & 28/53 & 0/56 & 0/56 & 28/54 & 34/68 & 6/68 \\
    Fast$\cdot$Jev & 14/56 & 8/56 & 10/56 & 22/68 & 18/68 & 18/68 \\
    Fast$\cdot$Text & 10/56 & 10/56 & 4/56 & 30/68 & 32/68 & 32/68 \\
    Dual$\cdot$Advice & 14/56 & 13/56 & 10/56 & 19/68 & 22/68 & 25/68 \\
    Dual$\cdot$Plan & 24/56 & 13/56 & 11/56 & 23/68 & 15/68 & 20/68 \\
    Plan-first & 8/42 & 4/42 & 0/42 & 13/51 & 6/51 & 9/51 \\
    D8 student & 4/28 & 4/28 & 4/28 & 4/34 & 7/34 & 12/34 \\
    \bottomrule
  \end{tabular}
  \caption{Event outcomes on the visual track, pooled over Qwen3.8 (seeds 1--2) and V4.1 (seeds 1--2, the second descriptive); the 8B student is Qwen3.8's. A deadline is met if every step it requires for the object is done before it, including in episodes that end before the deadline. Counted after the fact.}
  \label{tab:s_deadlines}
\end{table}

We archived a test of events on the visual track before any event episode, including smoke tests (criteria L1--L5 in Table~\ref{tab:s_archive}).
The eight tasks of the main paper cannot host the existing event generators (one is in the deadline index and none in the visible-change index), so the test uses the 59-task visual index: 14 tasks with a generic deadline and 17 with a visible change, 31 task--event pairs on 22 tasks.
In a \emph{deadline}, a message 10\,s in warns that an object will be taken away after the reference plan's time for it plus 10\,s (deadlines of 32--51\,s); afterwards it is gone.
In a \emph{visible change}, the task text states in advance that if a red cube appears, a named object must go to a named region instead; the cube (8\,cm, not colliding, about 40 pixels wide) appears at 30\,s at the table point farthest from all objects.
Messages and rules refer to objects exactly as the instruction does, by position or name and ``as in the first frame'', so they reveal neither tag numbers nor hidden names.
Qwen3.8 ran seeds 1--2 and V4.1 seed 1 with the three single and two dual agents of the main paper; plan-first ran seed 1 with matched runs without events; and the 8B student of Qwen3.8's Slow ran as a descriptive control, since 27 of the 31 pairs come from its training tasks.
For every agent we archived the warp from its paused event runs before its timed event runs.

\paragraph{Archived outcomes.}
Deadlines push Slow's 300\,s score below its warp by 0.114 and 0.108 for Qwen3.8 at $k=1$ and 4 and by 0.087 and 0.070 for V4.1 (Table~\ref{tab:s_events}), but none is significant after Holm correction across the four (smallest one-sided $p=0.022$), so L1 failed.
One-token agents were to stay within $\pm$0.05; Fast$\cdot$Jev does, but Fast$\cdot$Text reaches $-$0.072 and $+$0.070 (L3 failed).
Dual$\cdot$Plan and plan-first were to be positive; Dual$\cdot$Plan is negative at $k=1$ for both models (L2 failed).
A visible change announced in advance costs Slow nothing beyond the warp ($-$0.018 to $+$0.011; L4 held).
Deadlines were to cost plan-first more than Slow when paused, since its first plan precedes the warning and new messages do not make it replan; they cost it less ($+$0.066 and $+$0.041 in the difference of event costs; L5 failed).
Plan-first ignores the warning and loses only that object's subgoals, while Slow heeds it and, by reordering its work, often still misses the deadline.

\paragraph{Descriptive.}
A second V4.1 seed, archived as an optional descriptive extension and run with its matched runs without events, gives pooled net residuals for Slow of 0.181 and 0.102, so all four estimates are positive.
Deadlines met separate the agents more clearly (Table~\ref{tab:s_deadlines}): Slow meets 28 of 53 when paused, more than any other agent, and none of 112 when timed, while Fast$\cdot$Jev and Fast$\cdot$Text meet 7--25\% whatever the clock; the 8B student meets 4 of 28 at every clock, all by finishing a short task before the deadline, and in every episode still running at the deadline it had not handled the object.
With a visible change, Slow ends with the object in the new region in about half the episodes when paused and at $k=1$ but in 6 of 68 at $k=4$, where it rarely reaches that object within 300\,s, a loss the warp already predicts.

\section{The label setting on all 60 tasks}
\label{sec:s_label}

\begin{table}[t]
  \centering
  \footnotesize
  \setlength{\tabcolsep}{4pt}
  \begin{tabular}{@{}lcccccc@{}}
    \toprule
    & \multicolumn{2}{c}{Fast$\cdot$Text} & \multicolumn{2}{c}{Fast$\cdot$Jev} & \multicolumn{2}{c}{Dual$\cdot$Advice} \\
    \cmidrule(lr){2-3}\cmidrule(lr){4-5}\cmidrule(l){6-7}
    Model & None & 512 & None & 512 & None & 512 \\
    \midrule
    Qwen3.8 & .473 & .621 & .495 & .580 & .531 & .621 \\
    DeepSeek-V4.1 & .508 & .601 & .513 & .577 & .512 & .618 \\
    Gemma-31B & .505 & \textbf{.699} & .550 & \textbf{.669} & .517 & \textbf{.679} \\
    Qwen3-VL-32B & .463 & .450$^\dagger$ & .515 & .594 & .499 & .613 \\
    Qwen3-VL-8B & .399 & .433 & .391 & .526 & .475 & .519 \\
    \bottomrule
  \end{tabular}
  \caption{Scores at 300\,s in the label setting on all 60 tasks, without an image and at 512 pixels (token clock). Qwen3.8's Fast$\cdot$Text and 512-pixel entries average three seeds; the others use one. $^\dagger$29 of 60 episodes abort on malformed JSON.}
  \label{tab:s_label}
\end{table}

On the state track images do not help.
Removing them from Qwen3.8 changes scores by $+$0.019 (CI [$-$0.021, 0.056]) for Fast$\cdot$Jev and $+$0.003 (CI [$-$0.031, 0.044]) for Fast$\cdot$Text, and even without coordinates, Fast$\cdot$Jev scores 0.786 with or without the image.
This matches EmbodiedBench~\cite{yang2025embodiedbench} and means skill-level benchmarks can overstate how visual a planner's success is.

Before building the visual reasoning track, we tested a \emph{label} setting on all 60 tasks: coordinates are removed and objects are renamed to random numbers drawn in the image, but the instruction still names objects in natural language, so an agent must look to learn which number is the cream cheese.
With Qwen3.8 over three seeds, Fast$\cdot$Text rises from 0.473 with no image to 0.526, 0.621, and 0.671 at 256, 512, and 768 pixels, and the share of correctly picked objects rises from 53\% to 81\%.
Higher resolution also raises the 60\,s score (0.263 to 0.453), because better identification saves far more time than the extra tokens cost.
Dual$\cdot$Advice matches Fast$\cdot$Text at 300\,s (0.621), beats it at 60\,s (0.480 against 0.407; gain 0.073, CI [0.024, 0.125]), and beats Fast$\cdot$Jev at 300\,s (0.040, CI [0.004, 0.075]) but not significantly at 60\,s (0.030, CI [$-$0.004, 0.062]).
Table~\ref{tab:s_label} shows that other models agree.
The image raises Fast$\cdot$Text by 0.194 for Gemma-31B (CI [0.114, 0.271]) and a non-significant 0.093 for V4.1 (CI [$-$0.009, 0.195]), and Dual$\cdot$Advice beats Fast$\cdot$Text at 60\,s for both.
Paused label runs predict these agents with residuals within 0.05.

\section{Real-Time Reasoning Gym}
\label{sec:s_rtgym}

\begin{table}[t]
  \centering
  \footnotesize
  \setlength{\tabcolsep}{2.6pt}
  \begin{tabular}{@{}lcccccccc@{}}
    \toprule
    & \multicolumn{4}{c}{Freeway} & \multicolumn{4}{c}{Snake} \\
    \cmidrule(lr){2-5}\cmidrule(l){6-9}
    & \multicolumn{2}{c}{Easy} & \multicolumn{2}{c}{Hard} & \multicolumn{2}{c}{Easy} & \multicolumn{2}{c}{Hard} \\
    \cmidrule(lr){2-3}\cmidrule(lr){4-5}\cmidrule(lr){6-7}\cmidrule(l){8-9}
    Agent & $k{=}1$ & 16 & $k{=}1$ & 16 & $k{=}1$ & 16 & $k{=}1$ & 16 \\
    \midrule
    Jev-1.14 & .000 & .000 & .000 & .000 & .047 & .047 & .016 & .016 \\
    V4.1 reactive & .992 & .171 & \textbf{.902} & .000 & \textbf{.875} & \textbf{.391} & \textbf{.516} & \textbf{.109} \\
    AgileThinker & \textbf{.994} & \textbf{.463} & .784 & .000 & .375 & .062 & .109 & .078 \\
    Jev-1.14 + plans & \textbf{.994} & .281 & .758 & .000 & .422 & .109 & .125 & .031 \\
    \bottomrule
  \end{tabular}
  \caption{Real-Time Reasoning Gym: normalized scores, means over four seeds, token clock with 108.4\,s per turn; best per column in bold. ``Jev-1.14 + plans'' reads the latest plan of a background V4.1 thread.}
  \label{tab:s_rtgym}
\end{table}

We used Freeway and Snake from Real-Time Reasoning Gym~\cite{wen2025realtime} at easy and hard levels, with 108.4\,s per turn on the token clock (the gym's default per-turn budget for $k=1$), four seeds, and the gym's normalized scores.
V4.1 runs under its H20 deployment profile and Jev-1.14 under its API profile; $k$ scales both.
We compare Jev-1.14 alone through the decision API; V4.1 thinking before every move (reactive); AgileThinker with V4.1 in both threads; and Jev-1.14 deciding every turn with the latest plan of a background V4.1 thread written into its input.

AgileThinker's reference parser fails with V4.1 in two ways, so we fixed both and changed nothing else.
When a reply contains several action letters, the reference code passes them all to the game, which then stays in place or keeps going straight; this happened in 88 of 100 turns on easy Freeway at $k=1$ and scored 0, against 0.98 after the fix.
Its forced answers allow one token, which never held an action letter (0 of 135 calls on easy Freeway at $k=16$); allowing four tokens and taking the first action letter recovers 36 of 67.
At $k=16$ a turn holds about 813 tokens, so we cap AgileThinker's reactive budget at 700 tokens (4{,}096 at $k=1$); the reactive baseline keeps 4{,}096 tokens, as in its earlier runs, and may answer late.

Table~\ref{tab:s_rtgym} matches two of our four archived predictions.
Thinking before every move beats Jev-1.14 at $k=1$ on every game, level, and seed, and V4.1 plans raise Jev-1.14 in 7 of 8 settings and lower it on no seed.
At $k=16$ thinking before every move degrades sharply, but AgileThinker and the plan-fed pair beat it only on easy Freeway, against our prediction, and the pair's advantage over it is not larger on the hard levels (2 of 4 comparisons).

\begin{table*}[t]
  \centering
  \footnotesize
  \setlength{\tabcolsep}{4.2pt}
  \begin{tabular}{@{}lccccccccc@{}}
    \toprule
    & \multicolumn{3}{c}{Qwen3.8} & \multicolumn{3}{c}{DeepSeek-V4.1} & \multicolumn{3}{c}{Gemma-4 31B} \\
    \cmidrule(lr){2-4}\cmidrule(lr){5-7}\cmidrule(l){8-10}
    Agent & Paused & $k{=}1$ & $k{=}4$ & Paused & $k{=}1$ & $k{=}4$ & Paused & $k{=}1$ & $k{=}4$ \\
    \midrule
    Random & \multicolumn{3}{c}{.15 / .00} & \multicolumn{3}{c}{.15 / .00} & \multicolumn{3}{c}{.15 / .00} \\
    Fast$\cdot$Jev & .15 / .12 & .15 / .12 & .15 / .08 & .12 / .12 & .19 / .15 & .19 / .08 & .46 / .31 & .46 / .31 & .46 / .15 \\
    Fast$\cdot$Text & .23 / .23 & .38 / .31 & .23 / .12 & .38 / .23 & .42 / .19 & .38 / .19 & .38 / .38 & .42 / .31 & .42 / .04 \\
    Slow & .38 / .38 & .42 / .00 & .08 / .00 & .38 / .38 & .38 / .15 & .31 / .00 & .54 / .42 & .46 / .00 & .31 / .00 \\
    Think-ahead & .46 / .42 & .42 / .04 & .12 / .00 & .42 / .42 & .42 / .31 & .31 / .00 & .58 / .50 & .50 / .08 & .27 / .00 \\
    Plan-first & .50 / .42 & .42 / .27 & .35 / .00 & .54 / .42 & .42 / .38 & .38 / .23 & .50 / .42 & .42 / .31 & .46 / .00 \\
    \bottomrule
  \end{tabular}
  \caption{Whole-task success on the 26 confirmatory tasks (seed 3, 26 episodes per cell): share of episodes that complete every subgoal within 300\,s / within 60\,s. The random agent ran one seed. Counted after the fact, not archived.}
  \label{tab:s_success26}
\end{table*}

\section{Whole-task success}
\label{sec:s_success}

\begin{table}[t]
  \centering
  \footnotesize
  \setlength{\tabcolsep}{3.2pt}
  \begin{tabular}{@{}lcccccc@{}}
    \toprule
    & \multicolumn{3}{c}{Qwen3.8} & \multicolumn{3}{c}{DeepSeek-V4.1} \\
    \cmidrule(lr){2-4}\cmidrule(l){5-7}
    Agent & Paused & $k{=}1$ & $k{=}4$ & Paused & $k{=}1$ & $k{=}4$ \\
    \midrule
    Random & \multicolumn{3}{c}{.12 / .04} & \multicolumn{3}{c}{.12 / .04} \\
    Fast$\cdot$Jev & .25 / .25 & .25 / .25 & .25 / .17 & .25 / .25 & .33 / .29 & .29 / .29 \\
    Fast$\cdot$Text & .50 / .42 & .42 / .42 & .42 / .21 & .46 / .46 & .42 / .33 & .42 / .29 \\
    Slow & .62 / .62 & .50 / .12 & .21 / .00 & .62 / .62 & .58 / .25 & .46 / .00 \\
    Dual$\cdot$Plan & .75 / .58 & .50 / .42 & .25 / .17 & .62 / .50 & .50 / .42 & .46 / .29 \\
    Dual$\cdot$Advice & .38 / .33 & .25 / .25 & .29 / .25 & .38 / .38 & .37 / .21 & .33 / .12 \\
    \bottomrule
  \end{tabular}
  \caption{Visual reasoning track: share of episodes that complete every subgoal within 300\,s / within 60\,s (8 tasks, three seeds).}
  \label{tab:s_success}
\end{table}

Partial credit makes long budgets forgiving, so we also report the share of episodes that complete every subgoal (Table~\ref{tab:s_success}).
On the visual track the random agent completes 12\% of episodes within 300\,s and 4\% within 60\,s.
When time is free, Slow completes 62\% of episodes for both models, against 25\% for Fast$\cdot$Jev; within 60\,s at $k=4$ it completes none, against 17\% and 29\%.
On the state track the random agent completes 10\% and 1\%; paused, Slow completes 45\% (Qwen3.8) and 42\% (V4.1) against 50\% and 47\% for Fast$\cdot$Jev, so V4.1's paused lead in partial credit (Table~\ref{tab:s_leaderboard}) does not carry over to whole tasks; within 60\,s on the token clock Slow completes 2\% and 4\% against 27\% and 23\%.
The share of state-track tasks that all three seeds complete (pass$^3$) is 0.28--0.42 for Qwen3.8 and 0.28--0.40 for V4.1 across designs and clocks, lowest for Slow on the token clock (0.28 for both).
The reversals caused by charging time thus hold for whole-task success.

\paragraph{The 26 confirmatory tasks.}
Table~\ref{tab:s_success26} repeats the check on the 26 tasks of Sec.~\ref{sec:s_visual59}, where the random agent completes 15\% of episodes within 300\,s and none within 60\,s.
Within 60\,s, Slow completes 38\%, 38\%, and 42\% of the tasks when paused (Qwen3.8, V4.1, and Gemma-4 31B), against 23\%, 23\%, and 38\% for Fast$\cdot$Text.
At $k=1$ it completes 0\%, 15\%, and 0\% against 31\%, 19\%, and 31\%, and at $k=4$ none against 12\%, 19\%, and 4\%.
Paired by task, the difference at $k=1$ is $-$0.31 for Qwen3.8 and for Gemma-4 31B (CIs [$-$0.59, $-$0.07]; 8 tasks worse, none better) and $-$0.04 for V4.1 (CI [$-$0.14, 0.00]).
Within 300\,s at $k=1$ the two agents complete similar shares (38--46\% for Slow, 38--42\% for Fast$\cdot$Text), as with partial credit.

\section{Per-task budgets and chance-normalized scores}
\label{sec:s_budgets}

\begin{table}[t]
  \centering
  \footnotesize
  \setlength{\tabcolsep}{2.4pt}
  \begin{tabular}{@{}llccccccc@{}}
    \toprule
    Tasks & Model, $k$ & $S(60)$ & $c{=}1$ & $c{=}1.5$ & $c{=}2$ & $c{=}3$ & $S(300)$ & $c^*$ \\
    \midrule
    8 & Qwen3.8, 1 & $-$.297 & $-$.315 & $-$.346 & $-$.265 & $-$.087 & .046 & 3.9 \\
      & Qwen3.8, 4 & $-$.497 & $-$.385 & $-$.472 & $-$.498 & $-$.459 & $-$.154 & $>$10 \\
      & V4.1, 1 & $-$.134 & $-$.212 & $-$.181 & $-$.015 & .073 & .077 & 2.15 \\
      & V4.1, 4 & $-$.367 & $-$.310 & $-$.360 & $-$.371 & $-$.292 & .038 & 5.7 \\
    \midrule
    26 & Qwen3.8, 1 & $-$.341 & $-$.363 & $-$.359 & $-$.286 & $-$.162 & .014 & 5.3 \\
       & Qwen3.8, 4 & $-$.430 & $-$.391 & $-$.431 & $-$.412 & $-$.353 & $-$.138 & $>$10 \\
       & V4.1, 1 & $-$.178 & $-$.205 & $-$.211 & $-$.168 & $-$.071 & $-$.033 & $>$10 \\
       & V4.1, 4 & $-$.298 & $-$.264 & $-$.303 & $-$.269 & $-$.240 & $-$.132 & $>$10 \\
       & Gemma, 1 & $-$.302 & $-$.262 & $-$.285 & $-$.238 & $-$.123 & $-$.014 & $>$10 \\
       & Gemma, 4 & $-$.329 & $-$.286 & $-$.318 & $-$.366 & $-$.393 & $-$.151 & $>$10 \\
    \bottomrule
  \end{tabular}
  \caption{Slow minus Fast$\cdot$Text at fixed budgets and at per-task budgets $c\,T_{\mathrm{ref},i}$ (eight tasks: three seeds; 26 tasks: seed 3; Gemma: Gemma-4 31B). $c^*$: the smallest $c$ from which Slow no longer trails (point estimates on a grid from 0.5 to 10).}
  \label{tab:s_budgets}
\end{table}

The headline budget of 60\,s is close to the reference plan's median completion time.
To check that the reversals do not depend on it, we also score each task $i$ at its own budget $B_i=c\,T_{\mathrm{ref},i}$, where $T_{\mathrm{ref},i}$ is the time the reference plan takes on that task (median 36.3\,s on the eight tasks and 49.0\,s on the 26 tasks of Sec.~\ref{sec:s_visual59}; Table~\ref{tab:s_budgets}).
At $c=1$ and 1.5, Slow trails Fast$\cdot$Text at $k=1$ and $k=4$ for every model on both task sets, with every CI excluding 0, and at $c=2$ every difference is still negative.
At $k=1$ Slow catches up at $c=2.15$, 3.9, and 5.3 for V4.1 and Qwen3.8 on the eight tasks and for Qwen3.8 on the 26, while V4.1 and Gemma-4 31B still trail at $c=10$ on the 26; at $k=4$ it trails up to $c=10$ except for V4.1 on the eight tasks ($c=5.7$).

We also report chance-normalized scores $N=(S-S_\mathrm{rand})/(S_\mathrm{ref}-S_\mathrm{rand})$ at 60\,s, computed from task means.
When paused, Slow reaches the reference plan on the eight tasks ($N=1.02$ and 1.05); at $k=4$ it falls below the random agent ($-$0.58 and $-$0.16), as it does on the 26 tasks for all three models ($-$0.81, $-$0.41, and $-$0.64) and at $k=1$ for Qwen3.8 ($-$0.24).
Fast$\cdot$Text keeps 0.47 and 0.61 of the reference plan's margin over chance at $k=4$ on the eight tasks.
On the 26 tasks the random agent scores 0.641 at 300\,s against the reference plan's 0.793, so we do not normalize full scores.

\section{How fast must the robot think?}
\label{sec:s_breakeven}

\begin{table*}[t]
  \centering
  \footnotesize
  \setlength{\tabcolsep}{4pt}
  \begin{tabular}{@{}llccccccc@{}}
    \toprule
    Tasks & Model & 60\,s & 120\,s & 300\,s & $1\,T_\mathrm{ref}$ & $2\,T_\mathrm{ref}$ & $3\,T_\mathrm{ref}$ & AUC \\
    \midrule
    8 tasks & Qwen3.8 & 0.30 / 0.46 & 0.77 / 1.09 & 2.18 / 3.08 & 0.11 / 0.21 & 0.46 / 0.65 & 0.77 / 1.09 & 0.65 / 1.19 \\
      & V4.1 & 0.55 / 1.00 & 1.54 / 2.38 & 4.36 / 6.17 & 0.30 / 0.59 & 0.92 / 1.30 & 1.54 / 2.38 & 1.30 / 2.59 \\
    \midrule
    26 tasks & Qwen3.8 & 0.19 / 0.46 & 0.65 / 1.00 & 2.00 / 2.83 & 0.07 / 0.30 & 0.35 / 0.59 & 0.59 / 0.92 & 0.46 / 1.19 \\
      & V4.1 & 0.30 / 1.30 & $<$0.06 / 2.83 & $<$0.06 / 6.73 & 0.16 / 1.00 & $<$0.06 / 1.54 & $<$0.06 / 2.59 & $<$0.06 / 3.08 \\
      & Gemma-4 & 0.12 / 0.25 & 0.46 / 0.46 & 1.41 / 1.41 & 0.11 / 0.21 & 0.30 / 0.50 & 0.59 / 0.65 & 0.42 / 0.50 \\
    \bottomrule
  \end{tabular}
  \caption{Break-even compute speed. Each cell gives $k^*$ against Fast$\cdot$Text / against Fast$\cdot$Jev: the largest $k$ (H20 deployment profile slowed $k$-fold) up to which Slow's replayed score is at least the opponent's, scanning $k$ from 1/16 to 16 in steps of $2^{1/8}$. $k^*<1$ means compute faster than the reference (0.30: about 3.4 times faster). $T_\mathrm{ref}$: per-task budgets in units of the reference plan's time. AUC averages $S(B)$ over $B$ from 1 to 300\,s. Replays of the paused runs with Eq.~2 of the main paper; descriptive. Gemma-4: Gemma-4 31B.}
  \label{tab:s_breakeven}
\end{table*}

The title asks how fast a robot must think.
Because the warp predicts agents whose calls block closely, we answer it by replaying the paused runs of Slow, Fast$\cdot$Text, and Fast$\cdot$Jev at compute speeds from 16 times faster to 16 times slower than the reference and reading off where Slow stops leading (Table~\ref{tab:s_breakeven}).
Within 60\,s, close to the reference plan's completion time, Slow ties Fast$\cdot$Text only with compute 1.8 to 8 times faster than the reference, and ties Fast$\cdot$Jev at about the reference speed for V4.1 and with 2--4 times faster compute for the other two models.
Within 300\,s it ties Fast$\cdot$Text even with 1.4--4.4 times slower compute, except V4.1 on the 26 tasks, whose direct answers match its Slow agent even when time is free.
With per-task budgets of the reference plan's time, the required speed-up against Fast$\cdot$Text is 3.4- to 15-fold.
The answer thus depends on the budget as much as on the model: under deadlines close to what the task takes, thinking at every step needs several times faster compute than our reference GPU.

\begin{table*}[t]
  \centering
  \footnotesize
  \setlength{\tabcolsep}{5pt}
  \begin{tabular}{@{}llccccccc@{}}
    \toprule
    & & Paused lead & & Never & & & \multicolumn{2}{c}{Median thought (s)} \\
    \cmidrule(l){8-9}
    Tasks & Model & over Fast$\cdot$Text & $k^*$ & ties & $\rho(1)$ & $\rho^*=k^*\rho(1)$ & at $k=1$ & at $k^*$ \\
    \midrule
    8 & Qwen3.8 & .128 [.036, .232] & 0.30 [0.18, 0.46] & 0\% & 3.87 & 1.15 [0.60, 1.87] & 21.7 & 6.4 \\
      & V4.1 & .097 [.040, .157] & 0.55 [0.27, 0.92] & 0\% & 1.54 & 0.84 [0.33, 1.73] & 6.9 & 3.8 \\
    \midrule
    26 & Qwen3.8 & .087 [$-$.094, .268] & 0.19 [$<$0.06, 0.42] & 21\% & 4.86 & 0.94 [0, 2.03] & 23.4 & 4.5 \\
       & V4.1 & .033 [$-$.080, .124] & 0.30 [$<$0.06, 0.77] & 22\% & 1.91 & 0.57 [0, 1.55] & 8.1 & 2.4 \\
       & Gemma-4 & .079 [$-$.021, .207] & 0.12 [$<$0.06, 0.30] & 14\% & 5.56 & 0.69 [0, 1.50] & 29.3 & 3.7 \\
    \bottomrule
  \end{tabular}
  \caption{Uncertainty of the break-even speed against Fast$\cdot$Text within 60\,s, and the same point as a think--act ratio. Brackets: 95\% intervals from 8{,}000 resamples of goal clusters; each resample recomputes both replayed curves, $k^*$, and $\rho(1)$. Never ties: share of resamples in which Slow trails even at 16 times the reference speed ($k^*<0.06$, counted as $\rho^*=0$). $\rho(1)$: seconds of blocking thought per second of acting for Slow at the reference speed. Bounds are values of the grid $k=2^{n/8}$, shown rounded: for example, 0.18 is $2^{-5/2}\approx0.177$, compute 5.7 times faster. Descriptive. Gemma-4: Gemma-4 31B.}
  \label{tab:s_breakeven_ci}
\end{table*}

\begin{figure*}[t]
  \centering
  \includegraphics[width=\linewidth]{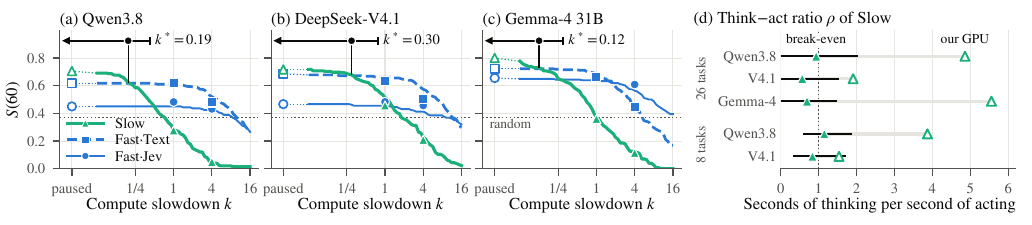}
  \caption{Break-even for the three models on the 26 confirmatory tasks; panel (a) and panel (d) are Fig.~4(b, d) of the main paper. (a--c) $S(60)$ against compute speed: lines replay each agent's paused run with Eq.~2 of the main paper, filled markers are timed runs, hollow markers paused runs. Slow falls below Fast$\cdot$Text at the break-even speed $k^*$ (dot; bar: 95\% CI over goal clusters, with an arrow where it includes never tying). (d) Slow's think--act ratio on our GPU (hollow) and at break-even (filled; bars: 95\% CIs).}
  \label{fig:s_breakeven}
\end{figure*}

\paragraph{Uncertainty and a hardware-independent unit.}
The values in Table~\ref{tab:s_breakeven} are point estimates.
Table~\ref{tab:s_breakeven_ci} resamples goal clusters for the 60\,s column against Fast$\cdot$Text.
On the eight tasks the intervals are 0.18--0.46 and 0.27--0.92, that is, 2.2--5.7 and 1.1--3.7 times faster compute.
On the 26 tasks they are open at the fast end: Slow never ties in 21\%, 22\%, and 14\% of resamples, because its paused lead over Fast$\cdot$Text, the gap that faster compute could at most restore, is itself not significant there (Sec.~\ref{sec:s_visual59}).
The upper ends of 0.42, 0.77, and 0.30 mean that tying takes at least 2.4, 1.3, and 3.4 times faster compute.

The five point estimates differ more than fourfold, mostly because the models think for different lengths: a median thought costs 7--29\,s at the reference speed, against 3.65\,s for a median skill (Sec.~\ref{sec:s_budget}), so Slow's think--act ratio $\rho(1)$ is 1.5--5.6.
Since $\rho(k)=k\,\rho(1)$, the ratio at break-even is $\rho^*=k^*\rho(1)$, which falls between 0.6 and 1.2 for all five (upper interval ends 1.5--2.0): within 60\,s, Slow ties direct answers when it thinks about one second per second of acting, that is, when a median thought takes 2.4--6.4\,s.
This holds for a budget close to the reference plan's time; at 120\,s the same calculation gives 2.4--3.2 for the four model--task sets in which Slow keeps a paused lead.
For comparison, Fast$\cdot$Text's answers cost 0.8--2.6\,s (medians of 67--119 output tokens), a think--act ratio of 0.19--0.54.
The replays behind these numbers match the timed runs at 60\,s with MAE 0.020 on the eight tasks (12 scores, largest error 0.051) and 0.025 on the 26 tasks (18 scores, largest error 0.067; Fig.~\ref{fig:s_breakeven}).

\paragraph{Within 300\,s.}
With 300\,s at reference speed, Slow and Fast$\cdot$Text differ on the 26 tasks, the set of the main paper's ``at most 0.04'', by $+$0.014 for Qwen3.8 (CI [$-$0.166, 0.172]), $-$0.033 for V4.1 (CI [$-$0.180, 0.059]), and $-$0.014 for Gemma-4 31B (CI [$-$0.071, 0.045]), and on the eight tasks by $+$0.046 and $+$0.077 for Qwen3.8 and V4.1 (CIs include 0).

\section{Slow-branch gain against fast-branch strength}
\label{sec:s_headroom}

\begin{figure}[t]
  \centering
  \includegraphics[width=\linewidth]{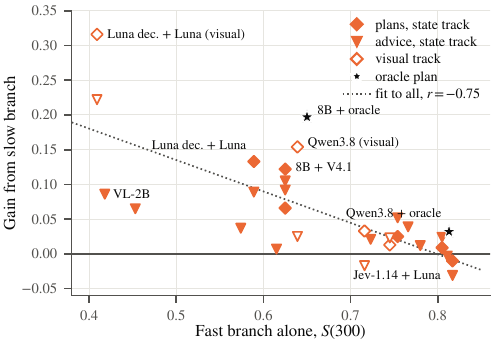}
  \caption{Each point is one fast--slow pair: the fast branch's 300\,s score alone and the gain from adding the slow branch, on the same clock and tasks. Filled: state track; hollow: visual track; stars: the oracle slow branch with no latency.}
  \label{fig:s_headroom}
\end{figure}

Fig.~\ref{fig:s_headroom} collects every fast--slow pair we ran: eight models with their own advice on the wall clock, the cross and heterogeneous pairs at $k=1$, the closed models, and the visual track at $k=1$.
The weaker the fast branch, the more a slow branch adds ($r=-0.75$ over 28 pairs; $-0.96$ for plans and $-0.73$ for advice), and the oracle follows the same pattern.
For example, Qwen3-VL-8B's Fast$\cdot$Jev alone scores 0.625 at 300\,s at the reference speed over three seeds, 0.747 with V4.1's plans, a gain of 0.122 (CI [0.061, 0.189]), and 0.717 with its advice.
Because each baseline and its gain come from the same runs, part of the slope could be regression to the mean; for the eight same-model pairs, taking baseline and gain from different seeds gives $r=-0.72$.
The gain is also capped by the headroom $1-x$. Dividing it by the headroom weakens but keeps the relation ($r=-0.63$; $-0.92$ for plans), as does fitting each track separately ($-0.68$ on the state track, $-0.92$ on the visual track) or dropping the two visual-track points of Luna's decision mode, which have the most leverage ($-0.63$; $-0.46$ after dividing by headroom).

\paragraph{The oracle slow branch.}
At every call the oracle recomputes the remaining steps of the reference plan from the true progress, handles the held object, and skips subgoals the executor cannot reach; it keeps the demonstration's order and does not read drawer states.
Driving the executor alone with no latency (paused, seed 1), it scores 0.856 and completes 29 of 60 tasks.
Of the 0.144 it loses, repeated failures of the same skill cost 0.068, unreachable objects 0.032, placements outside the target region 0.024, and the microwave door 0.020; planning loops cost 0.001.
The reference plan's 0.825 comes from the open-loop executor, which does not retry.
With every physically failed skill forced to succeed at its normal duration, the oracle scores 0.978 (0.920 at 60\,s; 50 of 60 tasks complete); the remaining 0.022 comes from the microwave door, which the executor does not model, and one drawer check, so planning costs the oracle almost nothing.
With the oracle at $L=0$, the fast branches gain 0.028 (Qwen3.8, three seeds; CI [$-$0.001, 0.060]), 0.088 (V4.1), and 0.197 (8B) at 300\,s, that is 55\%, 94\%, and 95\% of their gaps to the oracle alone, and all five archived criteria held (Table~\ref{tab:s_archive}).
The gains at $L=0$ for V4.1 and 8B come from one seed (token clock, $k=1$) and should not be compared with the three-seed gains below.
With latency the oracle's value falls quickly: over three seeds, its 60\,s gain for 8B is 0.192 at $L=3$\,s (CI [0.127, 0.261]), 0.107 at 10\,s (CI [0.058, 0.162]), and 0.003 at 30\,s (CI [$-$0.025, 0.033]), and its 300\,s gain falls from 0.241 to 0.184 and 0.123; for V4.1, with one seed, the 60\,s gain falls from 0.100 at $L=3$\,s to 0.045 at 30\,s.
Removing physical failures gives the same answer as the oracle: with every failed skill forced to succeed, Qwen3.8's Fast$\cdot$Jev reaches 0.961 and a slow branch adds nothing ($-$0.018, CI [$-$0.045, 0.005]), while the 8B pair still gains about 0.13 from plans.
Harder decisions create room: on the visual track, Qwen3.8's own plans add 0.154 at $k=1$ (6/0, $p=0.031$), though V4.1's advice costs 0.090 at 60\,s (0/7, $p=0.016$).

\section{When to think: gated thinking}
\label{sec:s_gated}

\begin{table*}[t]
  \centering
  \footnotesize
  \setlength{\tabcolsep}{4.2pt}
  \begin{tabular}{@{}lccccc@{\hspace{10pt}}ccccc@{}}
    \toprule
    & \multicolumn{5}{c}{Qwen3.8} & \multicolumn{5}{c}{DeepSeek-V4.1} \\
    \cmidrule(lr){2-6}\cmidrule(l){7-11}
    & Thinks & Paused & \multicolumn{2}{c}{$k{=}1$} & $k{=}4$ & Thinks & Paused & \multicolumn{2}{c}{$k{=}1$} & $k{=}4$ \\
    \cmidrule(lr){4-5}\cmidrule(lr){9-10}
    Agent & (paused) & $S(300)$ & $S(60)$ & $S(300)$ & $S(60)$ & (paused) & $S(300)$ & $S(60)$ & $S(300)$ & $S(60)$ \\
    \midrule
    Fast$\cdot$Jev (never) & 0\% & .686 & .611 & .639 & .570 & 0\% & .691 & .636 & .716 & .614 \\
    Gated: low confidence & 35\% & .779 & .521 & .743 & .251 & 39\% & .776 & .668 & .801 & .390 \\
    Gated: subgoal start & 47\% & \textbf{.878} & .393 & \textbf{.829} & .115 & 30\% & .831 & .615 & .805 & .295 \\
    Gated: failure or loop & 38\% & .719 & .551 & .676 & .216 & 39\% & .781 & .582 & .783 & .471 \\
    Gated: random 25\% & 25\% & .696 & .486 & .705 & .287 & 25\% & .706 & .531 & .721 & .415 \\
    Slow (always) & 100\% & .864 & .444 & .800 & .103 & 100\% & \textbf{.878} & .617 & \textbf{.870} & .302 \\
    Fast$\cdot$Text (never) & 0\% & .762 & \textbf{.740} & .754 & \textbf{.600} & 0\% & .785 & \textbf{.750} & .793 & \textbf{.670} \\
    \bottomrule
  \end{tabular}
  \caption{Gated thinking on the visual track (8 tasks, three seeds). Each step first makes a Fast$\cdot$Jev decision; when the gate fires, a Slow decision replaces it. ``Thinks'' is the share of steps with thinking when paused. Bold marks column maxima.}
  \label{tab:s_gated}
\end{table*}

To ask when thinking is worth its time, we let an agent think only at chosen steps.
Each step first makes a Fast$\cdot$Jev decision; when a gate fires, the agent instead makes a Slow decision (up to 4{,}096 tokens) and executes it, falling back to Jev's action if thinking yields no legal action.
The gates fire when Jev's top option has low probability (below the model's 25th percentile on this track, 0.528 and 0.629), at the start of each subgoal, after a failure or a detected loop, or at random on 25\% of steps.
We archived six predictions; three held (Table~\ref{tab:s_archive}). The confidence threshold came from Fast$\cdot$Jev's own episodes, but the gated agent visits harder states, so it thought on 35--39\% of paused steps instead of 25\%.

\textbf{When time is free, where to think matters.}
Thinking at the start of each subgoal recovers all of Slow's gain for Qwen3.8 (0.878 against 0.864, thinking on 47\% of steps) and most of it for V4.1 (0.831 against 0.878, on 30\%), and almost never runs out of tokens (1--4\% of its thoughts).
At the start of a subgoal the agent must find a new object in the image, which is the inference this track demands.
Thinking on low confidence recovers about half of Slow's gain (0.093 and 0.085 over Fast$\cdot$Jev, against half-gains of 0.089 and 0.093), and half of those thoughts exhaust the token budget: the states where Jev is unsure are also the ones where thinking does not converge.
Thinking on low confidence beats thinking at random by 0.083 and 0.070, but it also thinks more often (35--39\% of steps against the 25\% we aimed for), so this archived comparison does not isolate timing. The cleanest test is V4.1's subgoal gate, which thinks on 30\% of steps against random's 25\% yet leads it by 0.126 at 300\,s and 0.172 at 60\,s (6 of 8 tasks better, none worse, $p=0.031$; exploratory). Thinking after failures or loops does no better than low confidence.

\textbf{When time is charged, thinking selectively costs less but still costs.}
Gating cuts Slow's 60\,s loss: on low confidence, the gated agent beats Slow at 60\,s by 0.077 and 0.051 at $k=1$ and by 0.148 and 0.088 at $k=4$.
It does not beat not thinking: within 60\,s every gate trails Fast$\cdot$Text at $k=1$ and $k=4$, and only V4.1's confidence gate edges past Fast$\cdot$Jev (by 0.031).
With 300\,s, thinking at subgoal starts is the best agent for Qwen3.8 at $k=1$ (0.829 against 0.800 for Slow and 0.754 for Fast$\cdot$Text), so selective thinking pays when the budget allows its latency.

\paragraph{Confidence is a weak signal of failure.}
Over all models and 195{,}421 one-token decisions on the state track, the probability of the chosen option separates skills that fail from those that succeed with an AUC of 0.56 (0.44--0.58 per model), and failures caused by a wrong decision with 0.63.
Even above a confidence of 0.99, 31\% of skills fail, against 46\% below 0.5, while failures caused by a wrong decision are 4--10\% in every confidence bin.
Most failures are physical, so a confidence gate can only find the few decision errors there are.

\section{Thinking budgets}
\label{sec:s_budget}

\begin{table}[t]
  \centering
  \footnotesize
  \setlength{\tabcolsep}{3pt}
  \begin{tabular}{@{}lcccccc@{}}
    \toprule
    & \multicolumn{3}{c}{Qwen3.8} & \multicolumn{3}{c}{DeepSeek-V4.1} \\
    \cmidrule(lr){2-4}\cmidrule(l){5-7}
    Slow, budget & Paused & $k{=}1$ & $k{=}4$ & Paused & $k{=}1$ & $k{=}4$ \\
    \midrule
    1{,}024 tokens & .877 & .450 & .123 & .878 & .654 & .263 \\
    2{,}048 tokens & .864 & .409 & .116 & .878 & .584 & .301 \\
    4{,}096 tokens & .856 & .415 & .139 & .878 & .639 & .268 \\
    4{,}096, no forcing & .864 & .444 & .103 & .878 & .617 & .302 \\
    \midrule
    Fast$\cdot$Jev & .633 & .611 & .570 & .650 & .636 & .614 \\
    Fast$\cdot$Text & .736 & .740 & .600 & .781 & .750 & .670 \\
    \bottomrule
  \end{tabular}
  \caption{Thinking budgets on the visual track: $S(60)$, 8 tasks, three seeds. Budgeted runs force an answer when thinking reaches the budget; the last Slow row is the original agent.}
  \label{tab:s_budget}
\end{table}

A thinking budget is the simplest way to make thinking cheaper.
We capped Slow's thinking at 1{,}024, 2{,}048, or 4{,}096 tokens; when thinking reaches the cap, a second call ends it and asks for an action immediately (128 output tokens), and both calls are charged.
The cap binds often: for Qwen3.8, 69\%, 44\%, and 23\% of calls hit it, and forced answers are valid 99\% of the time; for V4.1, 62\%, 48\%, and 33\% hit it, and about 72\% of forced answers contain a valid action, the rest running out of output tokens while restating progress.
Table~\ref{tab:s_budget} shows that capping costs nothing when time is free (0.856--0.878 for every budget) and removes nothing when time is charged.
At $k=4$, every budget trails Fast$\cdot$Jev at 60\,s by 0.31--0.45, on 7 or 8 of the 8 tasks ($p\le0.016$).
At $k=1$ the 1{,}024-token budget beats the 4{,}096-token one by only 0.035 and 0.015 and still trails Fast$\cdot$Text by 0.290 ($p=0.016$) and 0.096 ($p=0.125$).
Within this range, what costs time is thinking at every step rather than thinking long at each one; the much smaller budgets below do help.

\paragraph{Budgets matched to skill duration.}
In the spirit of PACE~\cite{huang2026pace}, we also capped each thought at the tokens a model decodes in one median skill duration at speed $k$ ($d=3.65$\,s over 14{,}989 skills): 275 and 68 tokens for Qwen3.8 at $k=1$ and 4, and 437 and 109 for V4.1 (seeds 2--4).
With budgets this small, 91--100\% of calls reach them, so the agent thinks for $B$ tokens and then answers in a second call with thinking off; the forcing used for the fixed budgets left 81\% of V4.1's forced answers invalid in a smoke test, so we archived this change before the full run, and 0.8--1.0\% of forced answers were invalid.
Paused, the $k=1$ budget keeps 62\% and 89\% of Slow's lead over Fast$\cdot$Jev at 300\,s (0.797 and 0.858).
At $k=1$ it scores 0.623 and 0.706 at 60\,s, 0.179 and 0.089 above Slow (5/0 tasks each) and level with or above Fast$\cdot$Jev ($+$0.012, $+$0.069), but below Fast$\cdot$Text ($-$0.117, 0/5, $p=0.062$; $-$0.045); at 300\,s it nearly matches Slow (0.783 and 0.866).
At $k=4$ the 68- and 109-token budgets score 0.411 and 0.506 at 60\,s, far above Slow (8/0, $p=0.008$ for both) but below Fast$\cdot$Jev and Fast$\cdot$Text.
All four archived criteria held.

\section{Thinking ahead and planning first}
\label{sec:s_schedule}

\begin{table}[t]
  \centering
  \scriptsize
  \setlength{\tabcolsep}{2.6pt}
  \begin{tabular}{@{}llcccccc@{}}
    \toprule
    & & \multicolumn{3}{c}{$S(60)$} & \multicolumn{3}{c}{$S(300)$} \\
    \cmidrule(lr){3-5}\cmidrule(l){6-8}
    Model & Agent & Paused & $k{=}1$ & $k{=}4$ & Paused & $k{=}1$ & $k{=}4$ \\
    \midrule
    Qwen3.8 & Plan-first & .766 & .519 & .000 & .797 & .748 & .662 \\
     & Think-ahead & .717 & .365 & .061 & .725 & .703 & .432 \\
     & Slow & .706 & .277 & .049 & .712 & .681 & .420 \\
     & Fast$\cdot$Text & .618 & .618 & .479 & .633 & .667 & .558 \\
     & Fast$\cdot$Jev & .450 & .483 & .432 & .523 & .556 & .514 \\
    \midrule
    V4.1 & Plan-first & .742 & .625 & .353 & .811 & .748 & .644 \\
     & Think-ahead & .752 & .578 & .288 & .752 & .719 & .629 \\
     & Slow & .718 & .458 & .209 & .718 & .689 & .581 \\
     & Fast$\cdot$Text & .685 & .636 & .507 & .746 & .722 & .713 \\
     & Fast$\cdot$Jev & .467 & .484 & .457 & .531 & .550 & .557 \\
    \midrule
    Gemma-4 & Plan-first & .727 & .568 & .045 & .793 & .743 & .699 \\
     & Think-ahead & .790 & .421 & .103 & .844 & .782 & .568 \\
     & Slow & .801 & .360 & .115 & .860 & .745 & .553 \\
     & Fast$\cdot$Text & .722 & .662 & .443 & .742 & .760 & .705 \\
     & Fast$\cdot$Jev & .656 & .658 & .609 & .737 & .776 & .746 \\
    \bottomrule
  \end{tabular}
  \caption{Plan-first and think-ahead Slow on the 26 confirmatory tasks (seed 3), with the agents of Table~\ref{tab:s_v26}; token clocks with H20 deployment profiles. Gemma-4: Gemma-4 31B.}
  \label{tab:s_schedule}
\end{table}

Two designs move thinking off the robot's critical path; we archived criteria for both before running them (P1--P3 on the eight tasks and F1--F5 on the 26 tasks in Table~\ref{tab:s_archive}).
\emph{Think-ahead} Slow starts its next thinking call as soon as a skill starts, telling the model which skill is running and asking for the action to take after it; when the skill succeeds and the precomputed action is still legal it is issued at once, and otherwise Slow thinks again on the new state.
\emph{Plan-first} is the Dual$\cdot$Plan coordinator with the fast branch held idle until the first plan is adopted; the first plan comes from one thinking call on the first frame and lists the whole grounded skill sequence, and afterwards the slow branch is called only after a failed skill or when the plan runs out, while the fast branch acts during such replans.

\paragraph{Eight tasks.}
At $k=4$ plan-first trailed Fast$\cdot$Text at 60\,s for both models ($-$0.576 and $-$0.075; P1 held).
At $k=1$, V4.1's plan-first led Fast$\cdot$Text by 0.099 (6/0, $p=0.031$; 0.849 against 0.750), and Qwen3.8's trailed it by 0.068 but on only 3 of 8 tasks, so P2, which predicted trailing on at least 6 tasks for both models, failed.
Think-ahead beat Slow at $k=1$ for both models ($+$0.082 and $+$0.139) but tied Fast$\cdot$Text for V4.1 ($+$0.006), so P3 failed.
When paused, plan-first and Slow reach the same scores on all eight tasks.

\paragraph{26 tasks.}
With a new seed and three models (Table~\ref{tab:s_schedule}), plan-first trails Fast$\cdot$Text at $k=4$ by 0.479, 0.154, and 0.398 for Qwen3.8, V4.1, and Gemma-4 31B (F1 held) and does not lead it at $k=1$ ($-$0.099, $-$0.011, and $-$0.094): V4.1's lead did not replicate (F2a failed), and the other two models stay within the archived margin of 0.10 (F2b held), although both trail significantly before correction (one-sided $p=0.027$ and 0.040).
Plan-first beats Slow at $k=1$ by 0.242, 0.167, and 0.208 (F3 held).
Think-ahead beats Slow at $k=1$ by 0.088, 0.121, and 0.060 but trails Fast$\cdot$Text at $k=4$ by 0.418, 0.219, and 0.340 (F5 held).
Because plan-first's first call holds the robot, the warp charges it together with the fast branch's calls; archived after the paused runs, it predicts plan-first's 60\,s scores within 0.027 for Qwen3.8 and 0.004 for Gemma-4 31B but over-predicts V4.1's by 0.066 at $k=1$ and 0.044 at $k=4$, beyond the archived 0.05 (F4a failed; F4b, no under-prediction beyond 0.05, held).
At $k=4$ Qwen3.8's first plan arrives after 60\,s, and its plan-first scores 0 at 60\,s.
Forcing an answer when a planning call reaches the token limit leaves these conclusions in place (Sec.~\ref{sec:s_trunc}).

\section{Replies cut off at the token limit}
\label{sec:s_trunc}

\begin{table}[t]
  \centering
  \footnotesize
  \setlength{\tabcolsep}{4pt}
  \begin{tabular}{@{}llccc@{}}
    \toprule
    Calls & Model & Paused & $k{=}1$ & $k{=}4$ \\
    \midrule
    Slow, 8 tasks & Qwen3.8 & 27.1 & 5.0 & 4.4 \\
     & V4.1 & 26.8 & 14.9 & 3.7 \\
    \midrule
    Slow, 26 tasks & Qwen3.8 & 32.0 & 15.0 & 4.7 \\
     & V4.1 & 40.5 & 26.6 & 10.5 \\
     & Gemma & 9.3 & 2.6 & 0.8 \\
    \midrule
    Slow, 59 tasks & Qwen3.8 & 26.3 & 15.5 & 7.2 \\
     & V4.1 & 39.2 & 30.6 & 14.2 \\
     & Gemma & 8.4 & 2.3 & 0.9 \\
    \midrule
    Dual$\cdot$Plan, 8 tasks & Qwen3.8 & 28.1 & 23.7 & 20.5 \\
     & V4.1 & 55.4 & 50.0 & 34.6 \\
    \midrule
    Plan-first, 8 tasks & Qwen3.8 & 27.7 & 3.1 & 5.0 \\
     & V4.1 & 52.2 & 31.1 & 14.9 \\
    \midrule
    Dual$\cdot$Plan, 59 tasks & Qwen3.8 & 72.0 & 55.7 & 42.0 \\
     & V4.1 & 76.1 & 63.3 & 60.0 \\
    \bottomrule
  \end{tabular}
  \caption{Share of thinking calls (\%) that reach the 4{,}096-token limit without an answer: Slow's decisions and the planning calls of Dual$\cdot$Plan and plan-first (59 tasks: token runs as specified). Counted after the fact, not archived.}
  \label{tab:s_trunc}
\end{table}

Slow, think-ahead, and the planning calls of the dual agents think for at most 4{,}096 output tokens.
A reply that reaches the limit without an answer is invalid: Slow decides again, and a dual agent's planner replans after 2\,s while its fast branch acts.
Table~\ref{tab:s_trunc} counts such replies.
They are more frequent when paused, where an agent stuck on one state thinks again on the same state, than on the timed clocks.
On the eight tasks they take 1--3\,s of a 60\,s budget per Slow episode at $k=1$, but half of V4.1's planning calls end this way, and 42--76\% of the planning calls on the 59 tasks; on the 26 confirmatory tasks (seed 3), 1--27\% of Slow's timed calls end this way.

Two analyses bound their effect.
First, every archived replay charges nothing for invalid calls, as if a cut-off reply were retried at once; it predicts Slow's measured 60\,s scores within 0.03 for Qwen3.8 and Gemma-4 31B on the 8, 26, and 59 tasks and over-predicts V4.1's by at most 0.055, which bounds what cut-off replies cost Slow.
Second, we archived forced answers (criteria A1--A3 and B1--B2 in Table~\ref{tab:s_archive}, with two amendments made before any run): when a call reaches the limit without an answer, its thinking is continued once with at most 512 more tokens, and both calls are charged by the clock.
Forced answers are valid in 97\% of cases for Qwen3.8 and 72\% for V4.1 (99\% and 83\% with a thinking limit of 1{,}024), and forced plans in 94--99\% and 69--74\%.
On the 26 tasks forced Slow differs from Slow at 60\,s by $+$0.012 and $+$0.012 for Qwen3.8 and $+$0.029 and $-$0.003 for V4.1 at $k=1$ and 4 (A1 held), still trails Fast$\cdot$Text by 0.329, 0.418, 0.149, and 0.301 (A2 held), and Slow capped at 1{,}024 tokens with a forced answer trails it by 0.276, 0.401, 0.114, and 0.263 (A3 held).
When paused, forcing raises Slow's 60\,s score from 0.706 to 0.752 and from 0.718 to 0.801, so cut-off replies had understated thinking's lead when time is free.
On the eight tasks, forcing planning calls changes V4.1's Dual$\cdot$Plan and plan-first by at most 0.028; plan-first still trails Fast$\cdot$Text at $k=4$ ($-$0.522 and $-$0.069; B1 held), and V4.1's still leads it at $k=1$ ($+$0.103; B2 held).
For Qwen3.8 forcing raises plan-first by 0.092 at $k=1$ (4/0), to 0.764 against 0.740 for Fast$\cdot$Text, and Dual$\cdot$Plan by 0.051 (descriptive).
The budget experiment of Sec.~\ref{sec:s_budget} continued forced answers for at most 128 tokens, which left 28\% of V4.1's forced answers without a complete action.

\section{Frontier closed models}
\label{sec:s_frontier}

\begin{table}[t]
  \centering
  \footnotesize
  \setlength{\tabcolsep}{3.5pt}
  \begin{tabular}{@{}lcccc@{}}
    \toprule
    & \multicolumn{2}{c}{Paused} & \multicolumn{2}{c}{$k{=}1$ (API speed)} \\
    \cmidrule(lr){2-3}\cmidrule(l){4-5}
    Model & Text & Slow & Text & Slow \\
    \midrule
    GPT-6.1 Sol & .899 & .909 & .799 & .741 \\
    Claude Opus 5.5 & .878 & .878 & .754 & .734 \\
    Gemini 4 Argon & .880 & .909 & .651 & .434 \\
    \bottomrule
  \end{tabular}
  \caption{Frontier closed models on the visual track: $S(60)$, 8 tasks, three seeds. Profiles are fit to their API latencies.}
  \label{tab:s_frontier}
\end{table}

We ran GPT-6.1 Sol, Claude Opus 5.5, and Gemini 4 Argon through OpenRouter on the visual track, as Fast$\cdot$Text (lowest reasoning effort, since these models do not accept reasoning off) and as Slow (high effort, with 4{,}096 output tokens including reasoning), paused and on the token clock at $k=1$ with profiles fit to the paused runs' API latencies.
At the lowest effort, the median direct answer of Sol, Opus, and Argon spends 0--18, about 150, and 0 tokens on reasoning.
Their median call takes 5.7, 6.3, and 7.7\,s; Slow's calls take 7.6, 7.6, and 13.3\,s.
When paused, the three models nearly saturate the track: Sol and Opus score the same with and without reasoning on every task (0.940 and 0.878 at 300\,s), and Argon gains 0.050 from it (2 tasks better, none worse).
Charged at API speed, reasoning lowers their 60\,s score below answering directly by 0.058, 0.019, and 0.216 (Argon: worse on 7 tasks, better on none, $p=0.016$), while 300\,s scores are unchanged.
Replaying the paused runs with the fitted profiles, archived before the timed runs, predicts the six timed 60\,s scores with MAE 0.006 (largest error 0.013).
These runs cost about \$42.

\section{The state track at 60 and 300 seconds}
\label{sec:s_state300}

\begin{table*}[t]
  \centering
  \footnotesize
  \setlength{\tabcolsep}{4.6pt}
  \begin{tabular}{@{}lcccccccccccc@{}}
    \toprule
    & \multicolumn{6}{c}{Qwen3.8} & \multicolumn{6}{c}{DeepSeek-V4.1} \\
    \cmidrule(lr){2-7}\cmidrule(l){8-13}
    & \multicolumn{3}{c}{$S(60)$} & \multicolumn{3}{c}{$S(300)$} & \multicolumn{3}{c}{$S(60)$} & \multicolumn{3}{c}{$S(300)$} \\
    \cmidrule(lr){2-4}\cmidrule(lr){5-7}\cmidrule(lr){8-10}\cmidrule(l){11-13}
    Agent & Paused & Wall & Token & Paused & Wall & Token & Paused & Wall & Token & Paused & Wall & Token \\
    \midrule
    Random & \multicolumn{3}{c}{.373} & \multicolumn{3}{c}{.620} & \multicolumn{3}{c}{.373} & \multicolumn{3}{c}{.620} \\
    Fast$\cdot$Jev & .722 & .714 & \textbf{.697} & .840 & .811 & .806 & .638 & .609 & .616 & .786 & .766 & .759 \\
    Fast$\cdot$Text & \textbf{.739} & .687 & .610 & .830 & .802 & .812 & .683 & \textbf{.666} & .597 & .791 & .800 & .805 \\
    Slow & .727 & .547 & .327 & .842 & .758 & .710 & \textbf{.726} & .597 & .343 & \textbf{.838} & .798 & .687 \\
    Dual$\cdot$Plan & .731 & \textbf{.721} & .696 & \textbf{.845} & \textbf{.815} & \textbf{.817} & .709 & .649 & \textbf{.631} & .822 & .790 & .770 \\
    Dual$\cdot$Advice & .726 & .714 & .679 & .827 & .808 & .802 & .648 & .641 & \textbf{.631} & .809 & \textbf{.805} & \textbf{.809} \\
    \bottomrule
  \end{tabular}
  \caption{State track: time-budget scores on 60 tasks at 60 and 300\,s, three seeds per clock (between-seed standard deviation at most 0.029). Token: standard profile, decoding $3\times$ slower than the H20 profile used elsewhere. Bold: column maxima, not significance.}
  \label{tab:s_leaderboard}
\end{table*}

Table~\ref{tab:s_leaderboard} gives the state-track results that the main paper cites.
At 300\,s the agents lie within 0.04 of each other when paused: thinking adds 0.002 for Qwen3.8 and 0.052 for V4.1 over Fast$\cdot$Jev (CI [0.010, 0.101] for V4.1).
Charging time costs Slow 0.083 on the wall clock (CI [0.036, 0.138]) and 0.131 on the token clock (CI [0.071, 0.199]) for Qwen3.8, while Fast$\cdot$Jev changes by at most 0.03.
Where thinking adds no quality, charging its time can only cost: Qwen3.8's Slow loses 0.399 at 60\,s on the token clock and draws level with Fast$\cdot$Jev only with four times faster compute.

The image ablation on the visual track that the main paper cites with this section is reported in full in Sec.~\ref{sec:s_visual300}.

\section{The visual track at 60 and 300 seconds}
\label{sec:s_visual300}

\begin{table*}[t]
  \centering
  \footnotesize
  \setlength{\tabcolsep}{4.6pt}
  \begin{tabular}{@{}lcccccccccccc@{}}
    \toprule
    & \multicolumn{6}{c}{Qwen3.8} & \multicolumn{6}{c}{DeepSeek-V4.1} \\
    \cmidrule(lr){2-7}\cmidrule(l){8-13}
    & \multicolumn{3}{c}{$S(60)$} & \multicolumn{3}{c}{$S(300)$} & \multicolumn{3}{c}{$S(60)$} & \multicolumn{3}{c}{$S(300)$} \\
    \cmidrule(lr){2-4}\cmidrule(lr){5-7}\cmidrule(lr){8-10}\cmidrule(l){11-13}
    Agent & Paused & $k{=}1$ & $k{=}4$ & Paused & $k{=}1$ & $k{=}4$ & Paused & $k{=}1$ & $k{=}4$ & Paused & $k{=}1$ & $k{=}4$ \\
    \midrule
    Fast$\cdot$Jev & .633 & .611 & .570 & .686 & .639 & .630 & .650 & .636 & .614 & .691 & .716 & .711 \\
    Fast$\cdot$Text & .736 & .740 & .600 & .762 & .754 & .734 & .781 & .750 & .670 & .785 & .793 & .751 \\
    Slow & .864 & .444 & .103 & .864 & .800 & .581 & \textbf{.878} & .617 & .302 & .878 & .870 & .786 \\
    Think-ahead & .871 & .525 & .113 & .871 & .878 & .624 & \textbf{.878} & .756 & .352 & .878 & \textbf{.884} & .823 \\
    Plan-first & .864 & .672 & .024 & .864 & \textbf{.881} & \textbf{.878} & \textbf{.878} & \textbf{.849} & .595 & .878 & .878 & .878 \\
    Dual$\cdot$Plan & \textbf{.876} & .704 & .578 & \textbf{.947} & .793 & .646 & .871 & .682 & .602 & \textbf{.889} & .748 & .726 \\
    Dual$\cdot$Advice & .690 & .625 & .656 & .724 & .664 & .708 & .656 & .547 & .572 & .705 & .698 & .714 \\
    \midrule
    Student: Qwen3-VL-8B & .787 & .773 & \textbf{.781} & .808 & .793 & .801 & .781 & .775 & \textbf{.814} & .856 & .850 & \textbf{.889} \\
    Student: Qwen3.8 & .783 & \textbf{.808} & .772 & .783 & .808 & .803 & .772 & .769 & .738 & .852 & .849 & .849 \\
    \bottomrule
  \end{tabular}
  \caption{Visual reasoning track on the eight tasks (seeds 2--4): the right half of Table~1 of the main paper with the 300\,s columns; $S(300)$ is the final score. Students are one-token deciders distilled from the column model's Slow agent on other goals, and paused Dual$\cdot$Plan replans when a skill ends. A random agent scores .379 at 60\,s and .601 at 300\,s. Bold: column maxima, not significance.}
  \label{tab:s_visual300}
\end{table*}

Table~\ref{tab:s_visual300} adds the 300\,s columns to the eight-task half of Table~1 of the main paper.
Within 300\,s at $k=1$, Slow, think-ahead, plan-first, and thinking at subgoal starts (Table~\ref{tab:s_gated}) all score above Fast$\cdot$Text for both models (0.80--0.88 against 0.75--0.79; descriptive); at $k=4$, plan-first and the students stay above it for both models, and Slow and think-ahead for V4.1 only.

\paragraph{Removing the image.}
The main paper's ``without the image Slow loses 0.25--0.48 at 300\,s'' refers to the eight tasks on the paused clock: Slow falls from 0.864 to 0.383 for Qwen3.8 and from 0.878 to 0.630 for V4.1.
Fast$\cdot$Text falls further, from 0.762 to 0.403 and from 0.785 to 0.251, so without the image Slow's lead over Fast$\cdot$Text changes from $+$0.10 to $-$0.02 for Qwen3.8 and from $+$0.09 to $+$0.38 for V4.1.
Without the image every agent ends near or below the random agent (0.60 at 300\,s on these tasks): the track depends on the image.
The role of inference is clearest on the state track, where objects are named and located and thinking adds only 0.002 for Qwen3.8 and 0.052 for V4.1 at 300\,s when paused (Sec.~\ref{sec:s_state300}).

\section{All open models on the state track}
\label{sec:s_allmodels}

\begin{table*}[t]
  \centering
  \footnotesize
  \setlength{\tabcolsep}{5pt}
  \begin{tabular}{@{}llcccccc@{}}
    \toprule
    & & \multicolumn{3}{c}{$S(60)$} & \multicolumn{3}{c}{$S(300)$} \\
    \cmidrule(lr){3-5}\cmidrule(l){6-8}
    Model & Agent & Paused & Wall & Token & Paused & Wall & Token \\
    \midrule
    Gemma-4-31B & Fast$\cdot$Jev & .705 & .673 & .669 & .826 & .780 & .775 \\
     & Fast$\cdot$Text & .742 & .640 & .599 & .841 & .796 & .786 \\
     & Dual$\cdot$Advice & .722 & .681 & .682 & .819 & .792 & .801 \\
    \midrule
    Qwen3-VL-32B & Fast$\cdot$Jev & .681 & .634 & .658 & .766 & .723 & .744 \\
     & Fast$\cdot$Text & .695 & .622 & .525 & .796 & .765 & .761 \\
     & Dual$\cdot$Advice & .657 & .618 & .605 & .773 & .744 & .745 \\
    \midrule
    Qwen3-VL-8B & Fast$\cdot$Jev & .588 & .550 & .581 & .637 & .615 & .638 \\
     & Fast$\cdot$Text & .523 & .525 & .463 & .598 & .598 & .596 \\
     & Dual$\cdot$Advice & .528 & .518 & .527 & .621 & .622 & .642 \\
    \midrule
    Gemma-4-E4B & Fast$\cdot$Jev & .317 & .331 & .316 & .437 & .451 & .454 \\
     & Fast$\cdot$Text & .262 & .260 & .176 & .285 & .311 & .289 \\
     & Dual$\cdot$Advice & .380 & .365 & .342 & .526 & .517 & .533 \\
    \midrule
    Qwen3-VL-4B & Fast$\cdot$Jev & .496 & .486 & .481 & .557 & .573 & .582 \\
     & Fast$\cdot$Text & .593 & .559 & .501 & .676 & .641 & .632 \\
     & Dual$\cdot$Advice & .528 & .490 & .486 & .664 & .611 & .639 \\
    \midrule
    Qwen3-VL-2B & Fast$\cdot$Jev & .332 & .357 & .333 & .404 & .418 & .391 \\
     & Fast$\cdot$Text & .338 & .321 & .231 & .370 & .375 & .333 \\
     & Dual$\cdot$Advice & .425 & .414 & .386 & .503 & .504 & .495 \\
    \bottomrule
  \end{tabular}
  \caption{State track, 60 tasks: the six open models that run only the designs without thinking (Qwen3.8 and V4.1 are in Table~\ref{tab:s_leaderboard}). Wall and token columns average three seeds; the paused column uses seed 1. Token: standard profile, as in Table~\ref{tab:s_leaderboard}. The random agent scores 0.373 at 60\,s and 0.620 at 300\,s.}
  \label{tab:s_allmodels}
\end{table*}

Table~\ref{tab:s_allmodels} lists the other six open models.
Gemma-4-31B matches Qwen3.8 when paused (Fast$\cdot$Text 0.841 at 300\,s, against 0.830).
On the token clock, Fast$\cdot$Text loses the most at 60\,s for every model (0.06--0.17 below its paused score, against at most 0.04 for Fast$\cdot$Jev), because it writes the longest outputs.
At 300\,s, Gemma-4-E4B and Qwen3-VL-2B fall below the random agent in every design and Qwen3-VL-8B is level with it; the random agent never stops acting, which the full score rewards.
Advice from the same model with thinking off lifts the three weakest fast branches by about 0.1 at 300\,s when paused (Gemma-4-E4B $+$0.089, Qwen3-VL-4B $+$0.107, Qwen3-VL-2B $+$0.099) and the stronger ones by at most 0.007, as in the dose--response of Sec.~\ref{sec:s_headroom}.

\begin{figure*}[t]
  \centering
  \includegraphics[width=\linewidth]{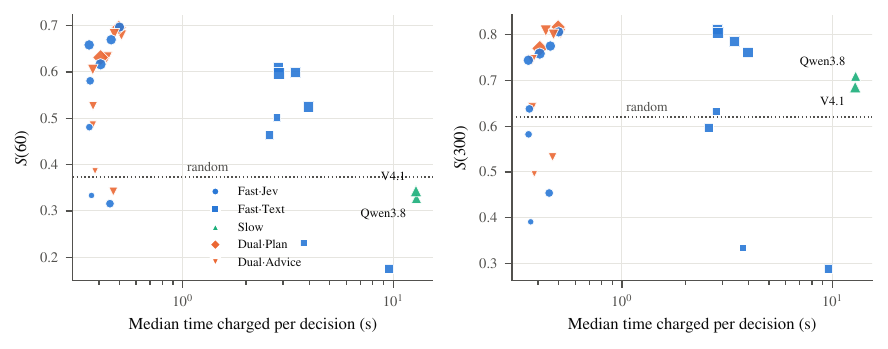}
  \caption{Median time charged per decision (the fast branch's, for dual designs; token clock, standard profile) against $S(60)$ (left) and $S(300)$ (right) for every open model and design on the state track. Marker shape gives the design and size the model size. The best 60\,s scores are Qwen3.8 Fast$\cdot$Jev (0.697), Qwen3.8 Dual$\cdot$Plan (0.696), and Gemma-4-31B Dual$\cdot$Advice (0.682); the best 300\,s scores are Qwen3.8 Dual$\cdot$Plan (0.817), Qwen3.8 Fast$\cdot$Text (0.812), and V4.1 Dual$\cdot$Advice (0.809).}
  \label{fig:s_latency}
\end{figure*}

Figure~\ref{fig:s_latency} places every open model and design by the median time it charges per decision.
One-token decisions cost 0.36--0.50\,s and give the best 60\,s scores; Fast$\cdot$Text costs 2.6--9.6\,s and thinking 12.8--12.9\,s, which leaves Slow at 0.327 and 0.343 at 60\,s.
At 300\,s Slow recovers to 0.710 and 0.687, but the best scores still come from designs that decide in under 3\,s.

\paragraph{An open decision model.}
Fast$\cdot$Jev reads decisions from the first token of a general model.
To compare it with a model trained for this interface, we ran JEV-27B (released as \texttt{autotrust/JEV-27B} under Apache-2.0), which adds a LoRA-trained decision head to the text tower of Qwen3.8-27B and was trained to imitate Jev; it is not affiliated with Jev's developer.
It served as the fast branch on the state track (60 tasks, seed 1, text state only, as for Jev-1.14 on this track), with the legal actions passed as named options and completion checks answered by the base model.
Before its paused runs we archived three criteria (Q1--Q3 in Table~\ref{tab:s_archive}) and a deployment profile fit on its wall-clock run ($a=0.049$\,s, $P=2{,}244$, $D=54.7$\,tok/s).
Paused, it scores 0.767 at 300\,s, 0.045 below Qwen3.8's Fast$\cdot$Jev on the same seed (CI [$-$0.124, 0.025]) and within the archived margin of 0.05 (Q1 held), so a decision head on the same backbone decides about as well as our first-token readout.
The warp predicts its 60\,s scores on the token clock with MAE 0.018 (largest error 0.028; Q3 held).
Its 60\,s score falls from 0.670 when paused to 0.615 at $k=1$ and 0.592 at $k=4$, a drop of 0.078 where we had required at most 0.05 (Q2 failed).

\section{Compute frontiers of two more models}
\label{sec:s_frontier_vl}

\begin{figure*}[t]
  \centering
  \includegraphics[width=\linewidth]{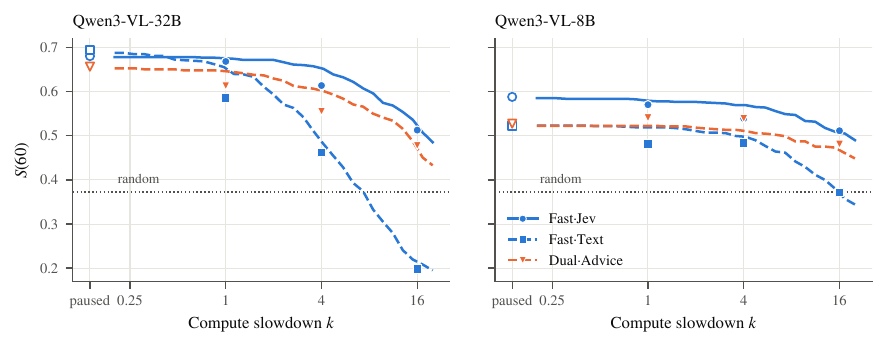}
  \caption{Compute frontiers of Qwen3-VL-32B and 8B on the state track, as in Fig.~4(c) of the main paper: lines are warp predictions from one paused run, filled markers the measured compute sweep (one seed, deployment profiles), and hollow markers the paused scores.}
  \label{fig:s_frontier_vl}
\end{figure*}

\begin{figure*}[t]
  \centering
  \includegraphics[width=\linewidth]{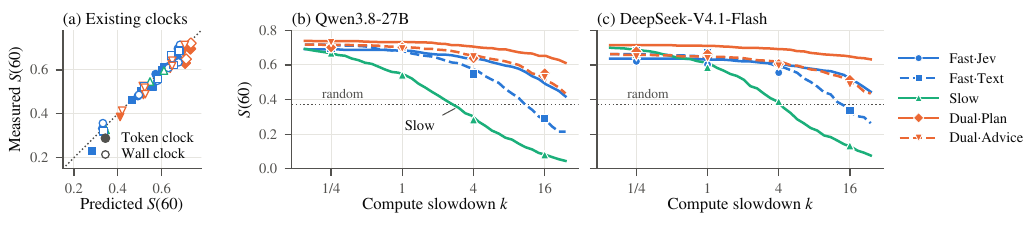}
  \caption{Predictions on the state track; panels (a) and (b) are Fig.~4(a, c) of the main paper. (a) Predicted and measured 60\,s scores from one paused run; marker shape and color give the agent as in the legend. (b, c) Compute sweeps of Qwen3.8 and DeepSeek-V4.1: lines are predictions, markers token-clock runs; Dual$\cdot$Plan falls below its prediction as compute slows.}
  \label{fig:s_warp}
\end{figure*}

Figure~\ref{fig:s_warp} adds DeepSeek-V4.1's sweep to the panel shown in the main paper.
Figure~\ref{fig:s_frontier_vl} repeats Fig.~4(c) of the main paper for Qwen3-VL-32B and 8B, which run only the designs without thinking; the warp from one paused run again tracks the measured sweep.
Fast$\cdot$Text, which writes the longest outputs, pays most for slower compute: Qwen3-VL-32B's falls from 0.695 when paused to 0.586 at $k=1$, 0.463 at $k=4$, and 0.198 at $k=16$, while its Fast$\cdot$Jev falls from 0.681 to 0.669, 0.614, and 0.513.
Qwen3-VL-8B decodes faster and writes less, and all three of its designs stay within 0.05 of their paused scores up to $k=4$.
The sweep predictions were archived before any timed result (60 tasks, four speeds, one seed): their MAE at 60\,s is 0.016 for the 12 Qwen3.8 configurations then complete and 0.019--0.023 for all 20, of which Slow and Dual$\cdot$Plan were archived on 41 and 15 tasks, and 0.016--0.031 for three other models.

\section{Score over time}
\label{sec:s_sb}

\begin{figure*}[t]
  \centering
  \includegraphics[width=\linewidth]{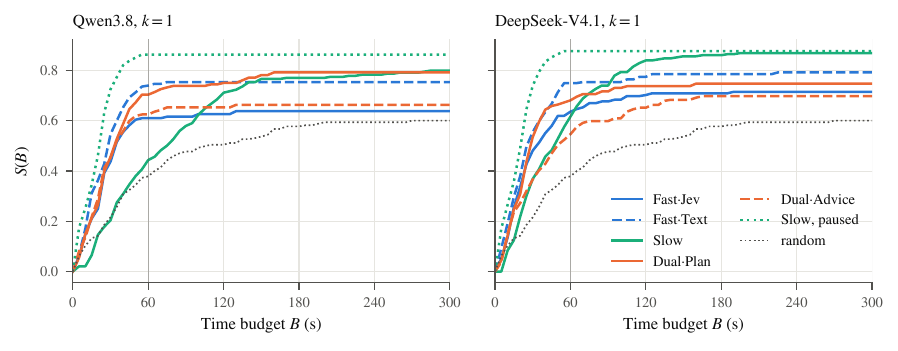}
  \caption{Time-budget score $S(B)$ at every budget on the visual reasoning track at $k=1$ (H20 deployment profiles, seeds 2--4), with Slow on the paused clock and the random agent for reference. The vertical line marks $B=60$\,s.}
  \label{fig:s_sb}
\end{figure*}

Figure~\ref{fig:s_sb} shows $S(B)$ at every budget on the visual track at $k=1$.
One-token and text decisions gain early and level off, while Slow starts slowly and overtakes Fast$\cdot$Jev for good after 101\,s and 64\,s and Fast$\cdot$Text after 146\,s and 93\,s, for Qwen3.8 and V4.1.
By 300\,s it scores best of the five designs for both (0.800 and 0.870; plan-first and think-ahead score higher, Table~\ref{tab:s_visual300}), but when paused it would lead from the start.

\paragraph{When Slow stops trailing.}
On the 26 tasks at reference speed, Qwen3.8's Slow stops trailing Fast$\cdot$Jev after 139\,s and Fast$\cdot$Text after 256\,s (Fig.~3b of the main paper).
V4.1's stops trailing Fast$\cdot$Jev after 67\,s but still trails Fast$\cdot$Text slightly at 300\,s, and Gemma-4 31B's trails both until 300\,s.
At $k=4$, only V4.1's Slow stops trailing Fast$\cdot$Jev within 300\,s, after 250\,s.

\section{Where the time cost falls}
\label{sec:s_categories}

\begin{table*}[t]
  \centering
  \footnotesize
  \setlength{\tabcolsep}{4pt}
  \begin{tabular}{@{}lcccccccccccccc@{}}
    \toprule
    & & \multicolumn{6}{c}{Qwen3.8} & \multicolumn{6}{c}{DeepSeek-V4.1} \\
    \cmidrule(lr){3-8}\cmidrule(l){9-14}
    & & \multicolumn{2}{c}{Fast$\cdot$Jev} & \multicolumn{2}{c}{Fast$\cdot$Text} & \multicolumn{2}{c}{Slow} & \multicolumn{2}{c}{Fast$\cdot$Jev} & \multicolumn{2}{c}{Fast$\cdot$Text} & \multicolumn{2}{c}{Slow} \\
    \cmidrule(lr){3-4}\cmidrule(lr){5-6}\cmidrule(lr){7-8}\cmidrule(lr){9-10}\cmidrule(lr){11-12}\cmidrule(l){13-14}
    Category & Subgoals & P & T & P & T & P & T & P & T & P & T & P & T \\
    \midrule
    Ideal & 7.6 & .803 & .745 & .769 & .724 & .787 & .467 & .758 & .753 & .728 & .685 & .761 & .504 \\
    Memory $\cdot$ Execution & 10.4 & .633 & .617 & .630 & .458 & .602 & .236 & .464 & .506 & .621 & .517 & .674 & .177 \\
    Memory $\cdot$ Exploration & 11.9 & .755 & .770 & .780 & .591 & .749 & .232 & .614 & .576 & .676 & .561 & .736 & .274 \\
    Mix & 10.6 & .653 & .596 & .719 & .548 & .675 & .158 & .524 & .444 & .647 & .452 & .645 & .185 \\
    Observation Mismatch & 7.6 & .736 & .696 & .783 & .656 & .792 & .425 & .709 & .658 & .709 & .676 & .776 & .454 \\
    Random Disturbance & 7.6 & .752 & .756 & .754 & .683 & .756 & .445 & .761 & .762 & .715 & .690 & .765 & .465 \\
    \bottomrule
  \end{tabular}
  \caption{$S(60)$ on the state track by task category, paused (P) and on the token clock (T, standard profile), three seeds. Subgoals: mean number per task.}
  \label{tab:s_categories}
\end{table*}

Table~\ref{tab:s_categories} splits the 60\,s scores of the state track by category.
Fast$\cdot$Jev changes by at most 0.06 (Qwen3.8) and 0.08 (V4.1) in any category when time is charged, so for one-token decisions no category is time-sensitive.
Writing and thinking cost time everywhere, most on the longest tasks: Slow loses 0.26--0.52 in every category (Qwen3.8 0.31--0.52), most in Memory $\cdot$ Exploration and Mix (0.52 for Qwen3.8), which have the most subgoals, and Fast$\cdot$Text loses 0.17--0.19 there against 0.05 on Ideal tasks.
Random Disturbance moves objects as tasks progress rather than over time, and Slow loses no more there than on Ideal tasks.

\section{Closed models}
\label{sec:s_closed}

\begin{table}[t]
  \centering
  \scriptsize
  \setlength{\tabcolsep}{2.2pt}
  \begin{tabular}{@{}llcccccccc@{}}
    \toprule
    & & \multicolumn{4}{c}{State track} & \multicolumn{4}{c}{Visual track} \\
    \cmidrule(lr){3-6}\cmidrule(l){7-10}
    & & \multicolumn{2}{c}{$S(60)$} & \multicolumn{2}{c}{$S(300)$} & \multicolumn{2}{c}{$S(60)$} & \multicolumn{2}{c}{$S(300)$} \\
    \cmidrule(lr){3-4}\cmidrule(lr){5-6}\cmidrule(lr){7-8}\cmidrule(l){9-10}
    Fast branch & Agent & P & API & P & API & P & API & P & API \\
    \midrule
    Jev-1.14 & Fast$\cdot$Jev & .709 & .696 & .814 & .817 & .718 & .697 & .743 & .745 \\
     & Dual$\cdot$Plan & -- & .690 & -- & .807 & -- & .747 & -- & .759 \\
     & Dual$\cdot$Advice & -- & .687 & -- & .786 & -- & .715 & -- & .768 \\
    \midrule
    Luna, decisions & Fast$\cdot$Jev & .520 & .477 & .596 & .589 & .321 & .318 & .373 & .409 \\
     & Dual$\cdot$Plan & -- & .584 & -- & .722 & -- & .477 & -- & .725 \\
     & Dual$\cdot$Advice & -- & .535 & -- & .678 & -- & .464 & -- & .631 \\
    \midrule
    GPT-6 Luna & Fast$\cdot$Text & .661 & .515 & .787 & .754 & .753 & .554 & .801 & .760 \\
     & Slow & .725 & .564 & .849 & .806 & .857 & .629 & .899 & .850 \\
    \bottomrule
  \end{tabular}
  \caption{Closed models through OpenRouter: time-budget scores paused (P) and on token clocks fit to the API latencies (API). State track: 60 tasks, seed 1; visual track: eight tasks, seeds 2--4. In the dual agents GPT-6 Luna is the slow branch, sending plans or advice; they ran on the API clock only. A random agent scores 0.373 and 0.620 on the state track and 0.379 and 0.601 on the visual track (60 and 300\,s).}
  \label{tab:s_closed}
\end{table}

Table~\ref{tab:s_closed} gives every closed-model run; Table~2 of the main paper places the visual-track runs next to three frontier models (Sec.~\ref{sec:s_frontier}) and the open models.
Jev-1.14 keeps 97--98\% of its paused 60\,s score on both tracks and scores like Qwen3.8's Fast$\cdot$Jev on the state track (0.709 paused, against 0.722), whereas GPT-6 Luna's decision mode scores 0.32--0.52, far below Luna's own direct answers.
At API speed GPT-6 Luna's two chat modes keep the same share of their paused 60\,s scores, 78\% on the state track and 73--74\% on the visual track, so its thinking still leads its direct answers there, by 0.049 and 0.075.
GPT-6 Luna's plans lift its decision mode by 0.133 and 0.316 at 300\,s, while Jev-1.14 gains at most 0.013 from them; the archived criteria for these runs are R1--R3 and VO1--VO3 in Table~\ref{tab:s_archive}.

Jev-1.14 and GPT-6 Luna's decision mode are called through OpenRouter's decisions endpoint, which takes the state and the legal options and returns a probability for each option; GPT-6 Luna's text and thinking modes use the chat endpoint.
The decisions endpoint reports no cached tokens and accepts no seed.
Jev-1.14 requires at least 78{,}400 pixels per request, so on the state track ($256\times256$) it receives no image; on the visual track ($512\times512$) it does.

Profiles are fit to API latencies as in Sec.~3.4.
The latency of decision calls does not depend measurably on token counts, so each is charged a constant: 0.58\,s for Jev-1.14 and 1.13\,s for Luna's decision mode on the state track, 0.98\,s and 1.26\,s on the visual track.
GPT-6 Luna's chat calls are charged 2.24\,s plus 81.3 output tokens/s on the state track ($R^2=0.79$) and 2.42\,s plus 75.7 tokens/s on the visual track ($R^2=0.91$); input is not charged separately because cache hits are not reported, so for these models, unlike the open ones, the profile cannot separate prefill from overhead.

OpenAI's policy filter rejected some of GPT-6 Luna's text-mode calls: 2.5\% on the state track (46 calls in 25 of 60 episodes) and 11\% on the visual track.
It never rejected thinking-mode or decision calls with the same prompts.
We retried each rejected call once and counted calls rejected twice (4 and 12) as invalid replies.

\section{Pilots that were stopped}
\label{sec:s_stopped}

We stopped three attempts to make thinking matter more on the state track, each by a rule archived before its pilot.

\textbf{Harder instructions.}
On six tasks we added conditional instructions whose correct branch depends on the scene, at two levels of difficulty.
At the harder level Slow led Fast$\cdot$Jev by 0.024 (Qwen3.8) and 0.075 (V4.1), short of the required 0.10.
Slow never chose a wrong branch while Fast$\cdot$Jev chose 2--3 per level, but five of the six tasks were at ceiling without the conditions.

\textbf{Mid-task rearrangement.}
A message 20\,s into the task moves some objects to new destinations.
The pilot met its feasibility criteria, but Fast$\cdot$Jev placed 10 of 12 affected objects correctly and Slow 9 of 10, too close to separate the agents with this many objects, so we did not run it in full.

\textbf{Longer tasks.}
Appending moves of the same objects to reach 14--21 subgoals made agents skip intermediate placements, which the scorer, advancing each object's subgoals in order, counts as lost (60--93\% of lost subgoals).
Stating that every step is checked did not help: skipped placements remained 84\% and 67\% of lost subgoals for Qwen3.8 and V4.1, against a required 25\%.
Plans did exhaust their tokens far more often on these tasks (46--60\% of calls against 10--26\%); a valid test of length needs scenes with more objects.

\section{Extending the visual reasoning track to 59 tasks}
\label{sec:s_visual59}

\begin{table}[t]
  \centering
  \footnotesize
  \setlength{\tabcolsep}{3.4pt}
  \begin{tabular}{@{}llcccccc@{}}
    \toprule
    & & \multicolumn{3}{c}{$S(60)$} & \multicolumn{3}{c}{$S(300)$} \\
    \cmidrule(lr){3-5}\cmidrule(l){6-8}
    Model & Agent & Paused & $k{=}1$ & $k{=}4$ & Paused & $k{=}1$ & $k{=}4$ \\
    \midrule
    Qwen3.8 & Fast$\cdot$Jev & .474 & .467 & .414 & .575 & .570 & .592 \\
    & Slow & .701 & .277 & .106 & .758 & .637 & .375 \\
    & Slow, no image & .341 & -- & -- & .354 & -- & -- \\
    \midrule
    V4.1 & Fast$\cdot$Jev & .436 & .393 & .385 & .514 & .496 & .465 \\
    & Slow & .626 & .339 & .163 & .656 & .596 & .454 \\
    & Slow, no image & .459 & -- & -- & .498 & -- & -- \\
    \midrule
    Gemma-4 & Fast$\cdot$Jev & .581 & .566 & .525 & .670 & .710 & .696 \\
    & Slow & .685 & .294 & .072 & .781 & .665 & .430 \\
    \bottomrule
  \end{tabular}
  \caption{The visual reasoning track extended to 59 tasks, one seed: the paused pilot and the archived timed test (token clock, H20 deployment profiles). Gemma-4 31B (Gemma-4) was added later with the same protocol.}
  \label{tab:s_visual59}
\end{table}

To extend the track beyond eight tasks we kept the spatial references and their margins, computed them from the frame the agent actually sees first (after the mid-demonstration start of Observation Mismatching and Mix tasks), and named the objects that are hidden or that no spatial reference singles out, as in the label setting; 33 of the tasks name at least one object.
Identical objects with different destinations that can only be named cannot be told apart, so one task is dropped.
We archived the same criteria as for the eight-task pilot: with both models, Slow must beat Fast$\cdot$Jev by at least 0.10 at 300\,s, and the image must raise Slow by at least 0.20.
Table~\ref{tab:s_visual59} shows the pilot.
Thinking still helped both models (0.182, CI [0.077, 0.278], and 0.142, CI [0.013, 0.261]), and the image raised Qwen3.8's Slow agent by 0.403, but V4.1's only by 0.159 (CI [0.037, 0.275]): 0.230 on the 26 tasks with spatial references only, and 0.102 on the 33 that name objects.
The extension therefore failed, and the eight-task track remained our main visual track until the confirmatory test on 26 of these tasks below.

The pilot's paused runs can still be replayed with Eq.~2 of the main paper, which is nearly exact for agents whose calls block; on the eight original tasks, replaying the pilot's seed predicts the measured timed scores of seeds 2--4 within 0.03 on average (largest error 0.086).
We archived these replays as predictions for all 59 tasks and then ran the timed episodes (seed 1; criteria T1--T4 in Table~\ref{tab:s_archive}).
Slow minus Fast$\cdot$Jev at 60\,s was predicted to fall from $+$0.227 and $+$0.190 when paused to $-$0.317 and $-$0.208 at $k=4$ and to $-$0.179 and $-$0.048 at $k=1$.
The timed runs give $-$0.308 and $-$0.222 at $k=4$ (CIs [$-$0.381, $-$0.245] and [$-$0.293, $-$0.156]) and $-$0.190 and $-$0.053 at $k=1$ (CIs [$-$0.261, $-$0.126] and [$-$0.140, 0.038]), and at $k=4$ Slow is below Fast$\cdot$Jev on 53 and 49 of the 59 tasks (predicted 53 and 42).
Across the eight timed configurations the replay errs by 0.016 at 60\,s on average (largest 0.040); at 300\,s it overestimates Slow by 0.03--0.08, and with one seed its per-task errors at 60\,s average 0.05--0.11.
All 472 timed episodes passed the validity audit.
A second seed, run afterwards for all three clocks as a descriptive replication, agrees: Slow leads Fast$\cdot$Jev at 60\,s by 0.137 and 0.154 when paused (CIs [0.063, 0.209] and [0.051, 0.250]) and trails it by 0.200 and 0.075 at $k=1$ and by 0.340 and 0.227 at $k=4$.
Averaged over both seeds, the paused lead is 0.182 and 0.172, and at $k=4$ Slow trails on 59 and 51 of the 59 tasks.

\paragraph{A third model.}
We then added Gemma-4 31B with the same protocol, archiving its replay predictions after its paused runs (criteria G1--G3 in Table~\ref{tab:s_archive}).
Its Slow agent leads Fast$\cdot$Jev at 60\,s by 0.104 when paused (better on 24 tasks, worse on 8); the replay predicted $-$0.261 at $k=1$ and $-$0.443 at $k=4$, and the timed runs give $-$0.272 (CI [$-$0.334, $-$0.213]) and $-$0.453 (CI [$-$0.545, $-$0.367]), with Slow below Fast$\cdot$Jev on 53 and 57 of the 59 tasks.
The four 60\,s predictions err by 0.005 on average (largest 0.009), and all three criteria held.
A second seed (descriptive) agrees: Slow leads Fast$\cdot$Jev by 0.109 when paused and trails it by 0.310 at $k=1$ and 0.434 at $k=4$; averaged over both seeds, $+$0.106, $-$0.291, and $-$0.444, with Slow below Fast$\cdot$Jev at $k=4$ on 58 of the 59 tasks.
Its profile (Table~\ref{tab:s_profiles}) was fit on its non-thinking wall-clock runs, whose outputs are short (median 1, 95th percentile 132 tokens), so its decode rate for thinking is extrapolated; in the paused runs, with 16 episodes per instance, it decoded long outputs at about 40\,tok/s, so if anything $k=1$ is lenient to its Slow agent.
To hold 16 parallel episodes with long thinking, these runs used a larger KV cache than the runs the profile was fit on; paused and timed runs share one deployment.

\begin{table}[t]
  \centering
  \footnotesize
  \setlength{\tabcolsep}{3.4pt}
  \begin{tabular}{@{}llcccccc@{}}
    \toprule
    & & \multicolumn{3}{c}{$S(60)$} & \multicolumn{3}{c}{$S(300)$} \\
    \cmidrule(lr){3-5}\cmidrule(l){6-8}
    Model & Agent & Paused & $k{=}1$ & $k{=}4$ & Paused & $k{=}1$ & $k{=}4$ \\
    \midrule
    Qwen3.8 & Fast$\cdot$Jev & .450 & .483 & .432 & .523 & .556 & .514 \\
    & Fast$\cdot$Text & .618 & .618 & .479 & .633 & .667 & .558 \\
    & Slow & .706 & .277 & .049 & .712 & .681 & .420 \\
    \midrule
    V4.1 & Fast$\cdot$Jev & .467 & .484 & .457 & .531 & .550 & .557 \\
    & Fast$\cdot$Text & .685 & .636 & .507 & .746 & .722 & .713 \\
    & Slow & .718 & .458 & .209 & .718 & .689 & .581 \\
    & Slow, no image & .408 & -- & -- & .464 & -- & -- \\
    \midrule
    Gemma-4 & Fast$\cdot$Jev & .656 & .658 & .609 & .737 & .776 & .746 \\
    & Fast$\cdot$Text & .722 & .662 & .443 & .742 & .760 & .705 \\
    & Slow & .801 & .360 & .115 & .860 & .745 & .553 \\
    \bottomrule
  \end{tabular}
  \caption{Confirmatory test on the 26 tasks that refer to objects only by position: a new seed (3), token clock with H20 deployment profiles; Gemma-4: Gemma-4 31B.}
  \label{tab:s_v26}
\end{table}

\paragraph{A confirmatory test on 26 tasks.}
Post hoc, V4.1's image gain was 0.230 on the 26 tasks that refer to objects only by position, above the pilot's threshold of 0.20 (the archive of this test states 0.233, which is Slow's lead over Fast$\cdot$Jev on these tasks).
The pilot's archived stopping rule had excluded retrying on subsets of tasks, so this set departs from it; we treated it as a new hypothesis and, before running these tasks again with a new seed, archived the pilot's claims for exactly these tasks and all three models, with Holm correction across models (criteria V1--V4 in Table~\ref{tab:s_archive}; Table~\ref{tab:s_v26}).
All four held: every one-sided $p$ of V1, V3, and V4 is at most 0.0002, so all survive the correction.
These $p$ values come from the cluster bootstrap with 8{,}000 resamples, as $(1+\text{resamples with the opposite sign})/8{,}001$, so the smallest possible value is 0.000125.
The 26 tasks are not independent: they share 11 goal clusters (3, 3, 3, 3, 3, 3, 2, 2, 2, 1, and 1 tasks), eight of which hold the eight tasks of the main paper with their Observation Mismatching and Random Disturbance variants; three clusters are new (Ideal case 9 with its two variants, Mix case 4, and Mix cases 7 and 8).
The bootstrap above resamples these clusters.
As a check at the cluster level, we averaged within clusters and ran exact sign tests over the 11 clusters: Slow's paused lead over Fast$\cdot$Jev is positive in 9 clusters for each model ($p=0.007$, 0.004, and 0.004 for Qwen3.8, V4.1, and Gemma-4 31B); at $k=1$ Slow trails Fast$\cdot$Text in 11, 7, and 11 clusters ($p=0.001$, 0.016, and 0.001); at $k=4$ it trails both direct agents in all 11 clusters for every model ($p=0.001$); and the image gain is positive in 7 clusters and negative in 1 ($p=0.023$).
Slow's paused lead over Fast$\cdot$Text, by contrast, is not significant at the cluster level ($p=0.31$, 0.80, and 0.13).
Paused, Slow leads Fast$\cdot$Jev at 60\,s by 0.255, 0.251, and 0.145 for Qwen3.8, V4.1, and Gemma-4 31B (CIs [0.120, 0.380], [0.108, 0.399], and [0.069, 0.251]), and the image raises V4.1's Slow agent by 0.254 at 300\,s (CI [0.070, 0.432]).
At $k=4$ Slow trails Fast$\cdot$Jev by 0.383, 0.247, and 0.494 and Fast$\cdot$Text by 0.430, 0.298, and 0.329, and at $k=1$ it trails Fast$\cdot$Text by 0.341, 0.178, and 0.302.

\paragraph{More agents and a second seed.}
We archived replay predictions for Fast$\cdot$Text, Dual$\cdot$Advice, and Dual$\cdot$Plan on the 59 tasks from their paused runs (seed 1) and then ran them timed (criteria X1--X3 for Qwen3.8 and for V4.1).
The replay predicts Fast$\cdot$Text and Dual$\cdot$Advice at 60\,s with MAE 0.011 and 0.022 (largest error 0.050; X1 held), and Slow trails Fast$\cdot$Text at $k=4$ by 0.335 and 0.310 and at $k=1$ by 0.261 and 0.206 (CIs exclude 0; X2 and X3 held).
A second seed for Qwen3.8 (descriptive) agrees: $-$0.342 and $-$0.253.
Dual$\cdot$Plan is over-predicted by 0.16--0.21: its plans add 0.17 (Qwen3.8, two seeds) and 0.19 (V4.1) over Fast$\cdot$Jev at 60\,s when paused but only $-$0.01 to $+$0.07 when timed, and 42--63\% of its timed planning calls reach the token limit (Sec.~\ref{sec:s_trunc}), consistent with plans that arrive too late or not at all.
Advice adds 0.05--0.06 for Qwen3.8 (two seeds) and up to 0.074 for V4.1 when timed.
Qwen3.8's Dual$\cdot$Plan token runs were first launched with a coordinator option meant only for the paused clock (after a plan is voided, replan only when a skill ends); we reran them as specified and keep the first runs as a control, which score 0.03--0.04 lower at 60\,s.

\section{Learning decisions offline}
\label{sec:s_distill}

\begin{table*}[t]
  \centering
  \footnotesize
  \setlength{\tabcolsep}{5pt}
  \begin{tabular}{@{}lcccccccc@{}}
    \toprule
    & \multicolumn{4}{c}{Eight visual tasks (seeds 2--4)} & \multicolumn{4}{c}{14 other unseen-goal tasks (seed 1)} \\
    \cmidrule(lr){2-5}\cmidrule(l){6-9}
    & \multicolumn{3}{c}{$S(60)$} & $S(300)$ & \multicolumn{3}{c}{$S(60)$} & $S(300)$ \\
    \cmidrule(lr){2-4}\cmidrule(lr){5-5}\cmidrule(lr){6-8}\cmidrule(l){9-9}
    Agent & Paused & $k{=}1$ & $k{=}4$ & Paused & Paused & $k{=}1$ & $k{=}4$ & Paused \\
    \midrule
    Qwen3-VL-8B Fast$\cdot$Jev, base & .413 & .427 & .403 & .452 & .309 & .392 & .414 & .363 \\
    \quad student of Qwen3.8 Slow & .787 & .773 & .781 & .808 & .687 & .687 & .699 & .740 \\
    \quad student of V4.1 Slow & .781 & .775 & .814 & .856 & .734 & .691 & .762 & .769 \\
    \quad student of Qwen3.8 Fast$\cdot$Text & .749 & .739 & .744 & .780 & .679 & .723 & .750 & .679 \\
    \quad student of Qwen3.8 Fast$\cdot$Jev & .486 & .523 & .510 & .518 & .480 & .524 & .493 & .496 \\
    Qwen3.8 Fast$\cdot$Jev, distilled from its Slow & .783 & .808 & .772 & .783 & .729 & .729 & .633 & .729 \\
    \quad distilled from V4.1 Slow & .772 & .769 & .738 & .852 & .722 & .662 & .646 & .776 \\
    \quad trained on its Fast$\cdot$Text & .771 & .771 & .740 & .833 & .722 & .726 & .699 & .769 \\
    \midrule
    Qwen3.8 Fast$\cdot$Jev & .633 & .611 & .570 & .686 & .562 & .499 & .479 & .574 \\
    Qwen3.8 Fast$\cdot$Text & .736 & .740 & .600 & .762 & -- & -- & -- & -- \\
    Qwen3.8 Slow (teacher) & .864 & .444 & .103 & .864 & .842 & .333 & .104 & .842 \\
    \bottomrule
  \end{tabular}
  \caption{One-token deciders trained offline on another agent's decisions, tested on the 22 tasks whose goals were held out of training. Teachers: Slow (thinks at length), Fast$\cdot$Text (states a one- or two-sentence reason), Fast$\cdot$Jev (one token, no reason). Token clocks use each model's own H20 deployment profile.}
  \label{tab:s_distill}
\end{table*}

\paragraph{Design.}
We split tasks by goal, using the clusters of the paper's bootstrap; the 22 test tasks fall into 8 goal clusters, so bootstrap intervals over them are approximate.
The test set holds the goal clusters of the eight visual-track tasks: 22 tasks, the eight plus Observation Mismatch and Random Disturbance cases 1--7, which rerun the same goals.
The other 20 clusters (38 tasks) are for training, with two clusters held out for validation.
The teacher is Qwen3.8's Slow agent on the 37 training tasks of the 59-task extension (seeds 1--2, all three clocks).
We rebuilt the input of every decision by replaying each logged episode with its logged responses and rendering the Fast$\cdot$Jev prompt at each decision.
We dropped decisions after a replay diverged from the original episode (physical randomness, 20 of 222 episodes), invalid teacher answers, and actions outside the Fast$\cdot$Jev options, which leaves 1{,}732 decisions (1{,}614 for training).
Students learn to rank the teacher's option first: Qwen3-VL-8B and Qwen3.8, each with LoRA (rank 16 on the language layers, two epochs, the second used as archived).
On the validation decisions they agree with the teacher 62\% and 75\% of the time, against 48\% and 64\% before training.
A second teacher, V4.1's Slow agent (1{,}493 decisions), gives descriptive variants.

\paragraph{Results.}
Table~\ref{tab:s_distill} shows the students on the held-out tasks; their decision quality and efficiency are in Table~\ref{tab:s_factors}.
The largest loss of any student between its paused and timed runs is 0.096 (Qwen3.8 distilled from its Slow agent, 14 other tasks, $k=4$), against 0.761 for the Slow teacher (eight tasks, $k=4$); these are the main paper's ``at most 0.10'' and ``up to 0.76''.
On the eight visual tasks the 8B student raises its paused 300\,s score from 0.452 to 0.808 (7/0, $p=0.016$), 0.056 below its teacher, and loses almost nothing to time: 0.787, 0.773, and 0.781 at 60\,s when paused, at $k=1$, and at $k=4$.
Qwen3.8 distilled into itself scores 0.808 and 0.772 at 60\,s at $k=1$ and $k=4$, above both its Slow agent (0.444, 0.103) and its Fast$\cdot$Jev (0.611, 0.570).
Its paused 300\,s score rose by 0.097, just short of the archived 0.10, so that criterion failed; the other six held.
On the 14 other test tasks, averaged over seeds 1--3 (the table shows seed 1), the 8B student leads its base model by 0.353 at 300\,s when paused (CI [0.177, 0.528]) and Qwen3.8's Fast$\cdot$Jev by 0.155 (CI [0.045, 0.280]), and the self-distilled Qwen3.8 leads its Fast$\cdot$Jev by 0.142 (CI [0.010, 0.283]).
With V4.1 as teacher, the 8B and Qwen3.8 students reach 0.856 and 0.852 at 300\,s on the eight visual tasks, against 0.878 for V4.1's own Slow agent, and score 0.74--0.81 at 60\,s on the timed clocks.
These students saw no test goal, but they come from the same benchmark, prompt format, and tagged scenes; how far such distillation transfers is open.

\paragraph{Which teacher.}
To test whether the gain comes from thinking, we archived a control with the same pipeline but Qwen3.8's Fast$\cdot$Text as teacher, which states a one- or two-sentence reason before its action instead of thinking (median 67 output tokens per decision, against 1{,}379 for Slow; criteria K1--K3 in Table~\ref{tab:s_archive}).
Its 222 teacher episodes use the same tasks, seeds, and clocks; 3{,}723 decisions remain valid and were subsampled to the same 1{,}614 for training and 118 for validation.
Its students do as well as Slow's.
Pooled over the 22 held-out tasks at 300\,s when paused, Slow's 8B student leads Fast$\cdot$Text's by 0.049 (CI [$-$0.064, 0.162]; better on 6 tasks, worse on 6), which meets the archived $+$0.03 (K1), but Slow's Qwen3.8 student trails by 0.044 (CI [$-$0.147, 0.061]), so K2 and K3 failed.
On the timed clocks the students of the two teachers differ by at most 0.03 at 60\,s when pooled, and both far exceed the thinking agent itself.
A third teacher, Qwen3.8's own Fast$\cdot$Jev, which gives no reason, was run as a descriptive control: its 8B student scores 0.518 at 300\,s on the eight visual tasks, and Slow's leads it by 0.261 pooled (CI [0.141, 0.385]).
Its replays diverge from the logged episodes most often (109 of 222 episodes, against 68 for Fast$\cdot$Text and 20 for Slow), so more of its training decisions come from early in an episode, which may contribute.
Because teachers also differ in the states their episodes visit, we separated labels from states in two further archived controls.

\paragraph{Labels on fixed states.}
First, an oracle that knows the reference plan relabeled the training states of the Slow teacher and of the Fast$\cdot$Jev teacher (criteria C1--C2).
On Slow's states its labels teach as well as Slow's own (pooled over the 22 tasks at 300\,s when paused, $+$0.039, CI [$-$0.040, 0.100]; C2 held); on Fast$\cdot$Jev's states they teach no better than Fast$\cdot$Jev's labels ($+$0.008, CI [$-$0.200, 0.218]), against the archived $+$0.10 (C1 failed), so whether the states matter is unclear.
Second, we relabeled Slow's states with six teachers and trained two LoRA seeds each (criteria R1--R3).
Pooled over the 22 tasks at 300\,s when paused, the 8B students score 0.765 with Slow's labels, 0.771 with the oracle's, 0.721 with Fast$\cdot$Text's one- or two-sentence reasons, 0.644 with the same model's answers without a reason, 0.543 with one-token decisions, and 0.156 with random labels, against 0.396 for the base model.
Slow's and Fast$\cdot$Text's labels differ by 0.044 (within the archived 0.05; R1 held), Fast$\cdot$Text's lead one-token labels by 0.178 (R2 held), and random labels lose 0.240 (R3 held); dropping the reason costs 0.077 (CI [0.024, 0.139]).
Label quality tracks this order.
\begin{figure}[t]
  \centering
  \includegraphics[width=\linewidth]{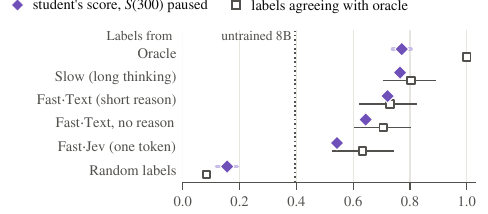}
  \caption{What labels teach a one-token decider. One set of training states is labeled by six sources, and an 8B student is trained on each. Diamonds: the student's paused $S(300)$ on 22 held-out tasks (mean of two LoRA seeds, which the light bar joins). Squares: share of labels that agree with the oracle's next step (bars: 95\% CIs). Dotted: the same 8B model without training.}
  \label{fig:s_labels}
\end{figure}

Fig.~\ref{fig:s_labels} summarizes the six label sources.
On the training states, the share of labels that match the oracle's next step, a strict measure that counts equally valid orders as disagreement, is 0.804 for Slow (CI [0.704, 0.892]), 0.730 for Fast$\cdot$Text with its reason (CI [0.622, 0.824]), 0.706 without it (CI [0.603, 0.805]), 0.633 for one-token decisions (CI [0.527, 0.742]), and 0.084 for random labels, at chance (0.087).
On the 1{,}471 states where all six label sets are valid, Slow's labels match the oracle more often than Fast$\cdot$Text's ($+$0.074, CI [0.040, 0.101]), and answers without a reason more often than one-token labels ($+$0.069, CI [0.036, 0.101]), but answers with and without a reason match it about equally often ($+$0.022, CI [$-$0.010, 0.057]), so label agreement does not explain why dropping the reason costs 0.077.
Slow's and the oracle's labels agree on about 80\% of states yet teach equally well, consistent with the strict measure counting valid alternatives as disagreement.
These counts exclude states where Fast$\cdot$Text gave no valid option (79 with a reason, 60 without) and 51 states without an oracle label.
On the timed clocks the seed-0 students rank the same way (60\,s at $k=1$: 0.718, 0.712, 0.712, 0.633, and 0.481 for Slow, Fast$\cdot$Text, oracle, no-reason, and one-token labels).
An earlier archived control, trained on the no-reason teacher's own episodes, agrees: Fast$\cdot$Text's student leads it by 0.055, and it leads Fast$\cdot$Jev's by 0.157 (N1--N2 held).

\paragraph{Smaller students and events.}
With Qwen3.8's Slow as teacher, Qwen3-VL-4B and 2B students gain 0.170 (6/0, $p=0.031$) and 0.222 (6/2, $p=0.055$) over their base models on the eight visual tasks when paused, and the 4B student scores 0.732 at 60\,s at $k=1$, above Qwen3.8's Fast$\cdot$Jev (0.611; S1--S2 held); the 2B student scores 0.529.
In the event test of Sec.~\ref{sec:s_events}, the 8B student's score barely depends on the clock, but it meets a deadline only by finishing a short task early (4 of 28 at every clock), never by heeding the warning, consistent with the decisions it learned from, which held no warnings; we did not test training on warnings.

\section{A slower robot}
\label{sec:s_robot}

If skills take $m$ times longer, Eq.~2 of the main paper becomes $m$ times the warp for speed $k/m$, so a slower robot moves an agent left along the compute axis.
With the arm slowed about 4.4-fold (archived $m=4.36$), Qwen3.8's Slow trails Fast$\cdot$Jev at $60m$\,s by 0.058 instead of 0.158 at normal speed ($k=1$); the archived replay prediction was 0.019, an error of 0.039.
Think--act ratios of 3--16 in a real-arm preview~\cite{aa2026robotics}, where the arm moved for 6--23\% of the attempt, lie inside our sweep: replaying the paused state-track runs, Qwen3.8's Slow has $\rho=3.1$ at $k=1$ and 12.5 at $k=4$, and V4.1's 1.4 and 5.7 (means over tasks; shares of time spent moving depend on how episodes are pooled, so we report $\rho$).

\section{Archived predictions and their outcomes}
\label{sec:s_archive}

\begin{table*}[t]
  \centering
  \footnotesize
  \setlength{\tabcolsep}{4pt}\renewcommand{\arraystretch}{0.97}
  \begin{tabular}{@{}p{0.27\linewidth}p{0.15\linewidth}cp{0.47\linewidth}@{}}
    \toprule
    Experiment & Predictions & Held & Not held \\
    \midrule
    Visual track, pilot & V1--V2 & 2/2 & -- \\
    Visual track, both models & VP1--VP5 & 8/10 & VP2, VP3 for V4.1 (smaller loss from slower compute; no gain from its own slow branch) \\
    Paused seeds, option menus, random agent & A1--A4, F1--F4 & 7/8 & F4: random agent at most 0.15 at 300\,s (it scores 0.620) \\
    Cross pairs & C1--C3 & 2/3 & C3: 8B with Qwen3.8 plans gains 0.066, not $\ge$0.08 \\
    Oracle slow branch & O1--O5 & 2/5 & O3 (no advice gain at 60\,s), O4 for advice, O5 for Qwen3.8 \\
    Physical failures removed & I1--I5 & 3/5 & I1 (score levels), I5 (Slow's 60\,s deficit grew to 0.224) \\
    Deadlines, second set & E1--E5 & 3/5 & E3 for V4.1 (0.167 > 0.15), E5 for V4.1 (Slow responds 1.8\,s later, not 3\,s) \\
    Generic deadlines & D1--D5 & 3/5 & D1 (three agents meet 0.31--0.32 of deadlines without the event, above 0.30), D3 (neither Qwen3.8 agent responds) \\
    Visible changes, pilot and full & P1--P2, E1--E5 & 3/7 & E2--E5 (message no better than sight; no time cost; advice and misplacement slightly outside) \\
    Closed models, state track & R1--R3 & 0/3 & R1 (Luna replayed within 0.04, not 0.03), R2 (no gain for Jev-1.14), R3 (gain for Luna's decision mode) \\
    Closed models, visual track & VO1--VO3 & 2/3 & VO2: Jev-1.14 gains 0.013 from plans, not $\ge$0.05 \\
    Long tasks and pilot & L1--L5, Long2 & 3/6 & L1, L3 (agents skip appended placements), Long2 (skips remain) \\
    Ladder and rearrangement pilots & T1--T2, R1--R2 & 3/4 & T1: Slow's lead at the hard level below 0.10 \\
    Real-Time Reasoning Gym & G1--G4 & 1/4 & G2 (no design beats thinking every move at $k=16$), G3 (on hard Freeway at $k=16$ every agent scores 0, so plans cannot raise Jev-1.14), G4 \\
    Third GPU & P0, H1--H4 & 5/6 & H4: uniform scaling errs on one-token agents, not on Fast$\cdot$Text \\
    Visual track on 59 tasks, pilot & V1--V2 & 1/2 & V2: the image raises V4.1's Slow by 0.159, not $\ge$0.20 \\
    Thinking budgets & P1--P5 & 3/5 & P4 (a small budget does not hurt when paused), P5 (forcing alone does not help) \\
    Frontier closed models & C1--C4 & 3/4 & C3: Opus's 60\,s score drops by 0.144 when timed, not $\ge$0.15 \\
    Gated thinking & W1--W6 & 3/6 & W1 for V4.1 (0.085 < 0.093), W3 for Qwen3.8 (trails Fast$\cdot$Jev at 60\,s), W6 for V4.1 \\
    Visual track on 59 tasks, timed & T1--T4 & 4/4 & -- \\
    Calibrated oracle, more seeds and V4.1 & Q1--Q5 & 5/5 & -- \\
    Thinking advice branch & D1--D4 & 1/4 & D1 for Qwen3.8 (0.023), D2 (the gain at $k=1$ exceeds the paused gain), D3 for V4.1 ($+$0.039 at $k=4$) \\
    Budgets matched to skill duration & P1--P4 & 4/4 & -- \\
    Third GPU, thinking and dual agents & B1, B2, B5 & 3/3 & -- \\
    Distilling thinking & G1--G4, H1--H3 & 6/7 & H1: Qwen3.8 distilled into itself scores 0.783 at 300\,s when paused, not $\ge$0.786 \\
    Teacher without thinking & K1--K3 & 1/3 & K2, K3: Qwen3.8's student of Fast$\cdot$Text scores 0.044 above its student of Slow \\
    Second new GPU (RTX PRO 5000) & P0, H1a, H1b, H2--H4, D1 & 7/7 & -- \\
    Visual track on 59 tasks, third model & G1--G3 & 3/3 & -- \\
    Teacher without a reason & N1--N2 & 2/2 & -- \\
    Open decision model (JEV-27B) & Q1--Q3 & 2/3 & Q2: its 60\,s score drops by 0.078 at $k=4$, not $\le$0.05 \\
    Smaller students (4B, 2B) & S1--S2 & 2/2 & -- \\
    Plan-first and think-ahead & P1--P3 & 1/3 & P2 (plan-first trails Fast$\cdot$Text at $k=1$ on 3 and 0 of 8 tasks, not $\ge$6; V4.1's leads by 0.099), P3 for V4.1 (think-ahead ties Fast$\cdot$Text at $k=1$) \\
    Oracle labels & C1--C2 & 1/2 & C1: oracle labels on the one-token teacher's states add 0.008, not $\ge$0.10 \\
    Labels on identical states & R1--R3 & 3/3 & -- \\
    Visual track, 26 position-only tasks & V1--V4 & 4/4 & -- \\
    Added agents on 59 tasks & X1--X3, two models & 6/6 & -- \\
    Plan-first and think-ahead, 26 tasks, three models & F1--F5 & 5/7 & F2a (V4.1's plan-first ties Fast$\cdot$Text at $k=1$, $-$0.011, instead of leading), F4a (the warp over-predicts V4.1's plan-first by 0.066 at $k=1$) \\
    Events on the visual track & L1--L5 & 1/5 & L1 (all four net residuals of Slow under deadlines positive, $+$0.07 to $+$0.11, none significant after correction), L2 (Dual$\cdot$Plan's negative for both models at $k=1$), L3 (Fast$\cdot$Text outside $\pm$0.05), L5 (deadlines cost plan-first less than Slow when paused) \\
    Forced answers at the token cap & A1--A3, B1--B2 & 5/5 & -- \\
    Physical failures removed, visual track, three models & I1--I5 & 15/15 & -- \\
    Goal-only instructions, two models & G1--G4 & 1/8 & G1--G3 for both models, G4 for Qwen3.8 (Sec.~\ref{sec:s_goal}) \\
    \midrule
    Total & & 139/198 & \\
    \bottomrule
  \end{tabular}
  \caption{Every prediction with a pass criterion that we archived, with a hash, before running the corresponding experiment. Numeric predictions without a criterion are evaluated by their error: compute sweeps in the main paper, robot speed in Sec.~\ref{sec:s_robot}.}
  \label{tab:s_archive}
\end{table*}

Table~\ref{tab:s_archive} lists the outcome of every archived prediction with a pass criterion; 139 of 198 held.
Each archive file records when it was written and is identified by its SHA-256 hash, and each evaluation file names the hash of the archive it tests; both will be released with the logs.
For example, the criteria of Sec.~\ref{sec:s_goal} were archived before the first episode, under the hash prefix a9eae897.
Claims in the main paper that rest on these predictions are confirmatory, and the rest are exploratory.
Most predictions are thresholds on point estimates, judged as archived; where an archive specified tests with Holm correction within a criterion (the 26-task test, the events test, and the plan-first and forcing tests), we applied it, and elsewhere we report $p$-values and intervals without correction for multiple comparisons.
Two outcomes involved a judgment after seeing the data, which we note: the visible-change pilot's misplacement criterion did not name an agent, and it holds when pooled (1 of 14) but not for Slow alone (1 of 7); and the second deadline set had one goal cluster fewer than archived.

\section{Execution ceiling, decision quality, and decision efficiency}
\label{sec:s_factors}

\begin{table*}[t]
  \centering
  \scriptsize
  \setlength{\tabcolsep}{4.2pt}
  \begin{tabular}{@{}lccccccccc@{\hspace{10pt}}cccccc@{}}
    \toprule
    & \multicolumn{9}{c}{26 confirmatory tasks, seed 3 ($C=0.772$)} & \multicolumn{6}{c}{Eight tasks, seeds 2--4 ($C=0.853$)} \\
    \cmidrule(lr){2-10}\cmidrule(l){11-16}
    & \multicolumn{3}{c}{Qwen3.8} & \multicolumn{3}{c}{DeepSeek-V4.1} & \multicolumn{3}{c}{Gemma-4 31B} & \multicolumn{3}{c}{Qwen3.8} & \multicolumn{3}{c}{DeepSeek-V4.1} \\
    \cmidrule(lr){2-4}\cmidrule(lr){5-7}\cmidrule(lr){8-10}\cmidrule(lr){11-13}\cmidrule(l){14-16}
    Agent & $Q$ & $E_1$ & $E_4$ & $Q$ & $E_1$ & $E_4$ & $Q$ & $E_1$ & $E_4$ & $Q$ & $E_1$ & $E_4$ & $Q$ & $E_1$ & $E_4$ \\
    \midrule
    Fast$\cdot$Jev & 0.58 & 1.07 & 0.96 & 0.60 & 1.04 & 0.98 & 0.85 & 1.00 & 0.93 & 0.74 & 0.96 & 0.90 & 0.76 & 0.98 & 0.95 \\
    Fast$\cdot$Text & 0.80 & 1.00 & 0.77 & 0.89 & 0.93 & 0.74 & 0.94 & 0.92 & 0.61 & 0.86 & 1.01 & 0.82 & 0.92 & 0.96 & 0.86 \\
    Slow & 0.91 & 0.39 & 0.07 & 0.93 & 0.64 & 0.29 & 1.04 & 0.45 & 0.14 & 1.01 & 0.51 & 0.12 & 1.03 & 0.70 & 0.34 \\
    Think-ahead & 0.93 & 0.51 & 0.08 & 0.97 & 0.77 & 0.38 & 1.02 & 0.53 & 0.13 & 1.02 & 0.60 & 0.13 & 1.03 & 0.86 & 0.40 \\
    Plan-first & 0.99 & 0.68 & 0.00 & 0.96 & 0.84 & 0.48 & 0.94 & 0.78 & 0.06 & 1.01 & 0.78 & 0.03 & 1.03 & 0.97 & 0.68 \\
    Dual$\cdot$Plan & -- & -- & -- & -- & -- & -- & -- & -- & -- & 1.03 & 0.80 & 0.66 & 1.02 & 0.78 & 0.69 \\
    Dual$\cdot$Advice & -- & -- & -- & -- & -- & -- & -- & -- & -- & 0.81 & 0.91 & 0.95 & 0.77 & 0.83 & 0.87 \\
    \midrule
    Student: Qwen3-VL-8B & -- & -- & -- & -- & -- & -- & -- & -- & -- & 0.92 & 0.98 & 0.99 & 0.92 & 0.99 & 1.04 \\
    Student: Qwen3.8 & -- & -- & -- & -- & -- & -- & -- & -- & -- & 0.92 & 1.03 & 0.99 & 0.91 & 1.00 & 0.96 \\
    \bottomrule
  \end{tabular}
  \caption{Decision quality $Q=S_\mathrm{paused}(60)/C$ and decision efficiency $E_k=S(60;k)/S_\mathrm{paused}(60)$ at $k=1$ and 4 for the agents of Table~1 of the main paper; $C$ is the reference plan's $S(60)$ on the same tasks. The product $C\,Q\,E_k$ is the timed score. Efficiencies above 1 are sampling noise between runs.}
  \label{tab:s_factors}
\end{table*}

\begin{figure}[t]
  \centering
  \includegraphics[width=\linewidth]{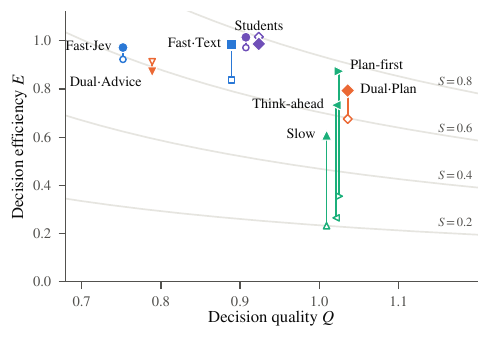}
  \caption{Decision quality and decision efficiency within 60\,s for the nine agents of Table~1 of the main paper (eight tasks, means over the two models): filled markers at $k=1$, lines drop to $k=4$, and gray curves are equal real-time scores; markers near $Q\approx1$ are offset sideways.}
  \label{fig:s_qe}
\end{figure}

The main paper writes a time-budget score as the paused score times decision efficiency, $S(B;k)=S_\mathrm{paused}(B)\,E_k(B)$, where $E_k$ is the share of the paused score kept at speed $k$, and splits the paused score into the execution ceiling $C$ (the reference plan's score) times decision quality $Q$ (the paused score relative to the ceiling), so that $S=C\,Q\,E_k$.
Figure~3(c) of the main paper draws the first product as an area: an agent wins when its rectangle is larger, and thinking pays when the width it adds outweighs the height it loses (Eq.~5 of the main paper), as for GPT-6 Luna alone among the models shown.
Figure~\ref{fig:s_qe} places the nine agents of Table~1 of the main paper in the same plane, with decision quality in place of the paused score: thinking ahead and planning first move Slow up, a slow branch beside a fast one moves it further up at some cost in quality, and only the students sit at the upper right.
Table~\ref{tab:s_factors} gives $Q$ and $E_k$ at 60\,s for every agent on the visual track.
Agents that think reach the reference plan's quality (0.91--1.04 for Slow), against 0.80--0.94 for Fast$\cdot$Text and 0.58--0.85 for Fast$\cdot$Jev, but keep 0.39--0.70 of it at $k=1$ and 0.07--0.34 at $k=4$.
Thinking ahead and planning first raise efficiency at $k=1$ without reaching Fast$\cdot$Text's, and the distilled students combine a quality of 0.91--0.92 with an efficiency of 0.96--1.04.
Within 300\,s Slow's efficiency at $k=1$ is 0.87--0.96 on the 26 tasks and 0.93--0.99 on the eight.

\paragraph{Predicting efficiency.}
Eq.~4 of the main paper with one think--act ratio per paused episode predicts the efficiency of the three single agents with a mean absolute error of 0.035 over 30 values (five model--task sets, two speeds; largest error 0.121); replaying the paused runs call by call with Eq.~2 gives 0.035 (largest 0.097).
The closed form $\min(1,\,B/(T_\mathrm{act}+k\,T_\mathrm{think}))$ of Sec.~4, applied to each paused episode with $T_\mathrm{act}$ the time of its last completed subgoal and $T_\mathrm{think}$ the charge of its calls up to then, gives 0.050 (largest 0.139): it replaces the paused curve by a straight line and over-predicts Slow in all ten cases, by 0.03--0.13.
The share of time spent acting, $1/(1+k\rho)$, is only a lower bound (0.197, largest 0.388).
At $k=1$, Slow's quality is 1.05--1.14 times Fast$\cdot$Text's on the 26 tasks and 1.12--1.17 times on the eight, while Fast$\cdot$Text's measured efficiency is 1.46--2.55 and 1.37--1.96 times Slow's; at $k=4$ the efficiency ratio is 2.49--11.2 over both task sets.
With measured efficiencies the criterion of Eq.~5 holds by construction; with efficiencies predicted from the paused runs, by Eq.~4 or by replaying call by call, it gives the measured sign of Slow minus Fast$\cdot$Text in all ten cases (five model--task sets at two speeds).
A short reason is where most of the quality comes from: per 100 output tokens it raises the paused 60\,s score by 0.06--0.29 over a one-token decision, and the long thought that follows raises it by 0.004--0.013, 10--75 times less.

\paragraph{The execution layer.}
Without retries, the reference plan issues 188 skill calls on the 26 tasks, not counting 3 that fail only because an earlier call failed, and 80\% of them succeed: 56 of 78 picks, 51 of 57 placements in a region, 32 of 36 pours, 6 of 10 openings (4 failures are the microwave door, which the executor does not model), 3 of 4 placements on an object, and 3 of 3 stove switches.
The failures concentrate on four kinds of objects: calls that involve the white bowl, the frying pan, the microwave door, or the stove's cook region succeed 17 of 45 times (38\%), and all other calls 134 of 143 times (94\%).
Thirteen of the 26 tasks need one of these objects, and the reference plan completes none of them; it completes 11 tasks in full, on which $C=0.95$, and scores 0.64 on the other 15.
The agents meet the same executor.
Of their skill calls that also occur in the task's reference plan, 72\%, 75\%, and 72\% succeed for Fast$\cdot$Jev, Fast$\cdot$Text, and Slow (paused runs, pooled over the three models).
What differs is how many calls the task did not need: 36\%, 26\%, and 16\% of their calls, which succeed less often (38--49\%) and make up 50\%, 43\%, and 30\% of their failed calls; these are decision errors that surface as failed skills.
Under the clock, failed skills take little of Slow's budget: at $k=1$ it starts 2.9--4.0 skills per episode within 60\,s, 12--16\% of them fail, and the decision cycles that end in a failure take 11--19\% of the 60\,s.

\begin{table*}[t]
  \centering
  \footnotesize
  \setlength{\tabcolsep}{4pt}
  \begin{tabular}{@{}llccccccccc@{}}
    \toprule
    & & & \multicolumn{2}{c}{Paused $S(60)$} & \multicolumn{2}{c}{Slow minus Fast$\cdot$Text} & \multicolumn{2}{c}{Slow} & \\
    \cmidrule(lr){4-5}\cmidrule(lr){6-7}\cmidrule(lr){8-9}
    Model & Tasks & $C$ & Slow & Text & $k=1$ & $k=4$ & $Q$ & $E_1$ & $k^*$ \\
    \midrule
    Qwen3.8 & feasible (11) & 0.95 & .906 & .819 & $-$.538 [$-$.635, $-$.481] & $-$.608 [$-$.688, $-$.503] & 0.95 & 0.39 & 0.21 \\
     & other (15) & 0.64 & .559 & .472 & $-$.197 [$-$.273, $-$.150] & $-$.300 [$-$.389, $-$.219] & 0.87 & 0.40 & 0.16 \\
    V4.1 & feasible (11) & 0.95 & .906 & .834 & $-$.203 [$-$.459, $-$.065] & $-$.425 [$-$.580, $-$.255] & 0.95 & 0.72 & 0.55 \\
     & other (15) & 0.64 & .580 & .576 & $-$.159 [$-$.319, $-$.039] & $-$.205 [$-$.311, $-$.139] & 0.91 & 0.55 & 0.19 \\
    Gemma-4 & feasible (11) & 0.95 & .967 & .897 & $-$.369 [$-$.416, $-$.345] & $-$.494 [$-$.559, $-$.366] & 1.02 & 0.53 & 0.27 \\
     & other (15) & 0.64 & .679 & .594 & $-$.253 [$-$.385, $-$.140] & $-$.208 [$-$.270, $-$.170] & 1.06 & 0.37 & 0.07 \\
    \bottomrule
  \end{tabular}
  \caption{The 26 confirmatory tasks split by whether the reference plan completes every subgoal (\emph{feasible}) or not. $C$: reference plan's $S(60)$; differences are paired by task with 95\% cluster-bootstrap CIs; $Q$ and $E_1$: Slow's decision quality and its efficiency at $k=1$; $k^*$: break-even speed against Fast$\cdot$Text within 60\,s by replay (point estimates). Computed after the fact. Gemma-4: Gemma-4 31B.}
  \label{tab:s_strata}
\end{table*}

\paragraph{Does the reversal depend on the executor?}
Table~\ref{tab:s_strata} splits the 26 tasks by whether the reference plan completes them.
The ceiling moves from 0.64 to 0.95, while Slow's quality (0.87--1.06 against 0.95--1.02) and its efficiency at $k=1$ (0.37--0.55 against 0.39--0.72) change little.
Slow trails Fast$\cdot$Text at both speeds in both groups, with every CI excluding 0, and by more on the feasible tasks at $k=1$ (0.20--0.54 against 0.16--0.25), where scores are not compressed toward a low ceiling.
The break-even speed is 0.21--0.55 on the feasible tasks, that is, 1.8--4.8 times faster compute, against 0.07--0.19 (5--14 times faster) on the others; the two groups differ in more than executor failures, and with 11 and 15 tasks these are rough point estimates.
On the state track we forced every physically failed skill to succeed (archived; ``Physical failures removed'' in Table~\ref{tab:s_archive}): the reference plan then scores 0.963 and completes 46 of 60 tasks, Qwen3.8's Fast$\cdot$Jev rises from 0.700 to 0.850 at 60\,s and its Slow from 0.542 to 0.626, and Slow's deficit widens from 0.158 to 0.224 (CI of the change [$-$0.130, $-$0.014]), more than the 0.15 we had archived.

\begin{table}[t]
  \centering
  \footnotesize
  \setlength{\tabcolsep}{4pt}
  \begin{tabular}{@{}llcccccc@{}}
    \toprule
    & & \multicolumn{3}{c}{$S(60)$} & & & \\
    \cmidrule(lr){3-5}
    Agent & Executor & Paused & $k=1$ & $k=4$ & $Q$ & $E_1$ & $E_4$ \\
    \midrule
    \multicolumn{8}{@{}l}{\emph{Qwen3.8}} \\
    Slow & original & .706 & .277 & .049 & 0.91 & 0.39 & 0.07 \\
     & forced & .884 & .340 & .062 & 0.93 & 0.39 & 0.07 \\
    Fast$\cdot$Text & original & .618 & .618 & .479 & 0.80 & 1.00 & 0.77 \\
     & forced & .737 & .728 & .665 & 0.78 & 0.99 & 0.90 \\
    Fast$\cdot$Jev & original & .450 & .483 & .432 & 0.58 & 1.07 & 0.96 \\
     & forced & .493 & .489 & .495 & 0.52 & 0.99 & 1.00 \\
    \midrule
    \multicolumn{8}{@{}l}{\emph{DeepSeek-V4.1}} \\
    Slow & original & .718 & .458 & .209 & 0.93 & 0.64 & 0.29 \\
     & forced & .846 & .539 & .199 & 0.89 & 0.64 & 0.23 \\
    Fast$\cdot$Text & original & .685 & .636 & .507 & 0.89 & 0.93 & 0.74 \\
     & forced & .769 & .702 & .667 & 0.81 & 0.91 & 0.87 \\
    Fast$\cdot$Jev & original & .467 & .484 & .457 & 0.60 & 1.04 & 0.98 \\
     & forced & .468 & .485 & .478 & 0.49 & 1.03 & 1.02 \\
    \midrule
    \multicolumn{8}{@{}l}{\emph{Gemma-4 31B}} \\
    Slow & original & .801 & .360 & .115 & 1.04 & 0.45 & 0.14 \\
     & forced & .919 & .380 & .097 & 0.97 & 0.41 & 0.11 \\
    Fast$\cdot$Text & original & .722 & .662 & .443 & 0.94 & 0.92 & 0.61 \\
     & forced & .841 & .790 & .496 & 0.89 & 0.94 & 0.59 \\
    Fast$\cdot$Jev & original & .656 & .658 & .609 & 0.85 & 1.00 & 0.93 \\
     & forced & .651 & .625 & .613 & 0.69 & 0.96 & 0.94 \\
    \bottomrule
  \end{tabular}
  \caption{The 26 confirmatory tasks (seed 3) with the original executor and with every physically failed skill forced to succeed (archived). The execution ceiling $C$ is 0.772 and 0.946. $Q$, $E_1$, and $E_4$: decision quality and efficiency at $k=1$ and 4, as in Table~\ref{tab:s_factors}.}
  \label{tab:s_idl}
\end{table}

\paragraph{Forcing skills to succeed on the visual track.}
We then tested the executor directly on the 26 confirmatory tasks (seed 3; Slow, Fast$\cdot$Text, and Fast$\cdot$Jev; paused, $k=1$, and $k=4$), with five criteria per model archived before any episode and thresholds set by a power check on the original runs.
The real skill runs first, and only a physical failure is completed by force: the object is attached to the gripper, moved into its target, or poured, or the joint is set, and the skill takes at least its median duration.
Failed preconditions are returned unchanged, and the microwave door, which the benchmark does not model, still fails.
With this executor the reference plan scores 0.946 at 60\,s instead of 0.772 and completes 21 of the 26 tasks instead of 11.
Table~\ref{tab:s_idl} gives the results (234 episodes per model; one of V4.1's failed the real-time check and was re-run); all five criteria held for each of the three models.
At $k=1$ Slow trails Fast$\cdot$Text by 0.388, 0.163, and 0.411 for Qwen3.8, V4.1, and Gemma-4 31B (CIs [$-$0.514, $-$0.274], [$-$0.338, $-$0.009], and [$-$0.459, $-$0.366]; 0.341, 0.178, and 0.302 with the original executor), and at $k=4$ by 0.602, 0.469, and 0.400 (CIs [$-$0.756, $-$0.450], [$-$0.541, $-$0.401], and [$-$0.507, $-$0.307]; 0.430, 0.298, and 0.329).
When paused it leads Fast$\cdot$Jev by 0.391, 0.378, and 0.268 (CIs [0.268, 0.515], [0.204, 0.520], and [0.167, 0.370]), and Fast$\cdot$Text leads Fast$\cdot$Jev by 0.244, 0.301, and 0.190.
The warp, archived after each model's paused runs and before its timed ones, predicts the six timed scores with a mean absolute error of 0.022, 0.033, and 0.014 (largest 0.050, 0.063, and 0.038), and the break-even speed by replay is 0.16, 0.27, and 0.11 (CIs [0.03, 0.32], [0.03, 0.46], and [0.03, 0.35]), against 0.19, 0.30, and 0.12, so a reliable executor does not bring the break-even closer.

The executor moves the ceiling far more than the decisions of the two agents we compare.
The ceiling rises by 0.174 (CI [0.066, 0.295]).
Decision quality changes by $+$0.02, $-$0.04, and $-$0.07 for Slow and by $-$0.02, $-$0.07, and $-$0.05 for Fast$\cdot$Text, and efficiency at $k=1$ by at most 0.04 for both agents and all three models (all CIs include 0).
If both agents' scores scaled with the ceiling, Slow's deficit at $k=1$ would be 0.42, 0.22, and 0.37; we measure 0.39, 0.16, and 0.41.
Fast$\cdot$Jev gains almost nothing: its paused score changes by $+$0.042, $+$0.001, and $-$0.005, so its quality falls from 0.58, 0.60, and 0.85 to 0.52, 0.49, and 0.69 (CIs of the change [$-$0.18, 0.05], [$-$0.24, $-$0.01], and [$-$0.29, $-$0.05]).
Yet 17--47\% of its skill calls are completed by force, against 10--24\% of Slow's and 14--43\% of Fast$\cdot$Text's, consistent with the many calls it issues that the task does not need.
At $k=4$ Fast$\cdot$Text's efficiency rises for Qwen3.8 and V4.1, from 0.77 to 0.90 (CI of the change [0.01, 0.26]) and from 0.74 to 0.87 (CI [0.00, 0.27]), as its 60\,s score gains 0.186 and 0.160 while Slow's changes by 0.014 and $-$0.011; there Slow's deficit, 0.60 and 0.47, exceeds the 0.53 and 0.37 that scaling with the ceiling gives.
For Gemma-4 31B neither agent's efficiency rises at $k=4$ (Slow's falls by 0.04, CI [$-$0.08, $-$0.01]), and the deficit, 0.40, matches the scaled one.
With the higher ceiling, Slow's paused lead over Fast$\cdot$Text is 0.147, 0.077, and 0.078 (CIs [0.039, 0.259], [$-$0.039, 0.181], and [0.011, 0.163]), against 0.087, 0.033, and 0.079 with the original executor, none of which was significant.

\section{Additional benchmark details}
\label{sec:s_details}

This section collects details of the benchmark that the main paper only summarizes.

\paragraph{Task categories.}
The six categories have ten tasks each: static \emph{Ideal} tasks; \emph{Memory Execution} and \emph{Memory Exploration}, with objects hidden in closed drawers to be remembered or searched for; \emph{Observation Mismatching}, which starts part-way through the demonstration so the scene disagrees with the instruction; \emph{Random Disturbance}, which moves an object by 15\,cm after each new step begins, so disturbances follow progress, not time; and \emph{Mix}, which combines the last two.
Ten of the 60 tasks need a microwave door that the executor does not model.

\paragraph{Visual references.}
On the visual reasoning track a reference to an object must be unique by 32 pixels or 0.10\,m, and the first labeled frame stays in the prompt so that references can be resolved after objects move.
Nine static tasks admit such references for every object they manipulate; we drop one on which the reference plan completes 2 of 11 subgoals, which leaves the eight tasks.

\paragraph{Task lists.}
The eight tasks of the visual track are Ideal cases 1--7 and Memory Execution case 5, whose instructions list 3, 2, 6, 3, 4, 4, 4, and 5 steps.
The 26 confirmatory tasks are Ideal cases 1--7 and 9, Memory Execution case 5, Mix cases 4, 7, and 8, Observation Mismatching cases 2, 4--7, and 9, and Random Disturbance cases 1--7 and 9.
Ideal case 9, the ninth static task, which we drop (above), refers to every object by position and is therefore among the 26.

\paragraph{Evaluation under time in prior work.}
Table~\ref{tab:s_related} compares the settings of prior evaluations that charge time with ours.

\begin{table}[t]
  \centering
  \footnotesize
  \setlength{\tabcolsep}{2.4pt}
  \begin{tabular}{@{}llccc@{}}
    \toprule
    Work & Domain & Img. & Overlap & Any HW \\
    \midrule
    RoboCerebra~\cite{han2025robocerebra} & manipulation & \checkmark & -- & -- \\
    Realtime Gym~\cite{wen2025realtime} & text games & -- & \checkmark & \checkmark \\
    RealtimeBench$^*$~\cite{pan2026worldwontwait} & text games & -- & -- & -- \\
    OmniGameArena~\cite{lin2026omnigamearena} & games & \checkmark & -- & -- \\
    System1-Arena$^*$~\cite{chen2026system1arena} & games, vehicles, arm$^\dagger$ & -- & \checkmark & -- \\
    Reflex First~\cite{zheng2025reflex} & rescue & masks & \checkmark & -- \\
    RT-Safe$^*$~\cite{xu2026rtsafe} & navigation & \checkmark & -- & -- \\
    \textbf{Ours} & manipulation & \checkmark & \checkmark & \checkmark \\
    \bottomrule
  \end{tabular}
  \caption{Evaluation under time. \emph{Overlap}: reasoning runs while actions execute. \emph{Any HW}: given a compute profile, results do not depend on the machine used. Prior work uses paused, live, measured, or token-charged time; we add a continuous speed axis $k$. $^*$Contemporaneous. $^\dagger$Paused only.}
  \label{tab:s_related}
\end{table}

\paragraph{Validity.}
An episode counts only if the simulator keeps to its schedule: after the first 3\,s and outside frozen periods, the maximum lag is at most 0.25\,s and its 95th percentile at most 50\,ms.
Of the 54{,}255 episodes in our experiments, including the 288 of Sec.~\ref{sec:s_goal}, all of which passed, 168 attempts (0.31\%) failed this check and were re-run with the same configuration and seed.
One episode never passed and is excluded: Dual$\cdot$Advice with Qwen3-VL-8B as fast branch and V4.1 as slow branch on Mix case 5, seed 3.
Smoke tests, replays, and runs we discarded before analysis are not counted.

\paragraph{Prompt layout and coordinator.}
All agents share one prompt layout (static scene, append-only history, image, current state, mode instruction), so a fast and a slow branch of one model can reuse the same prefix cache, which halves the uncached input of a fast decision (1{,}808 to 874 tokens for Qwen3.8).
Advice from the slow branch of Dual$\cdot$Advice arrives at the start, after a failed skill, after a loop, and on new messages.
A shared coordinator blocks a call after three consecutive failures, lets the model override a block by insisting three times, and checks completion before accepting ``done''.

\paragraph{Clocks.}
With several calls in flight, each result is delivered $\tau_k(c)$ after the snapshot its call read, as if each branch had its own accelerator; when the branches share one GPU, the wall clock differs from the token clock by at most 0.031 at 60\,s on the three GPUs we tested (Sec.~\ref{sec:s_profiles}).
Across the 22 configurations of Fig.~4(a) of the main paper, the prediction from one paused seed matches the three-seed mean with MAE 0.015--0.022 on the token clock and 0.013--0.021 on the wall clock (Pearson $r\ge0.978$).

\paragraph{Slow branches and closed decision models.}
GPT-6 Luna's plans lift its decision mode by 0.133 and 0.316 on the two tracks, while Jev-1.14 gains nothing from a slow branch.
With every thought cut off at the token limit forced to answer, 1--27\% of Slow's timed calls on the 26 tasks being such thoughts, its timed 60\,s scores change by at most 0.03 (Sec.~\ref{sec:s_trunc}).

\section{Goal-only instructions}
\label{sec:s_goal}

\begin{table}[t]
  \centering
  \footnotesize
  \setlength{\tabcolsep}{3.2pt}
  \begin{tabular}{@{}llcccccc@{}}
    \toprule
    & & \multicolumn{3}{c}{Paused $S(60)$} & \multicolumn{3}{c}{$S(60)$ at $k=1$} \\
    \cmidrule(lr){3-5}\cmidrule(l){6-8}
    Model & Instruction & Jev & Text & Slow & Jev & Text & Slow \\
    \midrule
    Qwen3.8 & steps & .633 & .736 & .864 & .611 & .740 & .444 \\
            & goal & .614 & .726 & .779 & .506 & .716 & .300 \\
    V4.1 & steps & .650 & .781 & .878 & .636 & .750 & .617 \\
            & goal & .520 & .740 & .811 & .563 & .662 & .542 \\
    \bottomrule
  \end{tabular}

  \vspace{4pt}
  \begin{tabular}{@{}llccccc@{}}
    \toprule
    & & & & \multicolumn{3}{c}{Ordering errors} \\
    \cmidrule(l){5-7}
    Model & Instruction & $k^*$ & 95\% CI & Jev & Text & Slow \\
    \midrule
    Qwen3.8 & steps & 0.30 & [0.18, 0.46] & 7 & 3 & 0 \\
            & goal & 0.21 & [0.07, 0.42] & 51 & 11 & 0 \\
    V4.1 & steps & 0.55 & [0.27, 0.92] & 36 & 11 & 0 \\
            & goal & 0.32 & [0.15, 0.55] & 86 & 43 & 0 \\
    \bottomrule
  \end{tabular}
  \caption{The eight visual tasks with the steps listed (Table~1 of the main paper) and with only the goal state given (seeds 2--4); Jev and Text are Fast$\cdot$Jev and Fast$\cdot$Text. $k^*$: break-even speed of Slow against Fast$\cdot$Text within 60\,s, by replay, with intervals from 8{,}000 resamples of goal clusters, here one task each. Ordering errors: placements rejected because the drawer was closed, plus objects put down before their pour, summed over the 48 paused and $k=1$ episodes of each row.}
  \label{tab:s_goal}
\end{table}

Instructions on the visual track list the steps in order.
To test whether this is why thinking does not pay, we reran the eight tasks with instructions that state only the final state and leave the order to the agent.
The sentence ``Steps in order: 1) \ldots\ 2) \ldots'' becomes ``Goal (final state; decide the order of actions yourself): \ldots'', with one condition per scored subgoal (an object is in or on a place, the contents of one object have been poured into another, a drawer is open, the stove is on), generated by rule from each task's goals with the same position references and grouped by type, not ordered.
The scorer orders subgoals only within an object, so scoring, the completion check, the executor, and the execution ceiling (0.853) are unchanged.
The agent must now infer, for example, that a drawer is opened before an object is placed in it and that an object is poured before it is put back.
We ran Slow, Fast$\cdot$Text, and Fast$\cdot$Jev for Qwen3.8 and V4.1 on the paused clock and on the token clock at $k=1$ (288 episodes, all valid).
Four criteria per model were archived before any episode, with thresholds on point estimates: a power check on the existing runs showed that eight tasks, three of them tied at the ceiling, detect a uniform shift of 0.10 only 55--71\% of the time.

\paragraph{Thinking's gain does not grow.}
When paused, Slow's lead over Fast$\cdot$Text shrinks without the step list (Table~\ref{tab:s_goal}): from 0.128 and 0.097 to 0.053 and 0.071 at 60\,s for Qwen3.8 and V4.1, and from 0.102 and 0.093 to 0.020 and 0.015 at 300\,s.
The difference in differences at 300\,s is $-$0.081 (2 tasks up, 4 down; $p=0.34$) and $-$0.078 (1 up, 5 down; $p=0.19$), against the archived $\ge$0.05 (G1 failed for both models).
Fast$\cdot$Text does not lose from the missing steps at 300\,s ($+$0.047 and $+$0.044, against the archived $\le-$0.05; G2 failed), while Slow loses 0.034 and 0.035.
The replayed break-even speed against Fast$\cdot$Text therefore moves away from the reference speed, from 0.30 to 0.21 and from 0.55 to 0.32, and is lower in 76\% and 89\% of resamples (G3 failed).
At $k=1$ Slow trails Fast$\cdot$Text by 0.416 and 0.120, against 0.296 and 0.133 with the steps listed.
The replay predicts V4.1's timed scores with a mean absolute error of 0.037 (G4 held) and Qwen3.8's with 0.051, just above the archived 0.05 (G4 failed): it over-predicts Slow (0.354 against 0.300) and Fast$\cdot$Jev (0.572 against 0.506), where its errors with the steps listed were about 0.02.

\paragraph{Thinking avoids ordering errors.}
Slow makes no ordering error in 192 episodes under either instruction, while Fast$\cdot$Text makes 14 with the steps listed and 54 without, and Fast$\cdot$Jev 43 and 137.
The direct agents mostly recover by 300\,s, however, and Slow loses elsewhere: its drop is concentrated on Ideal/case7 (from 0.86 to 0.43 and 0.62 at 60\,s) and Ideal/case3 (from 1.00 to 0.80 and 0.70), and the difference in differences is negative both on the four tasks whose order must be inferred ($-$0.070 and $-$0.097) and on the other four ($-$0.092 and $-$0.060).
None of these differences is significant with eight tasks, and these instructions still demand little planning: only the order of a few steps must be inferred.

\section{Implementation details}
\label{sec:s_impl}

This section collects settings that the main paper does not state.
Code and prompts are in the repository (\url{https://github.com/Vincent-Leon/ThinkTime-Bench}); logs will be released.

\paragraph{Serving and sampling.}
Open models are served with vLLM on NVIDIA H20 GPUs with prefix caching enabled.
Calls with thinking use temperature 0.6 and top-$p$ 0.95, and calls without thinking use 0.7 and 0.8, the settings recommended for Qwen3; we use them for every open model and for the students.
Thinking is switched per request through the chat template.
Each text request carries a seed: the episode seed for the slow branch and the episode seed plus 1{,}000 for the fast branch; one-token decisions are greedy and carry none.
Output limits are 4{,}096 tokens for Slow's decisions and for plans, 256 for Fast$\cdot$Text and for the completion check, 120 for advice, and 80 for the fast branch's monitoring of a running plan.

\paragraph{Prompts.}
All agents share one system prompt of 741 tokens (for Qwen3.8) in six parts: role, house rules, available skills, rules, output format, and general guidance.
The user message holds the static scene, an append-only history, the image and current state, and a short instruction for the call type (16--66 tokens); on the visual track the first labeled frame stays in the prompt (Sec.~\ref{sec:s_details}).
In the paused runs on the eight visual tasks, the median prompt of a fast-branch call has 2{,}006--2{,}124 tokens for Qwen3.8, depending on the agent, and removing the image shortens an episode's first prompt by 583 tokens (440 for V4.1).

\paragraph{Fast$\cdot$Jev.}
The options are all legal skill calls, not filtered by the task: with an empty gripper, a pick for each visible object, an open or close for each drawer, and turning on the stove; when holding an object, a place into each region, and a place onto and a pour into each other visible object; and finally a 1\,s wait and ``done''.
Options are lettered A--Z and then a--z.
Each decision is one forward pass with thinking off and one output token at temperature 0; the agent takes the most likely option letter among the 20 most likely first tokens, and a reply with no option letter among them is invalid.

\paragraph{Invalid replies.}
For every agent, an invalid reply executes no skill and the agent decides again; five invalid replies in a row end the episode.
An empty or unparsable reply from Dual$\cdot$Plan or plan-first counts as a rejected plan, and the slow branch plans again; an empty plan declares the task complete.

\paragraph{Cached input.}
The token clock charges $n_\mathrm{in}-n_\mathrm{hit}$, where $n_\mathrm{hit}$ is the number of cached prompt tokens the server reports for each call.
The charge therefore depends on how the serving stack caches: Qwen3.8 has a hybrid architecture for which vLLM caches prefixes in blocks of 784 tokens, so a hit covers the longest shared prefix rounded down to a multiple of 784.
Closed models are timed instead by profiles fit to their API latencies (Secs.~\ref{sec:s_frontier} and~\ref{sec:s_closed}).

\paragraph{Completion check.}
When an agent declares the task done, the agent's model (for dual agents with two models, the slow branch's; for Jev-1.14, GPT-6 Luna), with thinking off and up to 256 tokens, compares the task with the current snapshot and replies whether it is complete and what is missing.
If it is not complete, the missing items are returned to the agent as a hint, at most twice per episode; an unparsable reply counts as complete.
The check is an ordinary timed model call and does not read the scorer, so it can be wrong: on the eight tasks it ended 65 of 432 single-agent episodes before every subgoal was complete, for example a Fast$\cdot$Jev episode after 4 of 7.

\paragraph{Plan state check.}
Before Dual$\cdot$Plan adopts a plan, the coordinator steps through it symbolically from the current snapshot, using only what the snapshot shows: the held object and drawer openings.
Picking requires an empty gripper, and holding the named object already counts as done; placing and pouring require a held object, and placing fails for a closed drawer; opening and closing drawers and turning on the stove require an empty gripper, and a drawer counts as open at an opening of at least 0.5 and as closed at most 0.1.
The first infeasible step rejects the whole plan, returns control to the fast branch, and requests a new plan; during execution each step's precondition is checked again.
The check neither reads the scorer nor reveals subgoals.

\paragraph{Skills.}
The executor runs at 20\,Hz.
Over the reference plan's successful skills on the 60 tasks, the median pick takes 5.1\,s, place 3.8\,s, placing onto an object 6.2\,s, pour 5.1\,s, opening a drawer 4.1\,s, closing one 3.2\,s, and turning on the stove 6.2\,s.
Over all 14{,}989 skill calls in the eight-task runs (five agents, both models, seeds 2--4, paused and timed), the median is 3.65\,s including 1\,s waits and failed calls, the skill duration of the main paper's Setup and of Fig.~2, and 4.2\,s without waits.
A skill fails physically when, for example, a motion stage stalls or times out, the object slips from the gripper, a placed object ends outside the target region, or a pour, a knob turn, or a drawer motion falls short.
It fails at once, taking no time, when a precondition does not hold, for example an object out of reach, a closed target drawer, a drawer blocked by an open drawer above it, a knob turned while holding an object, an empty gripper, or an unknown object or region.
A call that has failed three times is blocked (Sec.~\ref{sec:s_details}).
A skill can be cancelled at any control step and returns the time it used; only events and a monitor cancel skills: when a message arrives during a skill, the fast branch (for single agents, the agent's own model with thinking off) decides whether to continue.

\paragraph{Closed models.}
We called openai/gpt-6-luna, openai/gpt-6-luna-decisions, typesafe/jev-1.14, openai/gpt-6.1-sol, anthropic/claude-opus-5.5, and google/gemini-4-argon through OpenRouter in early November 2026, without temperature or top-$p$.
Thinking is off for Luna's direct answers and on for its thoughts.
The three frontier models always reason on this route, so their direct answers use the lowest reasoning effort with 2{,}048 output tokens, and their thoughts use high effort with 4{,}096 output tokens including reasoning; we chose high because, at each model's default effort, Sol and Argon spent no reasoning tokens in their median thought in our smoke tests.
Prompt caching applies almost only to Opus, as the shared prefix of our prompts is shorter than the caching thresholds of Sol and Argon.
A call refused by a content policy is retried once and otherwise counts as an invalid reply; only Luna's text calls were refused (Sec.~\ref{sec:s_closed}).
Rate limits, server errors, and timeouts (120\,s) are retried with jittered exponential backoff up to six times; the waiting is not charged, because the token clock charges each call through the fitted profile, which is fit only to calls without retries or errors.
All closed-model episodes cost 46.82 US dollars.

\paragraph{Distillation.}
Training uses LoRA on the language layers (query, key, value, output, and MLP projections; rank 16, $\alpha=32$, dropout 0.05; 0.50\% of the 8B student's parameters and 0.29\% of Qwen3.8's), with the vision encoder frozen.
We train for two epochs at learning rate $10^{-4}$ with cosine decay and 5\% warm-up, an effective batch of 16, and bf16, with cross-entropy on the teacher's option letter at the first generated position.
On one H20, training takes 1.0\,h for the 8B student and 5.1\,h for Qwen3.8.
Replaying the teacher's 222 episodes exported 2{,}332 of its 2{,}608 decisions, stopping where a replay diverged; 536 of these are invalid answers and 64 lie outside the Fast$\cdot$Jev options, which leaves the 1{,}732 decisions of Sec.~\ref{sec:s_distill}; decisions are not filtered by whether progress followed.
The two validation clusters are Memory Execution cases 7 and 10 and Mix case 5.
Students are served with their LoRA merged into the weights, with the base model's serving settings.

\paragraph{Randomness and reproducibility.}
The episode seed sets model sampling, the disturbances of the Random Disturbance, Observation Mismatching, and Mix tasks, and the tag numbers of the visual track; the initial scene of a task is the same for every seed.
The simulation is not bit-for-bit reproducible: replaying a teacher's logged decisions reproduced 202 of 222 Slow episodes exactly, while the others diverged physically, for example when a grasp that failed in the original succeeded in the replay.
On the eight tasks, the standard deviation of a task's paused $S(60)$ across three seeds is mostly 0 for Slow, which reaches the ceiling, and has a median of 0.03--0.08 for Fast$\cdot$Text.

\paragraph{Compute.}
Counted as the wall time of each episode, the experiments took 4{,}275 episode-hours on H20 GPUs, 48 on an RTX A6000, and 27 on an RTX PRO 5000.
Each serving instance ran 2--16 episodes at once on one GPU, or on four for V4.1, so GPU-hours are roughly these numbers divided by the concurrency and multiplied by the GPUs per instance.

\paragraph{Sources of Fig.~2.}
The bars are Qwen3.8's medians on the eight tasks at $k=1$ (Table~2 of the main paper) and the skill duration above; the curves are Qwen3.8's Slow agent on the 26 tasks (Fig.~3a).

\paragraph{Scope.}
Five design choices define the setting of our results.
First, the executor is scripted and knows true poses, so the agent needs perception only for its decisions; removing physical failures leaves the reversal in place (Sec.~\ref{sec:s_factors}).
Second, the world changes only through the agent except under events, so lateness mostly costs time; where events make lateness costly, the warp over-predicts (Secs.~\ref{sec:s_deadline} and~\ref{sec:s_events}).
Third, token clocks scale one compute profile uniformly with $k$, and the charge depends on what the server caches; profiles of other shapes are in Sec.~\ref{sec:s_profiles}.
Fourth, closed models are timed by their API latencies, which include network and queueing delays, so their efficiencies describe API use, not on-device inference.
Fifth, the task sets are small: the 60 tasks share 28 goals, the 26 confirmatory tasks fall into 11 goal clusters, and the main visual track has eight tasks, and we resample goal clusters and report how many tasks improve and worsen.

\onecolumn
\section{Full leaderboard and per-task results}
\label{sec:s_leaderboard}

Tables~\ref{tab:s_lbfull}--\ref{tab:s_percat}, summarized in Figs.~\ref{fig:s_leaderboard}--\ref{fig:s_rank_state} at the start of this supplement, list every configuration we report, 140 in all over 14{,}892 episodes, so that any number in the paper can be traced to its configuration.
They use the same episodes as the main paper, but a slightly different average: scores are averaged within each seed batch and then over batches, and only batches that cover at least 95\% of a configuration's tasks count, so entries can differ slightly from tables that average differently.
Configurations not listed here are in their own sections: the three frontier closed models (Sec.~\ref{sec:s_frontier}), gated agents (Sec.~\ref{sec:s_gated}), think-ahead and plan-first (Sec.~\ref{sec:s_schedule}), students (Sec.~\ref{sec:s_distill}), and the 26 and 59 visual tasks (Sec.~\ref{sec:s_visual59}).
Per-task and per-category scores show where each configuration loses points; Sec.~\ref{sec:s_categories} discusses where the time cost falls.

{\footnotesize\setlength{\tabcolsep}{3.5pt}\setlength{\LTcapwidth}{\linewidth}
\begin{longtable}{@{}llllcccccr@{}}
\caption{The full leaderboard, also on the project page: each configuration uses the seed batches that cover at least 95\% of its tasks; scores are averaged over episodes within a seed and then over seeds; sd is the standard deviation across seeds; success is the share of episodes that complete every subgoal within the budget; latency is the median seconds charged per decision (measured on the wall and API clocks, computed on token clocks; none when paused). Agents and clocks as in the main paper; ``token (standard)'' charges every model the standard profile, and closed models are timed by profiles fit to their API latencies (Sec.~\ref{sec:s_closed}).}
\label{tab:s_lbfull}\\
\toprule
Track & Clock & Model & Agent & $S(60)$ & sd & $S(300)$ & Success$_{300}$ & Lat.\,(s) & Episodes \\
\midrule
\endfirsthead
\toprule
Track & Clock & Model & Agent & $S(60)$ & sd & $S(300)$ & Success$_{300}$ & Lat.\,(s) & Episodes \\
\midrule
\endhead
\bottomrule
\endfoot
Visual (8) & paused & DeepSeek-V4.1 & Fast$\cdot$Jev & .650 & .099 & .691 & .250 & -- & 24 \\
Visual (8) & paused & DeepSeek-V4.1 & Fast$\cdot$Text & .781 & .056 & .785 & .458 & -- & 24 \\
Visual (8) & paused & DeepSeek-V4.1 & Slow & .878 & .000 & .878 & .625 & -- & 24 \\
Visual (8) & paused & DeepSeek-V4.1 & Dual$\cdot$Plan & .871 & .012 & .889 & .625 & -- & 24 \\
Visual (8) & paused & DeepSeek-V4.1 & Dual$\cdot$Advice & .656 & .061 & .705 & .375 & -- & 24 \\
Visual (8) & paused & Qwen3.8 & Fast$\cdot$Jev & .633 & .030 & .686 & .250 & -- & 24 \\
Visual (8) & paused & Qwen3.8 & Fast$\cdot$Text & .736 & .042 & .762 & .500 & -- & 24 \\
Visual (8) & paused & Qwen3.8 & Slow & .864 & .012 & .864 & .625 & -- & 24 \\
Visual (8) & paused & Qwen3.8 & Dual$\cdot$Plan & .876 & .059 & .947 & .750 & -- & 24 \\
Visual (8) & paused & Qwen3.8 & Dual$\cdot$Advice & .690 & .067 & .724 & .375 & -- & 24 \\
\midrule
Visual (8) & paused (API) & GPT-6 Luna & Fast$\cdot$Text & .753 & .033 & .801 & .583 & -- & 24 \\
Visual (8) & paused (API) & GPT-6 Luna & Slow & .857 & .000 & .899 & .667 & -- & 24 \\
Visual (8) & paused (API) & Jev-1.14 & Fast$\cdot$Jev & .718 & .057 & .743 & .417 & -- & 24 \\
Visual (8) & paused (API) & Luna decisions & Fast$\cdot$Jev & .321 & .116 & .373 & .167 & -- & 24 \\
\midrule
Visual (8) & token, $k{=}1$ & DeepSeek-V4.1 & Fast$\cdot$Jev & .636 & .011 & .716 & .333 & 0.26 & 24 \\
Visual (8) & token, $k{=}1$ & DeepSeek-V4.1 & Fast$\cdot$Text & .750 & .053 & .793 & .417 & 0.86 & 24 \\
Visual (8) & token, $k{=}1$ & DeepSeek-V4.1 & Slow & .617 & .074 & .870 & .583 & 8.21 & 24 \\
Visual (8) & token, $k{=}1$ & DeepSeek-V4.1 & Dual$\cdot$Plan & .682 & .046 & .748 & .500 & 0.26 & 24 \\
Visual (8) & token, $k{=}1$ & DeepSeek-V4.1 & Dual$\cdot$Advice & .547 & .037 & .698 & .375 & 0.26 & 24 \\
Visual (8) & token, $k{=}1$ & Qwen3.8 & Fast$\cdot$Jev & .611 & .050 & .639 & .250 & 0.41 & 24 \\
Visual (8) & token, $k{=}1$ & Qwen3.8 & Fast$\cdot$Text & .740 & .003 & .754 & .417 & 1.26 & 24 \\
Visual (8) & token, $k{=}1$ & Qwen3.8 & Slow & .444 & .009 & .800 & .500 & 14.13 & 24 \\
Visual (8) & token, $k{=}1$ & Qwen3.8 & Dual$\cdot$Plan & .704 & .030 & .793 & .500 & 0.44 & 24 \\
Visual (8) & token, $k{=}1$ & Qwen3.8 & Dual$\cdot$Advice & .625 & .046 & .664 & .250 & 0.43 & 24 \\
\midrule
Visual (8) & token, $k{=}4$ & DeepSeek-V4.1 & Fast$\cdot$Jev & .614 & .038 & .711 & .292 & 1.04 & 24 \\
Visual (8) & token, $k{=}4$ & DeepSeek-V4.1 & Fast$\cdot$Text & .670 & .037 & .745 & .417 & 3.39 & 24 \\
Visual (8) & token, $k{=}4$ & DeepSeek-V4.1 & Slow & .302 & .031 & .782 & .458 & 23.20 & 24 \\
Visual (8) & token, $k{=}4$ & DeepSeek-V4.1 & Dual$\cdot$Plan & .602 & .042 & .726 & .458 & 1.04 & 24 \\
Visual (8) & token, $k{=}4$ & DeepSeek-V4.1 & Dual$\cdot$Advice & .572 & .051 & .714 & .333 & 1.05 & 24 \\
Visual (8) & token, $k{=}4$ & Qwen3.8 & Fast$\cdot$Jev & .570 & .068 & .630 & .250 & 1.63 & 24 \\
Visual (8) & token, $k{=}4$ & Qwen3.8 & Fast$\cdot$Text & .600 & .049 & .734 & .417 & 4.90 & 24 \\
Visual (8) & token, $k{=}4$ & Qwen3.8 & Slow & .103 & .009 & .581 & .208 & 53.49 & 24 \\
Visual (8) & token, $k{=}4$ & Qwen3.8 & Dual$\cdot$Plan & .578 & .035 & .646 & .250 & 1.65 & 24 \\
Visual (8) & token, $k{=}4$ & Qwen3.8 & Dual$\cdot$Advice & .656 & .055 & .708 & .292 & 1.73 & 24 \\
\midrule
Visual (8) & API latency & GPT-6 Luna & Fast$\cdot$Text & .554 & .029 & .760 & .417 & 3.35 & 24 \\
Visual (8) & API latency & GPT-6 Luna & Slow & .629 & .013 & .850 & .583 & 6.95 & 24 \\
Visual (8) & API latency & Jev-1.14 & Fast$\cdot$Jev & .697 & .086 & .745 & .417 & 0.98 & 24 \\
Visual (8) & API latency & Jev-1.14 + Luna & Dual$\cdot$Plan & .747 & .055 & .759 & .458 & 0.98 & 24 \\
Visual (8) & API latency & Jev-1.14 + Luna & Dual$\cdot$Advice & .715 & .050 & .768 & .458 & 0.98 & 24 \\
Visual (8) & API latency & Luna decisions & Fast$\cdot$Jev & .318 & .133 & .409 & .208 & 1.26 & 24 \\
Visual (8) & API latency & Luna decisions + Luna & Dual$\cdot$Plan & .477 & .113 & .725 & .458 & 1.26 & 24 \\
Visual (8) & API latency & Luna decisions + Luna & Dual$\cdot$Advice & .464 & .070 & .631 & .250 & 1.26 & 24 \\
\midrule
Visual (8) & -- & Random agent & -- & .379 & .072 & .601 & .125 & -- & 24 \\
\midrule
State (60) & paused & DeepSeek-V4.1 & Fast$\cdot$Jev & .638 & .002 & .785 & .450 & -- & 180 \\
State (60) & paused & DeepSeek-V4.1 & Fast$\cdot$Text & .683 & .018 & .791 & .411 & -- & 180 \\
State (60) & paused & DeepSeek-V4.1 & Slow & .726 & .015 & .838 & .433 & -- & 180 \\
State (60) & paused & DeepSeek-V4.1 & Dual$\cdot$Plan & .709 & .006 & .822 & .489 & -- & 180 \\
State (60) & paused & DeepSeek-V4.1 & Dual$\cdot$Advice & .648 & .015 & .809 & .439 & -- & 180 \\
State (60) & paused & Gemma-4 31B & Fast$\cdot$Jev & .705 & -- & .826 & .483 & -- & 60 \\
State (60) & paused & Gemma-4 31B & Fast$\cdot$Text & .742 & -- & .841 & .500 & -- & 60 \\
State (60) & paused & Gemma-4 31B & Dual$\cdot$Advice & .722 & -- & .819 & .500 & -- & 60 \\
State (60) & paused & Gemma-4 E4B & Fast$\cdot$Jev & .317 & -- & .437 & .050 & -- & 60 \\
State (60) & paused & Gemma-4 E4B & Fast$\cdot$Text & .262 & -- & .285 & .067 & -- & 60 \\
State (60) & paused & Gemma-4 E4B & Dual$\cdot$Advice & .380 & -- & .526 & .117 & -- & 60 \\
State (60) & paused & Qwen3-VL-2B & Fast$\cdot$Jev & .332 & -- & .404 & .017 & -- & 60 \\
State (60) & paused & Qwen3-VL-2B & Fast$\cdot$Text & .338 & -- & .370 & .067 & -- & 60 \\
State (60) & paused & Qwen3-VL-2B & Dual$\cdot$Advice & .425 & -- & .503 & .050 & -- & 60 \\
State (60) & paused & Qwen3-VL-32B & Fast$\cdot$Jev & .681 & -- & .766 & .383 & -- & 60 \\
State (60) & paused & Qwen3-VL-32B & Fast$\cdot$Text & .695 & -- & .796 & .450 & -- & 60 \\
State (60) & paused & Qwen3-VL-32B & Dual$\cdot$Advice & .657 & -- & .773 & .350 & -- & 60 \\
State (60) & paused & Qwen3-VL-4B & Fast$\cdot$Jev & .496 & -- & .557 & .083 & -- & 60 \\
State (60) & paused & Qwen3-VL-4B & Fast$\cdot$Text & .593 & -- & .676 & .317 & -- & 60 \\
State (60) & paused & Qwen3-VL-4B & Dual$\cdot$Advice & .528 & -- & .664 & .200 & -- & 60 \\
State (60) & paused & Qwen3-VL-8B & Fast$\cdot$Jev & .588 & -- & .637 & .133 & -- & 60 \\
State (60) & paused & Qwen3-VL-8B & Fast$\cdot$Text & .523 & -- & .598 & .300 & -- & 60 \\
State (60) & paused & Qwen3-VL-8B & Dual$\cdot$Advice & .528 & -- & .621 & .150 & -- & 60 \\
State (60) & paused & Qwen3.8 & Fast$\cdot$Jev & .722 & .029 & .840 & .511 & -- & 180 \\
State (60) & paused & Qwen3.8 & Fast$\cdot$Text & .739 & .018 & .830 & .467 & -- & 180 \\
State (60) & paused & Qwen3.8 & Slow & .727 & .011 & .842 & .461 & -- & 180 \\
State (60) & paused & Qwen3.8 & Dual$\cdot$Plan & .731 & .007 & .845 & .506 & -- & 180 \\
State (60) & paused & Qwen3.8 & Dual$\cdot$Advice & .726 & .029 & .827 & .500 & -- & 180 \\
\midrule
State (60) & paused (API) & GPT-6 Luna & Fast$\cdot$Text & .661 & -- & .787 & .433 & -- & 60 \\
State (60) & paused (API) & GPT-6 Luna & Slow & .725 & -- & .849 & .467 & -- & 60 \\
State (60) & paused (API) & Jev-1.14 & Fast$\cdot$Jev & .709 & -- & .814 & .450 & -- & 60 \\
State (60) & paused (API) & Luna decisions & Fast$\cdot$Jev & .520 & -- & .596 & .183 & -- & 60 \\
\midrule
State (60) & token (standard) & DeepSeek-V4.1 & Fast$\cdot$Jev & .616 & .010 & .759 & .406 & 0.41 & 180 \\
State (60) & token (standard) & DeepSeek-V4.1 & Fast$\cdot$Text & .597 & .010 & .805 & .456 & 2.87 & 180 \\
State (60) & token (standard) & DeepSeek-V4.1 & Slow & .343 & .016 & .686 & .350 & 12.83 & 180 \\
State (60) & token (standard) & DeepSeek-V4.1 & Dual$\cdot$Plan & .631 & .016 & .770 & .411 & 0.41 & 180 \\
State (60) & token (standard) & DeepSeek-V4.1 & Dual$\cdot$Advice & .631 & .017 & .809 & .433 & 0.44 & 180 \\
State (60) & token (standard) & Gemma-4 31B & Fast$\cdot$Jev & .669 & .004 & .775 & .422 & 0.46 & 180 \\
State (60) & token (standard) & Gemma-4 31B & Fast$\cdot$Text & .599 & .009 & .786 & .428 & 3.43 & 180 \\
State (60) & token (standard) & Gemma-4 31B & Dual$\cdot$Advice & .682 & .008 & .801 & .439 & 0.47 & 180 \\
State (60) & token (standard) & Gemma-4 E4B & Fast$\cdot$Jev & .316 & .007 & .454 & .033 & 0.45 & 180 \\
State (60) & token (standard) & Gemma-4 E4B & Fast$\cdot$Text & .176 & .016 & .289 & .067 & 9.57 & 180 \\
State (60) & token (standard) & Gemma-4 E4B & Dual$\cdot$Advice & .342 & .009 & .533 & .117 & 0.47 & 180 \\
State (60) & token (standard) & Qwen3-VL-2B & Fast$\cdot$Jev & .333 & .012 & .391 & .000 & 0.37 & 180 \\
State (60) & token (standard) & Qwen3-VL-2B & Fast$\cdot$Text & .231 & .020 & .333 & .050 & 3.76 & 180 \\
State (60) & token (standard) & Qwen3-VL-2B & Dual$\cdot$Advice & .386 & .015 & .495 & .100 & 0.38 & 180 \\
State (60) & token (standard) & Qwen3-VL-32B & Fast$\cdot$Jev & .658 & .005 & .744 & .372 & 0.36 & 180 \\
State (60) & token (standard) & Qwen3-VL-32B & Fast$\cdot$Text & .525 & .017 & .761 & .406 & 3.96 & 180 \\
State (60) & token (standard) & Qwen3-VL-32B & Dual$\cdot$Advice & .605 & .033 & .745 & .350 & 0.37 & 180 \\
State (60) & token (standard) & Qwen3-VL-4B & Fast$\cdot$Jev & .481 & .004 & .582 & .106 & 0.36 & 180 \\
State (60) & token (standard) & Qwen3-VL-4B & Fast$\cdot$Text & .501 & .005 & .632 & .261 & 2.80 & 180 \\
State (60) & token (standard) & Qwen3-VL-4B & Dual$\cdot$Advice & .486 & .018 & .639 & .178 & 0.37 & 180 \\
State (60) & token (standard) & Qwen3-VL-8B & Fast$\cdot$Jev & .581 & .006 & .638 & .100 & 0.36 & 180 \\
State (60) & token (standard) & Qwen3-VL-8B & Fast$\cdot$Text & .463 & .004 & .596 & .261 & 2.58 & 180 \\
State (60) & token (standard) & Qwen3-VL-8B & Dual$\cdot$Advice & .527 & .009 & .642 & .211 & 0.38 & 180 \\
State (60) & token (standard) & Qwen3.8 & Fast$\cdot$Jev & .697 & .010 & .806 & .450 & 0.50 & 180 \\
State (60) & token (standard) & Qwen3.8 & Fast$\cdot$Text & .610 & .022 & .812 & .439 & 2.85 & 180 \\
State (60) & token (standard) & Qwen3.8 & Slow & .327 & .009 & .710 & .378 & 12.90 & 180 \\
State (60) & token (standard) & Qwen3.8 & Dual$\cdot$Plan & .696 & .014 & .817 & .472 & 0.50 & 180 \\
State (60) & token (standard) & Qwen3.8 & Dual$\cdot$Advice & .679 & .006 & .802 & .483 & 0.51 & 180 \\
\midrule
State (60) & wall, 1 H20 & Gemma-4 31B & Fast$\cdot$Jev & .673 & .025 & .780 & .411 & 0.42 & 180 \\
State (60) & wall, 1 H20 & Gemma-4 31B & Fast$\cdot$Text & .640 & .005 & .796 & .428 & 1.85 & 180 \\
State (60) & wall, 1 H20 & Gemma-4 31B & Dual$\cdot$Advice & .681 & .017 & .792 & .456 & 0.44 & 180 \\
State (60) & wall, 1 H20 & Gemma-4 E4B & Fast$\cdot$Jev & .331 & .011 & .451 & .061 & 0.13 & 180 \\
State (60) & wall, 1 H20 & Gemma-4 E4B & Fast$\cdot$Text & .260 & .006 & .311 & .100 & 1.97 & 180 \\
State (60) & wall, 1 H20 & Gemma-4 E4B & Dual$\cdot$Advice & .365 & .003 & .517 & .117 & 0.14 & 180 \\
State (60) & wall, 1 H20 & Qwen3-VL-2B & Fast$\cdot$Jev & .357 & .025 & .418 & .044 & 0.07 & 180 \\
State (60) & wall, 1 H20 & Qwen3-VL-2B & Fast$\cdot$Text & .321 & .035 & .375 & .044 & 0.27 & 180 \\
State (60) & wall, 1 H20 & Qwen3-VL-2B & Dual$\cdot$Advice & .414 & .011 & .504 & .061 & 0.07 & 180 \\
State (60) & wall, 1 H20 & Qwen3-VL-32B & Fast$\cdot$Jev & .634 & .006 & .723 & .361 & 0.21 & 180 \\
State (60) & wall, 1 H20 & Qwen3-VL-32B & Fast$\cdot$Text & .622 & .012 & .765 & .422 & 1.39 & 180 \\
State (60) & wall, 1 H20 & Qwen3-VL-32B & Dual$\cdot$Advice & .618 & .018 & .744 & .367 & 0.25 & 180 \\
State (60) & wall, 1 H20 & Qwen3-VL-4B & Fast$\cdot$Jev & .486 & .016 & .573 & .100 & 0.08 & 180 \\
State (60) & wall, 1 H20 & Qwen3-VL-4B & Fast$\cdot$Text & .559 & .007 & .641 & .250 & 0.32 & 180 \\
State (60) & wall, 1 H20 & Qwen3-VL-4B & Dual$\cdot$Advice & .490 & .014 & .611 & .139 & 0.09 & 180 \\
State (60) & wall, 1 H20 & Qwen3-VL-8B & Fast$\cdot$Jev & .550 & .010 & .615 & .106 & 0.11 & 180 \\
State (60) & wall, 1 H20 & Qwen3-VL-8B & Fast$\cdot$Text & .525 & .017 & .598 & .283 & 0.42 & 180 \\
State (60) & wall, 1 H20 & Qwen3-VL-8B & Dual$\cdot$Advice & .518 & .008 & .622 & .211 & 0.12 & 180 \\
State (60) & wall, 1 H20 & Qwen3.8 & Fast$\cdot$Jev & .714 & .004 & .811 & .444 & 0.35 & 180 \\
State (60) & wall, 1 H20 & Qwen3.8 & Fast$\cdot$Text & .687 & .007 & .802 & .450 & 1.01 & 180 \\
State (60) & wall, 1 H20 & Qwen3.8 & Slow & .547 & .017 & .757 & .439 & 5.62 & 180 \\
State (60) & wall, 1 H20 & Qwen3.8 & Dual$\cdot$Plan & .721 & .007 & .815 & .444 & 0.34 & 180 \\
State (60) & wall, 1 H20 & Qwen3.8 & Dual$\cdot$Advice & .714 & .018 & .808 & .494 & 0.41 & 180 \\
\midrule
State (60) & wall, 4 H20 & DeepSeek-V4.1 & Fast$\cdot$Jev & .609 & .017 & .766 & .433 & 0.24 & 180 \\
State (60) & wall, 4 H20 & DeepSeek-V4.1 & Fast$\cdot$Text & .666 & .008 & .800 & .461 & 0.72 & 180 \\
State (60) & wall, 4 H20 & DeepSeek-V4.1 & Slow & .597 & .009 & .797 & .428 & 4.09 & 180 \\
State (60) & wall, 4 H20 & DeepSeek-V4.1 & Dual$\cdot$Plan & .649 & .016 & .790 & .439 & 0.25 & 180 \\
State (60) & wall, 4 H20 & DeepSeek-V4.1 & Dual$\cdot$Advice & .641 & .009 & .805 & .444 & 0.27 & 180 \\
\midrule
State (60) & API latency & GPT-6 Luna & Fast$\cdot$Text & .515 & -- & .754 & .400 & 2.94 & 60 \\
State (60) & API latency & GPT-6 Luna & Slow & .564 & -- & .806 & .467 & 5.39 & 60 \\
State (60) & API latency & Jev-1.14 & Fast$\cdot$Jev & .696 & -- & .817 & .417 & 0.58 & 60 \\
State (60) & API latency & Jev-1.14 + Luna & Dual$\cdot$Plan & .690 & -- & .807 & .417 & 0.58 & 60 \\
State (60) & API latency & Jev-1.14 + Luna & Dual$\cdot$Advice & .687 & -- & .786 & .367 & 0.58 & 60 \\
State (60) & API latency & Luna decisions & Fast$\cdot$Jev & .477 & -- & .589 & .183 & 1.13 & 60 \\
State (60) & API latency & Luna decisions + Luna & Dual$\cdot$Plan & .584 & -- & .722 & .350 & 1.13 & 60 \\
State (60) & API latency & Luna decisions + Luna & Dual$\cdot$Advice & .535 & -- & .678 & .250 & 1.13 & 60 \\
\midrule
State (60) & -- & Random agent & -- & .373 & .022 & .620 & .100 & -- & 180 \\
\end{longtable}

\begin{longtable}{@{}lllcccccccc@{}}
\caption{Visual track: $S(60)$ per task, averaged over seeds, for every configuration of Table~\ref{tab:s_lbfull}. I1--I7: Ideal cases 1--7; ME5: Memory Execution case 5.}
\label{tab:s_pertask}\\
\toprule
Clock & Model & Agent & I1 & I2 & I3 & I4 & I5 & I6 & I7 & ME5 \\
\midrule
\endfirsthead
\toprule
Clock & Model & Agent & I1 & I2 & I3 & I4 & I5 & I6 & I7 & ME5 \\
\midrule
\endhead
\bottomrule
\endfoot
paused & DeepSeek-V4.1 & Fast$\cdot$Jev & 1.000 & .500 & .500 & .389 & .778 & .889 & .476 & .667 \\
paused & DeepSeek-V4.1 & Fast$\cdot$Text & 1.000 & .500 & .833 & .500 & .889 & 1.000 & .762 & .762 \\
paused & DeepSeek-V4.1 & Slow & 1.000 & .500 & 1.000 & .667 & 1.000 & 1.000 & .857 & 1.000 \\
paused & DeepSeek-V4.1 & Dual$\cdot$Plan & .944 & .500 & .933 & .778 & 1.000 & 1.000 & .857 & .952 \\
paused & DeepSeek-V4.1 & Dual$\cdot$Advice & 1.000 & .333 & .567 & .444 & 1.000 & 1.000 & .286 & .619 \\
paused & Qwen3.8 & Fast$\cdot$Jev & 1.000 & .333 & .733 & .556 & .444 & 1.000 & .476 & .524 \\
paused & Qwen3.8 & Fast$\cdot$Text & .889 & .500 & .667 & .500 & 1.000 & 1.000 & .476 & .857 \\
paused & Qwen3.8 & Slow & 1.000 & .500 & 1.000 & .556 & 1.000 & 1.000 & .857 & 1.000 \\
paused & Qwen3.8 & Dual$\cdot$Plan & 1.000 & .667 & 1.000 & .722 & 1.000 & 1.000 & .857 & .762 \\
paused & Qwen3.8 & Dual$\cdot$Advice & 1.000 & .667 & .733 & .389 & .778 & 1.000 & .429 & .524 \\
\midrule
paused (API) & GPT-6 Luna & Fast$\cdot$Text & 1.000 & .667 & .667 & .444 & .722 & 1.000 & .571 & .952 \\
paused (API) & GPT-6 Luna & Slow & 1.000 & .500 & 1.000 & .500 & 1.000 & 1.000 & .857 & 1.000 \\
paused (API) & Jev-1.14 & Fast$\cdot$Jev & 1.000 & .500 & .467 & .444 & 1.000 & 1.000 & .571 & .762 \\
paused (API) & Luna decisions & Fast$\cdot$Jev & .611 & .250 & .233 & .167 & .056 & .778 & .143 & .333 \\
\midrule
token, $k{=}1$ & DeepSeek-V4.1 & Fast$\cdot$Jev & 1.000 & .417 & .500 & .333 & .889 & 1.000 & .381 & .571 \\
token, $k{=}1$ & DeepSeek-V4.1 & Fast$\cdot$Text & 1.000 & .417 & .800 & .611 & .889 & 1.000 & .667 & .619 \\
token, $k{=}1$ & DeepSeek-V4.1 & Slow & .889 & .500 & .267 & .444 & .833 & 1.000 & .381 & .619 \\
token, $k{=}1$ & DeepSeek-V4.1 & Dual$\cdot$Plan & 1.000 & .333 & .833 & .333 & 1.000 & 1.000 & .476 & .476 \\
token, $k{=}1$ & DeepSeek-V4.1 & Dual$\cdot$Advice & 1.000 & .250 & .433 & .222 & .722 & .889 & .333 & .524 \\
token, $k{=}1$ & Qwen3.8 & Fast$\cdot$Jev & 1.000 & .333 & .733 & .444 & .611 & 1.000 & .381 & .381 \\
token, $k{=}1$ & Qwen3.8 & Fast$\cdot$Text & .778 & .500 & .733 & .389 & 1.000 & 1.000 & .524 & 1.000 \\
token, $k{=}1$ & Qwen3.8 & Slow & .556 & .500 & .067 & .278 & .389 & 1.000 & .333 & .429 \\
token, $k{=}1$ & Qwen3.8 & Dual$\cdot$Plan & 1.000 & .667 & .800 & .444 & .722 & 1.000 & .476 & .524 \\
token, $k{=}1$ & Qwen3.8 & Dual$\cdot$Advice & 1.000 & .583 & .633 & .333 & .500 & 1.000 & .429 & .524 \\
\midrule
token, $k{=}4$ & DeepSeek-V4.1 & Fast$\cdot$Jev & 1.000 & .250 & .433 & .389 & .889 & 1.000 & .381 & .571 \\
token, $k{=}4$ & DeepSeek-V4.1 & Fast$\cdot$Text & .833 & .417 & .600 & .278 & .944 & 1.000 & .524 & .762 \\
token, $k{=}4$ & DeepSeek-V4.1 & Slow & .389 & .417 & .067 & .278 & .444 & .444 & .143 & .238 \\
token, $k{=}4$ & DeepSeek-V4.1 & Dual$\cdot$Plan & .889 & .333 & .533 & .222 & .889 & 1.000 & .286 & .667 \\
token, $k{=}4$ & DeepSeek-V4.1 & Dual$\cdot$Advice & .944 & .333 & .667 & .333 & .611 & .833 & .381 & .476 \\
token, $k{=}4$ & Qwen3.8 & Fast$\cdot$Jev & .889 & .333 & .700 & .333 & .444 & 1.000 & .524 & .333 \\
token, $k{=}4$ & Qwen3.8 & Fast$\cdot$Text & .667 & .500 & .500 & .333 & .944 & 1.000 & .238 & .619 \\
token, $k{=}4$ & Qwen3.8 & Slow & .111 & .167 & .000 & .000 & .111 & .389 & .000 & .048 \\
token, $k{=}4$ & Qwen3.8 & Dual$\cdot$Plan & .889 & .333 & .700 & .444 & .444 & 1.000 & .476 & .333 \\
token, $k{=}4$ & Qwen3.8 & Dual$\cdot$Advice & 1.000 & .583 & .667 & .389 & .611 & 1.000 & .524 & .476 \\
\midrule
API latency & GPT-6 Luna & Fast$\cdot$Text & .889 & .333 & .500 & .333 & .611 & 1.000 & .286 & .476 \\
API latency & GPT-6 Luna & Slow & .833 & .500 & .433 & .333 & .833 & 1.000 & .381 & .714 \\
API latency & Jev-1.14 & Fast$\cdot$Jev & 1.000 & .500 & .500 & .389 & 1.000 & 1.000 & .524 & .667 \\
API latency & Jev-1.14 + Luna & Dual$\cdot$Plan & 1.000 & .500 & .600 & .444 & 1.000 & 1.000 & .619 & .810 \\
API latency & Jev-1.14 + Luna & Dual$\cdot$Advice & 1.000 & .500 & .500 & .389 & 1.000 & 1.000 & .571 & .762 \\
API latency & Luna decisions & Fast$\cdot$Jev & .778 & .333 & .200 & .111 & .111 & .722 & .143 & .143 \\
API latency & Luna decisions + Luna & Dual$\cdot$Plan & .889 & .500 & .367 & .167 & .278 & 1.000 & .333 & .286 \\
API latency & Luna decisions + Luna & Dual$\cdot$Advice & 1.000 & .333 & .467 & .222 & .389 & .778 & .190 & .333 \\
\midrule
-- & Random agent & -- & .556 & .250 & .433 & .278 & .222 & .389 & .190 & .714 \\
\end{longtable}

\begin{longtable}{@{}lllcccccc@{}}
\caption{State track: $S(60)$ per task category (mean over the category's ten tasks, each averaged over seeds) for every configuration of Table~\ref{tab:s_lbfull}.}
\label{tab:s_percat}\\
\toprule
Clock & Model & Agent & Ideal & Mem.\ exec. & Mem.\ expl. & Mix & Obs.\ mism. & Rand.\ dist. \\
\midrule
\endfirsthead
\toprule
Clock & Model & Agent & Ideal & Mem.\ exec. & Mem.\ expl. & Mix & Obs.\ mism. & Rand.\ dist. \\
\midrule
\endhead
\bottomrule
\endfoot
paused & DeepSeek-V4.1 & Fast$\cdot$Jev & .758 & .464 & .614 & .524 & .709 & .761 \\
paused & DeepSeek-V4.1 & Fast$\cdot$Text & .728 & .621 & .676 & .647 & .709 & .715 \\
paused & DeepSeek-V4.1 & Slow & .761 & .674 & .736 & .645 & .776 & .765 \\
paused & DeepSeek-V4.1 & Dual$\cdot$Plan & .783 & .647 & .684 & .615 & .753 & .773 \\
paused & DeepSeek-V4.1 & Dual$\cdot$Advice & .783 & .494 & .618 & .568 & .692 & .734 \\
paused & Gemma-4 31B & Fast$\cdot$Jev & .826 & .630 & .745 & .551 & .693 & .783 \\
paused & Gemma-4 31B & Fast$\cdot$Text & .804 & .648 & .777 & .646 & .792 & .783 \\
paused & Gemma-4 31B & Dual$\cdot$Advice & .813 & .639 & .765 & .604 & .703 & .805 \\
paused & Gemma-4 E4B & Fast$\cdot$Jev & .375 & .274 & .262 & .207 & .344 & .440 \\
paused & Gemma-4 E4B & Fast$\cdot$Text & .360 & .129 & .120 & .128 & .381 & .457 \\
paused & Gemma-4 E4B & Dual$\cdot$Advice & .522 & .350 & .276 & .266 & .379 & .486 \\
paused & Qwen3-VL-2B & Fast$\cdot$Jev & .401 & .317 & .340 & .228 & .298 & .410 \\
paused & Qwen3-VL-2B & Fast$\cdot$Text & .502 & .392 & .152 & .164 & .343 & .477 \\
paused & Qwen3-VL-2B & Dual$\cdot$Advice & .535 & .387 & .376 & .349 & .391 & .512 \\
paused & Qwen3-VL-32B & Fast$\cdot$Jev & .717 & .587 & .730 & .658 & .686 & .709 \\
paused & Qwen3-VL-32B & Fast$\cdot$Text & .723 & .593 & .723 & .558 & .767 & .807 \\
paused & Qwen3-VL-32B & Dual$\cdot$Advice & .686 & .672 & .655 & .569 & .697 & .664 \\
paused & Qwen3-VL-4B & Fast$\cdot$Jev & .531 & .537 & .290 & .441 & .578 & .601 \\
paused & Qwen3-VL-4B & Fast$\cdot$Text & .695 & .535 & .540 & .492 & .638 & .655 \\
paused & Qwen3-VL-4B & Dual$\cdot$Advice & .614 & .557 & .495 & .399 & .514 & .588 \\
paused & Qwen3-VL-8B & Fast$\cdot$Jev & .706 & .486 & .590 & .546 & .558 & .644 \\
paused & Qwen3-VL-8B & Fast$\cdot$Text & .709 & .489 & .304 & .333 & .659 & .645 \\
paused & Qwen3-VL-8B & Dual$\cdot$Advice & .686 & .468 & .402 & .340 & .607 & .664 \\
paused & Qwen3.8 & Fast$\cdot$Jev & .803 & .633 & .755 & .653 & .736 & .752 \\
paused & Qwen3.8 & Fast$\cdot$Text & .769 & .630 & .780 & .719 & .783 & .754 \\
paused & Qwen3.8 & Slow & .787 & .602 & .749 & .675 & .792 & .756 \\
paused & Qwen3.8 & Dual$\cdot$Plan & .794 & .606 & .754 & .685 & .772 & .776 \\
paused & Qwen3.8 & Dual$\cdot$Advice & .748 & .641 & .806 & .715 & .716 & .728 \\
\midrule
paused (API) & GPT-6 Luna & Fast$\cdot$Text & .756 & .564 & .658 & .447 & .695 & .846 \\
paused (API) & GPT-6 Luna & Slow & .842 & .653 & .724 & .614 & .757 & .763 \\
paused (API) & Jev-1.14 & Fast$\cdot$Jev & .778 & .704 & .625 & .632 & .721 & .793 \\
paused (API) & Luna decisions & Fast$\cdot$Jev & .659 & .491 & .351 & .384 & .579 & .658 \\
\midrule
token (standard) & DeepSeek-V4.1 & Fast$\cdot$Jev & .753 & .506 & .576 & .444 & .658 & .762 \\
token (standard) & DeepSeek-V4.1 & Fast$\cdot$Text & .685 & .517 & .561 & .452 & .676 & .690 \\
token (standard) & DeepSeek-V4.1 & Slow & .504 & .177 & .274 & .185 & .454 & .465 \\
token (standard) & DeepSeek-V4.1 & Dual$\cdot$Plan & .794 & .509 & .567 & .451 & .668 & .797 \\
token (standard) & DeepSeek-V4.1 & Dual$\cdot$Advice & .739 & .491 & .657 & .526 & .656 & .716 \\
token (standard) & Gemma-4 31B & Fast$\cdot$Jev & .827 & .600 & .684 & .486 & .626 & .793 \\
token (standard) & Gemma-4 31B & Fast$\cdot$Text & .733 & .458 & .587 & .448 & .670 & .701 \\
token (standard) & Gemma-4 31B & Dual$\cdot$Advice & .823 & .585 & .729 & .536 & .633 & .789 \\
token (standard) & Gemma-4 E4B & Fast$\cdot$Jev & .390 & .219 & .247 & .277 & .334 & .427 \\
token (standard) & Gemma-4 E4B & Fast$\cdot$Text & .272 & .096 & .066 & .071 & .253 & .296 \\
token (standard) & Gemma-4 E4B & Dual$\cdot$Advice & .454 & .281 & .204 & .253 & .358 & .499 \\
token (standard) & Qwen3-VL-2B & Fast$\cdot$Jev & .427 & .290 & .327 & .263 & .287 & .406 \\
token (standard) & Qwen3-VL-2B & Fast$\cdot$Text & .370 & .207 & .143 & .068 & .234 & .362 \\
token (standard) & Qwen3-VL-2B & Dual$\cdot$Advice & .457 & .347 & .384 & .289 & .356 & .480 \\
token (standard) & Qwen3-VL-32B & Fast$\cdot$Jev & .695 & .567 & .779 & .605 & .643 & .662 \\
token (standard) & Qwen3-VL-32B & Fast$\cdot$Text & .617 & .465 & .477 & .436 & .533 & .621 \\
token (standard) & Qwen3-VL-32B & Dual$\cdot$Advice & .611 & .570 & .669 & .561 & .592 & .628 \\
token (standard) & Qwen3-VL-4B & Fast$\cdot$Jev & .591 & .495 & .251 & .413 & .575 & .560 \\
token (standard) & Qwen3-VL-4B & Fast$\cdot$Text & .583 & .403 & .442 & .380 & .609 & .590 \\
token (standard) & Qwen3-VL-4B & Dual$\cdot$Advice & .567 & .497 & .428 & .356 & .538 & .530 \\
token (standard) & Qwen3-VL-8B & Fast$\cdot$Jev & .682 & .495 & .593 & .476 & .581 & .659 \\
token (standard) & Qwen3-VL-8B & Fast$\cdot$Text & .616 & .442 & .256 & .263 & .579 & .624 \\
token (standard) & Qwen3-VL-8B & Dual$\cdot$Advice & .639 & .537 & .397 & .380 & .570 & .637 \\
token (standard) & Qwen3.8 & Fast$\cdot$Jev & .745 & .617 & .770 & .596 & .696 & .756 \\
token (standard) & Qwen3.8 & Fast$\cdot$Text & .724 & .458 & .591 & .548 & .656 & .683 \\
token (standard) & Qwen3.8 & Slow & .467 & .236 & .232 & .158 & .425 & .445 \\
token (standard) & Qwen3.8 & Dual$\cdot$Plan & .775 & .619 & .746 & .588 & .690 & .759 \\
token (standard) & Qwen3.8 & Dual$\cdot$Advice & .704 & .649 & .772 & .597 & .670 & .683 \\
\midrule
wall, 1 H20 & Gemma-4 31B & Fast$\cdot$Jev & .792 & .546 & .754 & .516 & .614 & .812 \\
wall, 1 H20 & Gemma-4 31B & Fast$\cdot$Text & .766 & .474 & .610 & .542 & .689 & .759 \\
wall, 1 H20 & Gemma-4 31B & Dual$\cdot$Advice & .822 & .582 & .749 & .525 & .616 & .794 \\
wall, 1 H20 & Gemma-4 E4B & Fast$\cdot$Jev & .388 & .272 & .273 & .264 & .366 & .426 \\
wall, 1 H20 & Gemma-4 E4B & Fast$\cdot$Text & .412 & .138 & .089 & .110 & .402 & .411 \\
wall, 1 H20 & Gemma-4 E4B & Dual$\cdot$Advice & .530 & .298 & .220 & .257 & .383 & .505 \\
wall, 1 H20 & Qwen3-VL-2B & Fast$\cdot$Jev & .430 & .327 & .298 & .297 & .336 & .458 \\
wall, 1 H20 & Qwen3-VL-2B & Fast$\cdot$Text & .416 & .378 & .156 & .186 & .367 & .424 \\
wall, 1 H20 & Qwen3-VL-2B & Dual$\cdot$Advice & .514 & .427 & .379 & .339 & .371 & .457 \\
wall, 1 H20 & Qwen3-VL-32B & Fast$\cdot$Jev & .653 & .534 & .725 & .622 & .626 & .647 \\
wall, 1 H20 & Qwen3-VL-32B & Fast$\cdot$Text & .723 & .540 & .615 & .528 & .610 & .717 \\
wall, 1 H20 & Qwen3-VL-32B & Dual$\cdot$Advice & .643 & .525 & .698 & .544 & .647 & .653 \\
wall, 1 H20 & Qwen3-VL-4B & Fast$\cdot$Jev & .612 & .527 & .321 & .372 & .521 & .566 \\
wall, 1 H20 & Qwen3-VL-4B & Fast$\cdot$Text & .663 & .491 & .482 & .412 & .673 & .632 \\
wall, 1 H20 & Qwen3-VL-4B & Dual$\cdot$Advice & .549 & .477 & .460 & .379 & .506 & .567 \\
wall, 1 H20 & Qwen3-VL-8B & Fast$\cdot$Jev & .668 & .439 & .530 & .474 & .568 & .625 \\
wall, 1 H20 & Qwen3-VL-8B & Fast$\cdot$Text & .712 & .520 & .325 & .265 & .641 & .687 \\
wall, 1 H20 & Qwen3-VL-8B & Dual$\cdot$Advice & .643 & .506 & .381 & .361 & .596 & .622 \\
wall, 1 H20 & Qwen3.8 & Fast$\cdot$Jev & .786 & .574 & .787 & .692 & .673 & .774 \\
wall, 1 H20 & Qwen3.8 & Fast$\cdot$Text & .749 & .605 & .734 & .615 & .691 & .725 \\
wall, 1 H20 & Qwen3.8 & Slow & .676 & .410 & .522 & .386 & .642 & .646 \\
wall, 1 H20 & Qwen3.8 & Dual$\cdot$Plan & .791 & .594 & .765 & .699 & .695 & .784 \\
wall, 1 H20 & Qwen3.8 & Dual$\cdot$Advice & .760 & .635 & .831 & .644 & .679 & .731 \\
\midrule
wall, 4 H20 & DeepSeek-V4.1 & Fast$\cdot$Jev & .759 & .446 & .588 & .435 & .674 & .752 \\
wall, 4 H20 & DeepSeek-V4.1 & Fast$\cdot$Text & .727 & .627 & .679 & .548 & .699 & .715 \\
wall, 4 H20 & DeepSeek-V4.1 & Slow & .739 & .455 & .597 & .416 & .679 & .696 \\
wall, 4 H20 & DeepSeek-V4.1 & Dual$\cdot$Plan & .780 & .523 & .668 & .488 & .681 & .755 \\
wall, 4 H20 & DeepSeek-V4.1 & Dual$\cdot$Advice & .768 & .472 & .659 & .570 & .647 & .733 \\
\midrule
API latency & GPT-6 Luna & Fast$\cdot$Text & .656 & .422 & .508 & .305 & .564 & .633 \\
API latency & GPT-6 Luna & Slow & .678 & .477 & .482 & .416 & .620 & .712 \\
API latency & Jev-1.14 & Fast$\cdot$Jev & .853 & .598 & .648 & .601 & .689 & .788 \\
API latency & Jev-1.14 + Luna & Dual$\cdot$Plan & .744 & .661 & .679 & .595 & .709 & .755 \\
API latency & Jev-1.14 + Luna & Dual$\cdot$Advice & .803 & .600 & .658 & .551 & .709 & .802 \\
API latency & Luna decisions & Fast$\cdot$Jev & .631 & .424 & .290 & .287 & .602 & .628 \\
API latency & Luna decisions + Luna & Dual$\cdot$Plan & .714 & .483 & .475 & .421 & .666 & .747 \\
API latency & Luna decisions + Luna & Dual$\cdot$Advice & .678 & .419 & .471 & .357 & .630 & .655 \\
\midrule
-- & Random agent & -- & .442 & .327 & .325 & .260 & .455 & .427 \\
\end{longtable}

}

\end{document}